\pdfoutput=1
\documentclass[10pt,twocolumn,letterpaper]{article}

\usepackage[pagenumbers]{cvpr}

\usepackage{cuted}
\usepackage[T1]{fontenc}
\usepackage{microtype}
\usepackage{tikz}
\usetikzlibrary{arrows.meta,positioning,calc,patterns,shapes.geometric}
\usepackage{array,multirow,tabularx}
\usepackage{float}
\usepackage{mathtools}
\usepackage{pifont}
\usepackage{pgfplots}
\pgfplotsset{compat=1.17}
\usepgfplotslibrary{groupplots}
\usepackage{colortbl}
\usepackage{xfp}
\newcommand{\gaincell}[2]{\ifdim #2pt<0pt\cellcolor{hodorange!\fpeval{round(min(60,-#2*120))}}\else\cellcolor{hodblue!\fpeval{round(min(60,#2*45))}}\fi #1}
\newcommand{\rankone}[1]{\cellcolor{hodblue!32}\textbf{#1}}
\newcommand{\ranktwo}[1]{\cellcolor{hodblue!20}#1}
\newcommand{\rankthree}[1]{\cellcolor{hodblue!10}#1}

\definecolor{hodblue}{HTML}{245B78}
\definecolor{hodteal}{HTML}{237A73}
\definecolor{hodred}{HTML}{A3262A}
\definecolor{hodorange}{HTML}{B05E21}
\definecolor{hodlight}{HTML}{F0F4F6}
\definecolor{hodgray}{HTML}{63717C}
\definecolor{hodink}{HTML}{1A1D21}
\definecolor{hodmute}{HTML}{4C555E}
\IfFileExists{T1plxSans-TLF.fd}{\newcommand{\figfamily}{plxSans-TLF}}{%
  \IfFileExists{T1IBMPlexSans-TLF.fd}{\newcommand{\figfamily}{IBMPlexSans-TLF}}{\newcommand{\figfamily}{phv}}}
\newcommand{\figfont}{\fontfamily{\figfamily}\selectfont}

\newcommand{\TBD}{\textcolor{hodorange}{\textsf{TBD}}}
\newcommand{\hod}{\textnormal{\textsc{HOD}}\xspace}

\newcommand{\para}[1]{\noindent\textbf{#1}\ }
\newcommand{\sample}[4]{\IfFileExists{figures/samples/#1}{\parbox[c][#3][c]{#2}{\centering\includegraphics[width=#2,height=#3,keepaspectratio]{figures/samples/#1}}}{\parbox[c][#3][c]{#2}{\centering\scriptsize\textcolor{hodgray}{#4}\\[2pt]\textcolor{hodorange}{TODO: image}}}}
\tikzset{every node/.style={font=\scriptsize},
 panel/.style={draw=hodgray!55,fill=hodlight,rounded corners=2pt,inner sep=4pt,align=center},
 flow/.style={draw=hodblue,fill=hodblue!5,rounded corners=2pt,align=center,minimum height=0.7cm},
 arr/.style={-{Latex[length=2mm]},draw=hodblue,thick},
 lab/.style={font=\scriptsize\bfseries,text=hodblue},
 todo/.style={text=hodorange,font=\scriptsize},
 axis/.style={-{Latex[length=1.4mm]},draw=hodgray}}
\AtBeginDocument{\hfuzz=0.2pt\vfuzz=0.2pt}

\usepackage{placeins}

\definecolor{cvprblue}{rgb}{0.21,0.49,0.74}
\usepackage[pagebackref,breaklinks,colorlinks,allcolors=cvprblue]{hyperref}
\hypersetup{pdftitle={HOD: The Hyperspectral Object Dataset},pdfauthor={Enis Baty, Christopher Thirgood, Simon Hadfield}}

\newcommand{\suppref}[1]{Supp.\ \cref{#1}}

\def\confName{CVPR}
\def\confYear{2027}

\title{HOD: The Hyperspectral Object Dataset}

\author{
Enis Baty\thanks{Equal contribution.}\hspace{1.2em}%
Christopher Thirgood$^*$\hspace{1.2em}%
Simon Hadfield\\[3pt]
University of Surrey\\
{\tt\small \{e.baty, c.thirgood, s.hadfield\}@surrey.ac.uk}
}

\begin{document}
\maketitle
\setlength{\stripsep}{2pt}
\begin{strip}
\centering
\newcommand{\teaserspec}[2]{\includegraphics[width=0.382in]{figures/teaser_spec/hero_#1_#2.jpg}}
\begin{minipage}[c]{0.565\textwidth}\centering
\includegraphics[width=\linewidth]{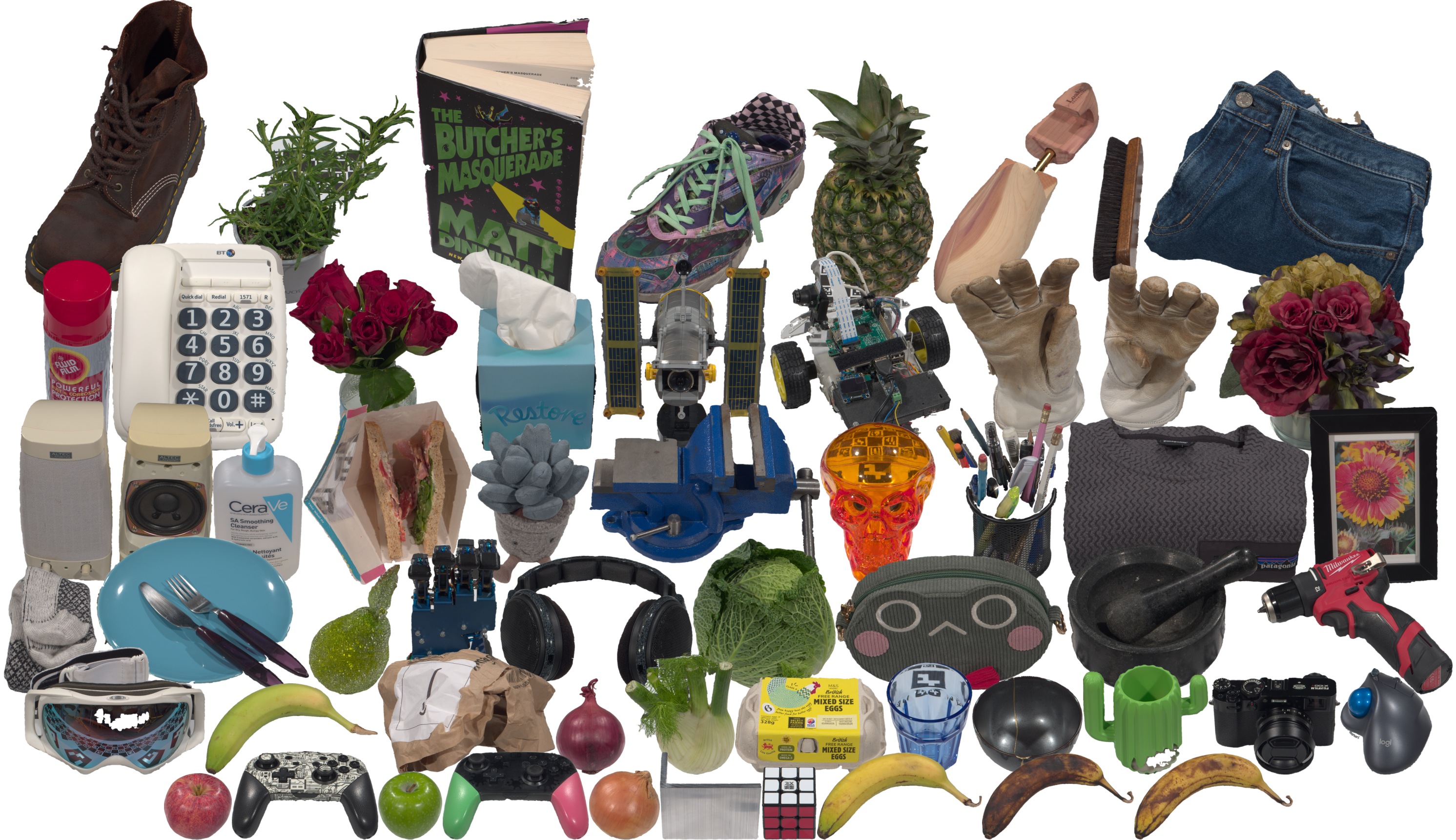}
\end{minipage}\hfill
\raisebox{-5pt}{\begin{minipage}[c]{0.425\textwidth}\centering\figfont\color{hodmute}\setlength{\tabcolsep}{0pt}\renewcommand{\arraystretch}{0}
\begin{tabular}{@{}c@{\,}ccccccc@{}}
& & \multicolumn{6}{@{}c@{}}{\makebox[2.292in]{\tiny{\color[gray]{0.6}\leaders\hrule height 1.45pt depth -1.15pt\hfill}\enspace measured hyperspectral bands (nm)\enspace{\color[gray]{0.6}\leaders\hrule height 1.45pt depth -1.15pt\hfill}}}\\[5pt]
{\tiny\bfseries el./az.} & \makebox[0.382in]{\tiny\bfseries\color{hodink}RGB} & \makebox[0.382in]{\tiny \textcolor[HTML]{8CE0FE}{\rule[0.3ex]{4pt}{1.6pt}}\,{\bfseries\color{hodink}480}\hspace{2pt}} & \makebox[0.382in]{\tiny \textcolor[HTML]{D1FE8C}{\rule[0.3ex]{4pt}{1.6pt}}\,{\bfseries\color{hodink}550}\hspace{2pt}} & \makebox[0.382in]{\tiny \textcolor[HTML]{FE8C8C}{\rule[0.3ex]{4pt}{1.6pt}}\,{\bfseries\color{hodink}650}\hspace{2pt}} & \makebox[0.382in]{\tiny \textcolor[HTML]{8C1C1C}{\rule[0.3ex]{4pt}{1.6pt}}\,{\bfseries\color{hodink}750}\hspace{2pt}} & \makebox[0.382in]{\tiny \textcolor[HTML]{834B4B}{\rule[0.3ex]{4pt}{1.6pt}}\,{\bfseries\color{hodink}850}\hspace{2pt}} & \makebox[0.382in]{\tiny \textcolor[HTML]{7A7A7A}{\rule[0.3ex]{4pt}{1.6pt}}\,{\bfseries\color{hodink}950}\hspace{2pt}}\\[2pt]
\rotatebox{90}{\parbox{0.61in}{\centering\tiny\bfseries 10\textdegree\,/\,0\textdegree}} & \teaserspec{e10_a000.0}{rgb} & \teaserspec{e10_a000.0}{480} & \teaserspec{e10_a000.0}{550} & \teaserspec{e10_a000.0}{650} & \teaserspec{e10_a000.0}{750} & \teaserspec{e10_a000.0}{850} & \teaserspec{e10_a000.0}{950}\\[1pt]
\rotatebox{90}{\parbox{0.61in}{\centering\tiny\bfseries 65\textdegree\,/\,270\textdegree}} & \teaserspec{e65_a270.0}{rgb} & \teaserspec{e65_a270.0}{480} & \teaserspec{e65_a270.0}{550} & \teaserspec{e65_a270.0}{650} & \teaserspec{e65_a270.0}{750} & \teaserspec{e65_a270.0}{850} & \teaserspec{e65_a270.0}{950}\\[1pt]
& \multicolumn{7}{@{}l@{}}{\includegraphics[width=2.674in]{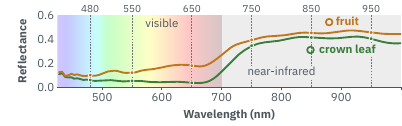}}\\
\end{tabular}
\end{minipage}}

\vspace{-3pt}
\captionsetup{hypcap=false}
\captionof{figure}{\textbf{HOD pairs multi-view hyperspectral and RGB images.} Left: the 54 scenes, from organics to textiles, plastics, glass, metal and ceramics. Right: two pineapple viewpoints, showing RGB, six of its 141 bands, and spectra at the marked leaf and fruit points.}
\captionsetup{hypcap=true}
\label{fig:teaser}
\vspace{0.8em}
\end{strip}
\begingroup\setlength{\parskip}{0pt}\def\endabstract{\par\vspace{12pt}}

\begin{abstract}
RGB images compress wavelength-dependent appearance into three channels, obscuring material and physical-state details that hyperspectral imaging can reveal.
We introduce HOD, the largest high-resolution multi-view hyperspectral dataset and the first such dataset with paired high-resolution multi-view RGB data.
HOD comprises 54 scenes of everyday objects, including a four-stage ripening series. HOD's 4{,}428 viewpoints (54--108 per scene) each pair a raw $1280{\times}1024$ hyperspectral snapshot, processed by a released pipeline into 141 bands over 400--1100\,nm, with a 33\,MP lossless RAW RGB image.
Calibrated poses are provided between modalities and viewpoints, along with instrument-level characterisation of spectral fidelity.
We use this novel dataset to benchmark hyperspectral + RGB novel-view synthesis, joint reconstruction, and RGB-to-hyperspectral prediction on unseen objects.
The pairing enables the first controlled study of RGB--hyperspectral complementarity. With a sparse-view Gaussian-splatting baseline, RGB supervision
improves hyperspectral PSNR by up to 4.2\,dB
and adding hyperspectral views to sparse
RGB images improves RGB PSNR by up to 5.8\,dB, relative to the single-modality baselines.
\end{abstract}

\endgroup

\section{Introduction}
\label{sec:intro}
\vspace{3.25pt}
RGB cameras compress wavelength-dependent radiance into three broad channels, so
materials with very different spectra can produce near-identical colours. Hyperspectral
imaging (HSI)\footnote{We refer to anything with $\ge 100$ spectral bands as hyperspectral.} resolves these differences by sampling the spectrum in many narrow
bands, typically at lower spatial resolution. The two are complementary: RGB brings
spatial detail and HSI brings spectral identity. Combining them offers an
opportunity to enable richer visual perception of the world.

Fully studying joint spectral--RGB perception requires
paired data across viewpoints, with accurate calibrations and
well-characterised spectra. To date, single-view hyperspectral datasets have driven
spectral reconstruction~\cite{cave,harvard,icvl,kaist,arad1k,hytexila}, but most
synthesise pseudo-RGB from the spectral cube and offer one view per scene. Multi-view
spectral data is recent and small. HS-NeRF~\cite{hsnerf} provides three usable
140-band scenes with structure-from-motion poses and no RGB camera, while
MultimodalStudio~\cite{mms} pairs RGB with 8-band multispectral, near-infrared
and polarisation views. Among prior works (compared in \cref{tab:dataset_comparison}), no existing dataset pairs hyperspectral images with real high-resolution RGB across viewpoints, so the true multimodal complementarity remains unmeasured.

To address this, we introduce \hod, the Hyperspectral Object Dataset: 54 scenes of everyday
objects captured on a calibrated dual-camera turntable rig. Each scene has
54--108 viewpoints, and every viewpoint pairs a 33\,MP lossless RAW RGB image with a raw $1280{\times}1024$ snapshot
from a BaySpec GoldenEye hyperspectral camera~\cite{goldeneye}.
We release a
pipeline to process the snapshot into a 141-band hyperspectral image spanning 400--1100\,nm. Metric poses are measured per view from a ChArUco
turntable plate and transferred to the hyperspectral camera through calibrated
extrinsics. An instrument-level calibration corrects the camera's spectral
leakage and characterises its flat field, linearity, temperature-dependent
response and per-band wavelength uncertainty. Every cube comes with a per-pixel
noise map and per-band characterisation.

Using \hod we benchmark novel-view synthesis in each modality (\eg Mip-NeRF
360~\cite{mipnerf360}, 3DGS~\cite{gs} and MultimodalStudio~\cite{mms}), and
spectral prediction from RGB on unseen objects with eight baseline techniques
(\eg MST++~\cite{mstpp} and Restormer~\cite{restormer}). We also vary how many views of each modality a model sees,
and measure their interaction. This allows us to perform the first such controlled study for hyperspectral data. 

Our primary contributions are:
\begin{itemize}
    \item \hod, the largest high-resolution multi-view hyperspectral dataset and first to pair every viewpoint with a high-resolution RGB image: 4{,}428 viewpoints over 54 scenes, with metric per-view poses and
    empty-plate reference views for masking, released as raw lossless sensor data along with its
    processing pipeline.
    
    \item An instrument-level calibration of the hyperspectral camera, covering
    spectral leakage, flat field, linearity and per-band wavelength uncertainty,
    released as calibration products with per-pixel noise maps.

    \item New benchmark protocols for hyperspectral and RGB novel-view synthesis, joint
    reconstruction and spectral prediction from RGB on unseen objects, including
    a controlled study of how each modality affects the other.
\end{itemize}

\newcommand{\cmark}{\textcolor{hodteal}{\ding{51}}}
\newcommand{\xmark}{\textcolor{hodred}{\ding{55}}}
\newcommand{\na}{--}
\begin{table*}[t]
\centering
\caption{\textbf{Hyperspectral and multispectral datasets.} Among these datasets, only \hod pairs multi-view hyperspectral ($\geq$100 bands) and real RGB images. Calibration means more than a white reference. RGB resolution is for real cameras.}
\label{tab:dataset_comparison}
\footnotesize
\setlength{\tabcolsep}{3.2pt}
\resizebox{\textwidth}{!}{%
\begin{tabular}{@{}l|c c c c|l l l c l l@{}}
\toprule
\textbf{Dataset} & \textbf{Multi-view} & \textbf{Hyperspectral} & \textbf{Real RGB} & \textbf{Calibration} & \textbf{Content} & \textbf{Bands / range (nm)} & \textbf{Spatial} & \textbf{Views} & \textbf{RGB (MP)} & \textbf{Pose}\\
\midrule
CAVE~\cite{cave} & \xmark & \xmark & \xmark & \cmark & 32 scenes & 31 / 400--700 & $512{\times}512$ & 32 & -- & --\\
Harvard~\cite{harvard} & \xmark & \xmark & \xmark & \xmark & 77 scenes & 31 / 420--720 & $1392{\times}1040$ & 77 & -- & --\\
ICVL~\cite{icvl} & \xmark & \cmark & \xmark & \xmark & ${\sim}$200 scenes & 519 (31) / 400--1000 & $1392{\times}1300$ & ${\sim}$200 & -- & --\\
KAIST~\cite{kaist} & \xmark & \xmark & \xmark & \xmark & 30 scenes & 31 / 420--720 & $3376{\times}2704$ & 30 & -- & --\\
ARAD-1K~\cite{arad1k} & \xmark & \xmark & \xmark & \xmark & 1,000 scenes & 31 / 400--700 & $512{\times}482$ & 1,000 & -- & --\\
HyTexiLa~\cite{hytexila} & \xmark & \cmark & \xmark & \xmark & 112 flat samples & 186 / 405--995 & $1024{\times}1024$ & 112 & -- & --\\
Beyond RGB~\cite{beyondrgb} & \xmark & \xmark & \cmark & \cmark & 1,680 scenes & 16 / 380--730 & $646{\times}484$ & 1,680 & 12.2 RAW & --\\
C2H-Data~\cite{c2h} & \xmark & \xmark & \xmark & \xmark & 698 scenes & 30 / -- & $448{\times}448$ & 698 & -- & --\\
MultimodalStudio~\cite{mms} & \cmark & \xmark & \cmark & \xmark & 32 scenes & 8 / 431--692, + NIR, pol. & $426{\times}341$ & 1,600 & 5.0 & SfM + ChArUco scale\\
X-NeRF~\cite{xnerf} & \cmark & \xmark & \cmark & \xmark & 16 scenes & 10 / visible, + IR & $512{\times}272$ & ${\sim}$480 & 12.4 & COLMAP (RGB)\\
NeSpoF~\cite{nespof} & \cmark & \xmark & \xmark & \cmark & 4 scenes & 21 / 450--650, + pol. & $612{\times}512$ & 100 & -- & COLMAP\\
HyKey~\cite{hykey} & \cmark & \xmark & \cmark & \xmark & 52 videos & 16 / 460--600 & $512{\times}272$ & video & 5.0 & robot (metric)\\
HS-NeRF (BaySpec)~\cite{hsnerf} & \cmark & \cmark & \xmark & \xmark & 3 scenes & 140 / 400--1100 & $640{\times}512$ & 1,299 & -- & COLMAP\\
HS-NeRF (SOC710)~\cite{hsnerf} & \cmark & \cmark & \xmark & \xmark & 4 scenes & 128 / 370--1100 & $696{\times}520$ & 192 & -- & COLMAP\\
HS-3D-NeRF~\cite{hs3dnerf} & \cmark & \cmark & \xmark & \xmark & 3 objects & 204 / 397--1003 & $512{\times}512$ & 180 & -- & COLMAP + ArUco\\
BoNeRF-HS~\cite{bonerfhs} & \cmark & \cmark & \xmark & \xmark & 3 objects & 120 / 400--1000 & $320{\times}332$ & 135 & -- & learned\\
\midrule
\textbf{HOD (ours)} & \cmark & \cmark & \cmark & \cmark & \textbf{54 scenes} & \textbf{141 / 400--1100} & $\mathbf{1280{\times}1024}$ & \textbf{4,428} & \textbf{33 RAW} & \textbf{ChArUco per view (metric)}\\
\bottomrule
\end{tabular}}
\vspace{-11pt}
\end{table*}

\section{Related Work}
\label{sec:related}

\hod builds on three lines of work: hyperspectral datasets, spectral
reconstruction from RGB, and neural rendering of spectral and multimodal
observations. We review each in turn. \Cref{tab:dataset_comparison} compares
\hod with existing hyperspectral and multispectral datasets.

\subsection{Hyperspectral and Multimodal Datasets}

Single-view hyperspectral datasets such as CAVE~\cite{cave}, Harvard~\cite{harvard}, ICVL~\cite{icvl}, KAIST~\cite{kaist}, and ARAD-1K~\cite{arad1k} have been widely used for spectral reconstruction from RGB. These datasets cover a range of scenes and spectral resolutions, mostly in the visible range, with RGB inputs often synthesised from the hyperspectral cube. HyTexiLa~\cite{hytexila} provides reflectance images of flat textured materials across the visible and near-infrared. C2H-Data~\cite{c2h} provides corresponding hyperspectral and RGB images with object annotations, while Beyond RGB~\cite{beyondrgb} collects independently captured smartphone RGB and multispectral images under measured illumination. All provide a single view per scene.

Multi-view spectral datasets are less common. HS-NeRF~\cite{hsnerf} provides hyperspectral images of a few scenes for novel-view synthesis, while NeSpoF~\cite{nespof} introduces calibrated 21-band visible and polarimetric multi-view measurements. MultimodalStudio~\cite{mms} collects object-centric scenes using RGB, multispectral, near-infrared, polarisation and monochrome cameras, from multiple poses. HyKey~\cite{hykey} pairs RGB with a 16-band visible snapshot camera in surgical video. HS-3D-NeRF~\cite{hs3dnerf} and BoNeRF-HS~\cite{bonerfhs} capture true hyperspectral data (over 100 bands) of three objects each, without an RGB camera. Among prior datasets (as shown in \cref{tab:dataset_comparison}), HOD is the only multi-view dataset that pairs hyperspectral imagery with independently captured RGB images. HOD combines 141-band visible and near-infrared (VIS--NIR) hyperspectral images and high-resolution RGB across 54--108 paired viewpoints per scene, with metric pose ground truth. This supports multi-modal visual analysis such as RGB-to-hyperspectral prediction for unknown objects and cross-modal reconstruction and novel-view synthesis.

Unlike most prior spectral datasets, which only provide a white reference, HOD releases the full calibration captures behind every cube: white, dark, colour-chart and mirror-ball references at the start and end of each capture session. Additionally, captures through optical filters are provided to isolate any spectral leakage. Measurement error can therefore be quantified and separated from reconstruction error.

\subsection{Spectral Reconstruction and Neural Rendering}
RGB-to-hyperspectral reconstruction learns to estimate the missing spectral information from simple 
RGB observations. 
Convolutional~\cite{hscnnplus,hrnet}, attention-based~\cite{mstpp,restormer},
and Mamba-based~\cite{gmsr,m3sr} approaches have been developed for this
task~\cite{dilast,HYDRA}, with recent state-space models extending natively
to multi-dimensional inputs~\cite{mamba2d}. Most are trained and evaluated on
ARAD-1K~\cite{arad1k}, whose RGB inputs are synthesised from the cube.
Since multiple spectra can produce similar RGB responses, recovering spectra without direct sensing~\cite{Raspectloc} relies on learned priors, making generalisation to unseen objects challenging.
These approaches also generally operate on individual images and don't consider viewpoint-dependent spectral appearance.

Neural rendering and Gaussian splatting extend beyond RGB (\eg dense features~\cite{featureSLAM} and event streams~\cite{TIDES}) to wavelength-dependent observations~\cite{hsnerf, hypergs}.
HS-NeRF~\cite{hsnerf} applies neural radiance fields to hyperspectral 
reconstruction, while NeSpoF~\cite{nespof} jointly models spectral and 
polarimetric appearance. 
UnMix-NeRF~\cite{unmixnerf} incorporates spectral unmixing, and 
HyperGS~\cite{hypergs} uses learned spectral representations within 3D 
Gaussian splatting, which DD-HGS~\cite{ddhgs} extends with diffusion-based
denoising. Their real-data evaluations rely on the few HS-NeRF scenes previously available.

Cross-modal neural rendering has also been explored using heterogeneous 
observations. X-NeRF~\cite{xnerf} models RGB, infrared and multispectral 
appearance through cross-spectral radiance fields, while 
MultimodalStudio~\cite{mms} investigates reconstruction using multiple 
imaging modalities and shows that full RGB coverage improves a sparsely sampled
second modality, a protocol SPoILeR~\cite{spoiler} reuses.
MS-Splatting~\cite{mssplatting} decodes multispectral bands from a shared
per-splat feature, and Grün~\etal~\cite{grun} show that adding these bands
also improves RGB. RGB--thermal Gaussian splatting reports gains in both
directions~\cite{thermalgaussian}. In this context, HOD extends these
comparisons to hyperspectral data, evaluating whether RGB observations improve hyperspectral
novel-view synthesis, and whether hyperspectral observations improve RGB
reconstruction.

\section{The Hyperspectral Object Dataset}
\label{sec:dataset}

\begin{figure}[t]
\centering
\vspace*{3.25pt}
\includegraphics[width=\columnwidth]{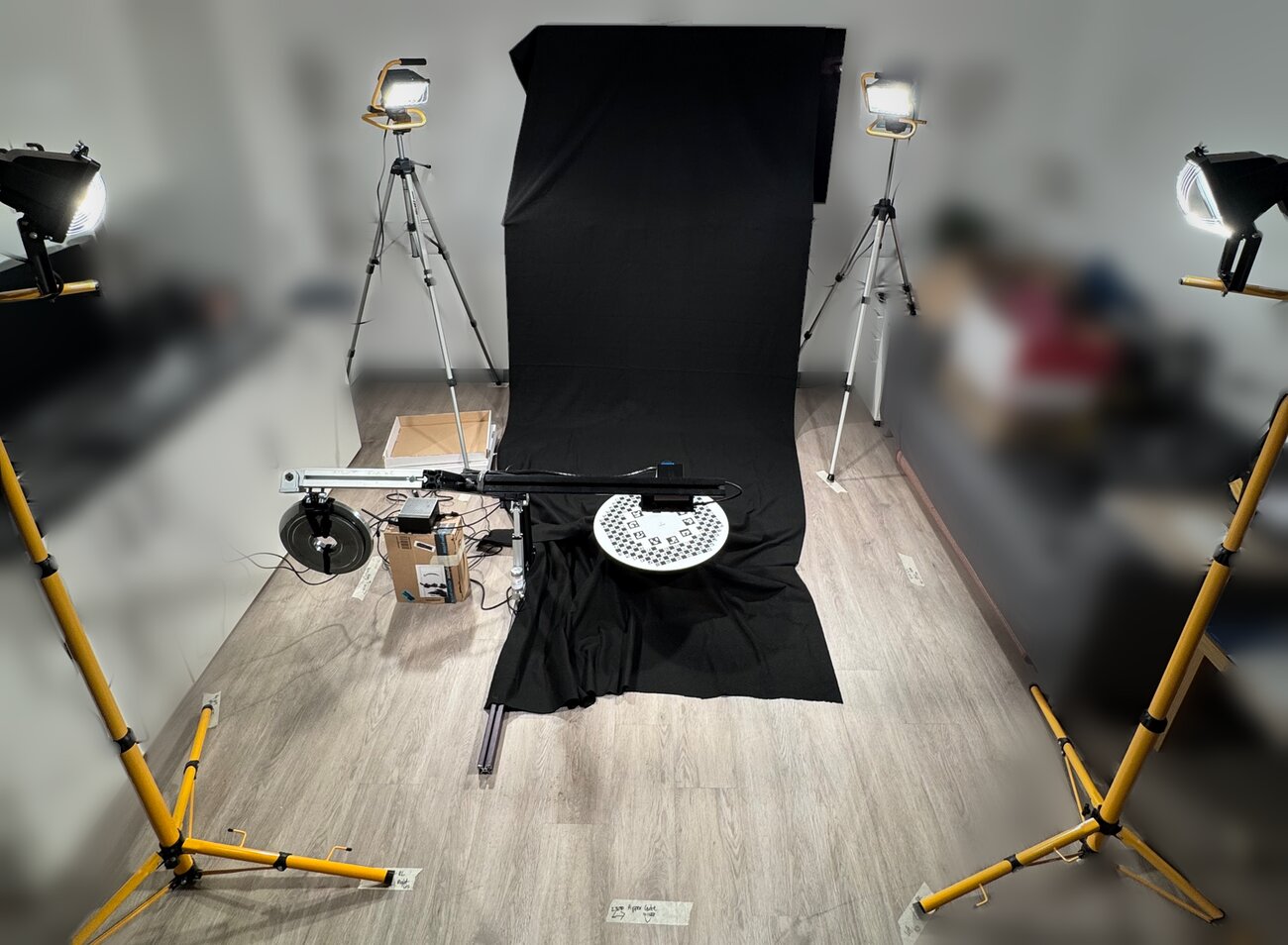}\par\nointerlineskip\vspace{4pt}
\includegraphics[height=\dimexpr(\columnwidth-4pt)*520/1185\relax,trim=15 0 15 0,clip]{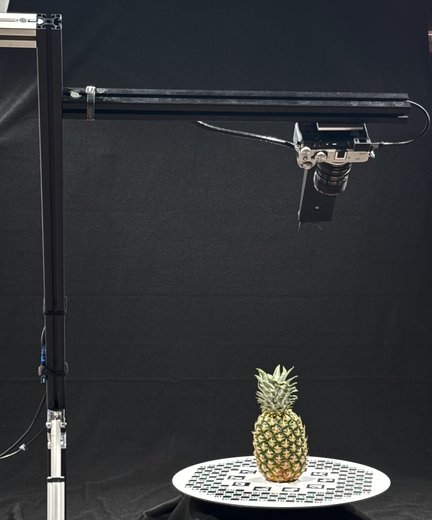}\hfill
\includegraphics[height=\dimexpr(\columnwidth-4pt)*520/1185\relax,trim=28 0 29 0,clip]{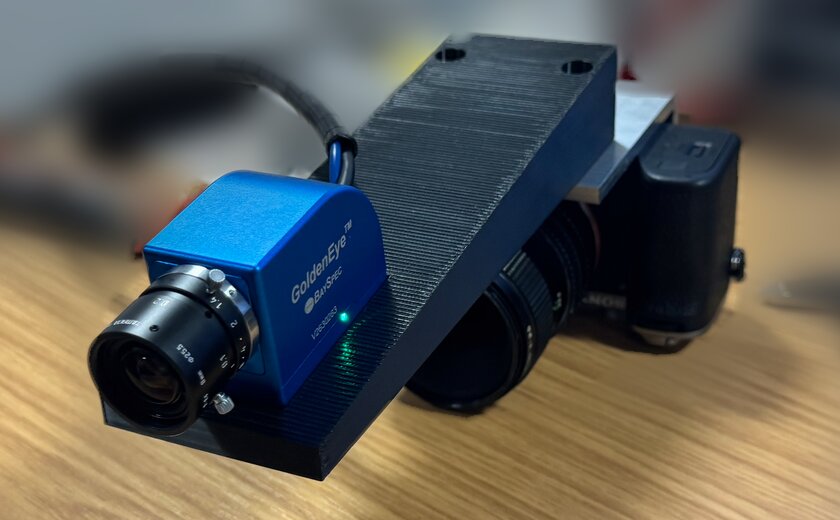}
\caption{\textbf{Capture rig.} Setup overview (top), an object during capture (bottom left), and the dual-camera mount (bottom right).}
\label{fig:rig}
\vspace{-11pt}
\end{figure}

\begin{figure}[t]
\centering
\vspace*{3.25pt}
\input{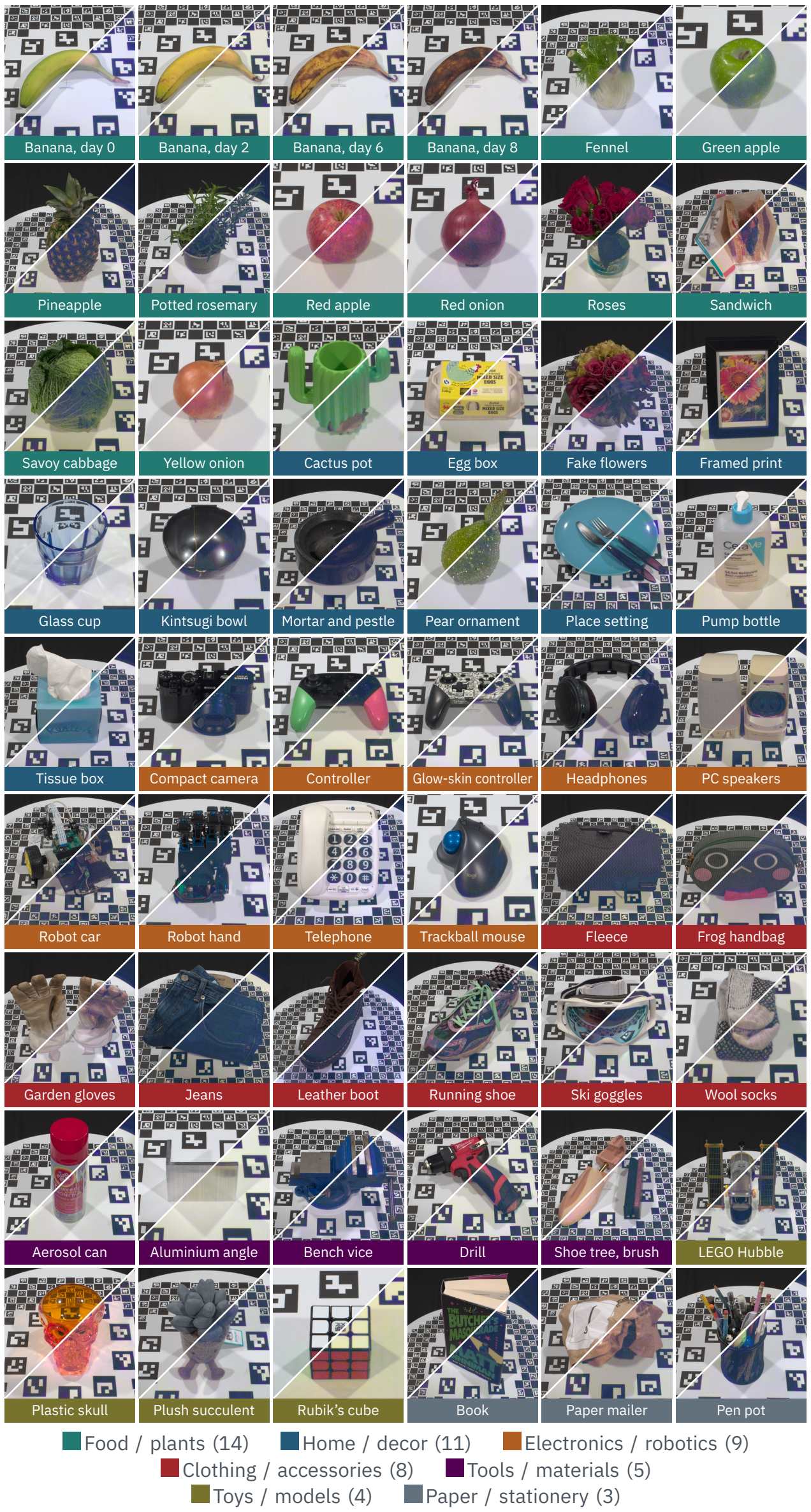}
\vspace{-16pt}
\caption{\textbf{Object gallery.} All 54 scenes at elevation 48\textdegree{} and azimuth 0\textdegree. Each tile shows RGB (upper left) and hyperspectral data rendered to sRGB (CIE 1931, D65; lower right).}
\label{fig:diversity}
\vspace{-14pt}
\end{figure}

HOD comprises 54 scenes of everyday objects, captured on a turntable rig (\cref{fig:rig}).
They span food, textiles, household
items, and electronics, with surfaces including plastics, metals, glass, and
ceramics (\cref{fig:diversity}). We chose household objects over flat material
samples for their varied, often challenging geometry and mixed materials.
Several carry known spectral signatures that RGB cannot resolve: chlorophyll
absorption in plants and unripe fruit, the absorption dip of aluminium near
825\,nm, and dyes such as denim's indigo, which turn transparent in the
near-infrared. Pairs such as red and green apples share a shape but differ in
spectrum, and four of the scenes follow the spectral change of a banana as it ripens.

\subsection{Capture Setup and Protocol}
\label{sec:capture}

The rig has four halogen lamps around the turntable, and
the hyperspectral and RGB cameras on a motorised boom arm (\suppref{sec:supp_capture}). A BaySpec GoldenEye
with an 8\,mm lens and a Sony a7C~II with a 50\,mm lens share a rigid mount on
the boom, which sets the camera elevation above the turntable. The cameras frame objects up to
25\,cm tall or 30\,cm across. Each stationary viewpoint is captured sequentially as a 33\,MP ($7008{\times}4672$)
14-bit lossless RAW RGB image and a hyperspectral snapshot, reconstructed into 141 bands at $1280{\times}1024$
pixels over a 400--1100\,nm range. The separate RGB camera provides independent
high-resolution spatial observations, unlike RGB synthesised from hyperspectral
images, which inherits their lower resolution and noise.

Each object orientation is sampled from 54 viewpoints across four elevation
rings ($10^\circ$, $30^\circ$, $48^\circ$ and $65^\circ$). The azimuth step grows
with elevation, from $20^\circ$ to $45^\circ$, keeping neighbouring viewpoints
about $20^\circ$ apart. The lowest ring stays at $10^\circ$, where the
calibration plate remains detectable. Where practical, objects are captured in a
second orientation to expose surfaces otherwise hidden by the supporting
platform, giving 108 paired viewpoints (20 scenes). Soft, fragile or unstable
objects are captured upright only (26 scenes, 54 viewpoints). Eight upright-only
scenes with complex geometry, such as plants and flowers, use twice the azimuth
density (108 viewpoints). Their extra viewpoints lie midway between the standard
ones, giving a dense held-out set for novel-view synthesis that leaves every
standard viewpoint for training. In total, \hod holds 4{,}428 paired viewpoints.

Four 400\,W halogen floodlights (whose continuous spectrum spans the visible and
near-infrared) light the object from fixed positions in a square around the
turntable. Each lamp's shadow is filled by the other three, so the shading of a matte surface varies by only 3--5\% as the object turns (\suppref{sec:supp_lamps}). At six viewpoints per orientation, the
hyperspectral snapshot is repeated five times, supporting estimation of
measurement variability and providing lower-noise references. Empty-plate
passes, taken without an object, provide references for automatic background masking.

\vspace{-4pt}
\subsection{Geometric and Spectral Calibration}
\label{sec:calibration}

A measured ChArUco plate rotates with the object, so metric camera poses are
estimated per view without relying on object texture or commanded turntable
angles. A calibrated rigid RGB-to-HSI transform maps these poses to the
hyperspectral camera. The transferred poses locate the plate's
fiducials in the hyperspectral image with an RMS error of 0.43--0.65 pixels across the scenes (\suppref{sec:supp_pose}).
Each orientation's poses share the plate's
frame, but the object is turned over by hand between orientations, so joining a
scene's upright and flipped halves requires a separate registration.

Alongside the scenes, we calibrate the hyperspectral sensor, and our
reconstruction pipeline corrects three biases in its raw spectra. The sensor's
liquid-crystal interferometer produces harmonics that leak red and near-infrared
light into the blue bands. We measure this leakage through glass filters that
block known bands (a 720\,nm infrared filter, a 550\,nm longpass filter and a
didymium notch near 585\,nm), where any remaining signal must be leaked light.
The correction removes about 85\% of the leaked light
(\suppref{sec:supp_leak}).
The sensor's response also varies across the image
and drifts as the sensor warms, so each snapshot is normalised by a flat field
and by a white reference matched to the sensor's temperature. Fluorescent
lamp lines and the didymium filter's absorption bands anchor the band centres from 436 to
880\,nm, to under 5\,nm. Beyond 880\,nm the axis is extrapolated, with an uncertainty that
grows to 16\,nm (\suppref{sec:supp_wavelength}). Each capture session is bracketed by white, dark,
ColorChecker chart and mirror-ball references, which fit the white normalisation
and the lamp directions, and check the RGB colour calibration and consistency
between sessions. The resulting reflectance is relative to a PTFE white reference on the
plate, so it retains the lamps' illumination and view-dependent effects such as
highlights (\suppref{sec:supp_radiometry}).

\subsection{Dataset Contents and Tools}
\label{sec:products}

\hod bundles (\suppref{tab:supp_release}) the raw hyperspectral snapshots and RGB RAW files with per-view
poses, the session references, dedicated calibration captures of the filters,
flat fields and sensor linearity with their fitted products, and acquisition
metadata. Additionally, we provide tools that process both modalities into
standard formats for downstream tasks: reflectance cubes with per-pixel noise
maps, RGB images, and camera poses as transforms.json and COLMAP files. The dataset occupies 1.43\,TB and will be released under a CC BY-NC 4.0 licence. Raw data can be preprocessed locally at an increased storage cost, or streamed on demand through the toolchain at around 4\,s per view.

\section{Benchmarks and Results}
\label{sec:experiments}
\label{sec:protocol}
\para{Splits and targets.} Novel-view experiments use one orientation per
object (\ie 54 viewpoints without flipping the object upside down). For evaluation, six viewpoints on the $48^\circ$ ring are held out for
both modalities, and each hyperspectral target is the mean of the five repeated
snapshots at that viewpoint. The remaining 48 viewpoints train the hyperspectral
models. RGB training withholds six further viewpoints, leaving 42 images.
For RGB-to-hyperspectral recovery, we randomly hold out five of 54 scenes (9\%) for testing and train on the other 49. Repeated captures of the same physical specimen remain in the same split.

\para{Baselines.} We compare the hyperspectral NeRF methods
(HS-NeRF~\cite{hsnerf} and UnMix-NeRF~\cite{unmixnerf}) against RGB techniques (Mip-NeRF
360~\cite{mipnerf360}, 3DGS~\cite{gs} and Feature 3DGS~\cite{feature3dgs} with
one channel per band), and MultimodalStudio~\cite{mms}.
Methods use their released configurations with data adaptations for HOD's
spectral bands and calibrated cameras. Daggered methods use further adaptations: HS-NeRF uses a lower field learning rate and no appearance code, and UnMix-NeRF uses a masked spectral loss and an empty-space term. NeRF methods use approximately 4,000 rays per step. Details and settings are in \suppref{sec:supp_methods}. Some relevant baselines such as HyperGS~\cite{hypergs} and DD-HGS~\cite{ddhgs} could not be included in the benchmark due to the lack of public code.

Our joint RGB--hyperspectral baseline extends Gaussian splatting with RGB colour
and a hyperspectral latent for each Gaussian. A decoder maps the rendered latent
to spectral bands, so RGB images and hyperspectral cubes supervise a shared
representation, and the hyperspectral loss also updates the Gaussian geometry.
To focus the evaluations on the objects of interest rather than the background (which is identical across captures), all techniques are masked by, and initialised with, the same visual hull. This is carved from the RGB masks at the 48 training viewpoints, including silhouettes (but not pixels) at the six viewpoints withheld from RGB training. 
The same hull is used in sparse-view settings. This isolates RGB image supervision for a shared initial geometry. 
A HyperGS-style initialisation was also investigated (\suppref{sec:supp_sparse_initialisation}). Details of our model are in \suppref{sec:supp_fastergs}.

\para{Metrics.} We report hyperspectral PSNR, spectral angle mapping (SAM),
SSIM~\cite{ssim} and LPIPS~\cite{lpips} (VGG), with the latter two computed per
band and averaged over pixels inside the object mask and bands from 425\,nm. We also present two decompositions of the PSNR, considering only the bands above 700\,nm (NIR) and below 700\,nm (VIS).
RGB reconstruction is evaluated using PSNR and SSIM within the object mask. Best
results are in bold.

\subsection{Hyperspectral Novel-View Synthesis}
\label{sec:results_nvs}

\begin{table}[t]
\centering
\caption{\textbf{Hyperspectral novel-view synthesis}, mean over objects for 48 training views. Dark to light blue marks first to third per column. 
$^\dagger$ shows modified settings (supplement).}
\label{tab:nvs_hsi}
\footnotesize
\setlength{\tabcolsep}{2.6pt}
\resizebox{\columnwidth}{!}{%
\begin{tabular}{@{}l l c c c c c c@{}}
\toprule
Method & Input & PSNR $\uparrow$ & SAM $\downarrow$ & SSIM $\uparrow$ & LPIPS $\downarrow$ & VIS & NIR\\
\midrule
HS-NeRF\dag~\cite{hsnerf} & HSI & 13.76 & 12.29 & 0.389 & 0.471 & 14.04 & 13.70\\
UnMix-NeRF\dag~\cite{unmixnerf} & HSI & 17.21 & 10.95 & 0.446 & 0.531 & 16.79 & 18.00\\
Mip-NeRF 360~\cite{mipnerf360} & HSI & \rankone{21.28} & \ranktwo{8.20} & \ranktwo{0.631} & \rankone{0.408} & \rankone{19.99} & \rankone{22.91}\\
3DGS~\cite{gs} & HSI & 20.79 & 8.75 & \rankthree{0.620} & \rankthree{0.451} & 19.36 & \rankthree{22.47}\\
Feature 3DGS~\cite{feature3dgs} & HSI+RGB & 20.32 & 8.58 & 0.582 & 0.485 & 19.19 & 21.59\\
MultimodalStudio~\cite{mms} & HSI+RGB & \ranktwo{21.09} & \rankone{8.04} & \rankone{0.632} & \ranktwo{0.428} & \ranktwo{19.89} & 22.44\\
Joint 3DGS & HSI+RGB & \rankthree{20.98} & \rankthree{8.28} & 0.619 & 0.467 & \rankthree{19.66} & \ranktwo{22.48}\\
\midrule
Inter-capture (noise ref.) & -- & 19.93 & 15.21 & 0.480 & 0.262 & 16.46 & 27.01\\
Quantisation (reference) & -- & 36.73 & 2.19 & 0.953 & 0.075 & 35.63 & 37.64\\
\bottomrule
\end{tabular}}
\end{table}

\begin{figure*}[t]
\centering
\input{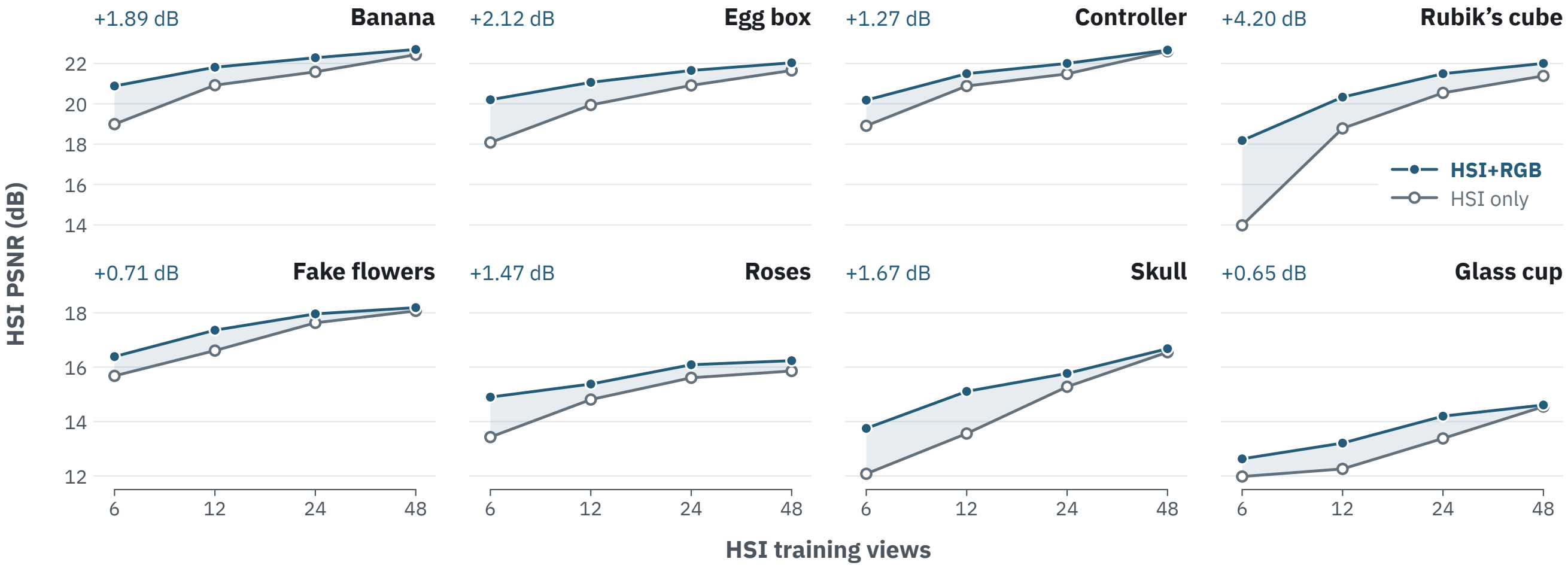}
\caption{\textbf{RGB improves sparse-view hyperspectral reconstruction.} Held-out HSI PSNR against the number of HSI training views, for hyperspectral-only 3DGS and the joint model with all 42 RGB images (HSI+RGB). More objects are shown in the supplement.}
\label{fig:sparse}
\vspace{-5pt}
\end{figure*}
We first evaluate hyperspectral novel-view synthesis using dense spectral observations.
We also report two reference measurements. ``Inter-capture'' compares a single measurement of each held-out view against the mean of its other four repeated snapshots for the same view. This characterises capture variability. The benchmark target instead averages all five snapshots.
``Quantisation'' instead maps the ground truth image to a 36-component PCA projection of the spectrum and then back to the original dimensionality. This measures the quantisation error introduced by several of the baseline techniques, which use 36-dimensional latent codes.

Across all objects, Mip-NeRF 360 achieves the highest mean PSNR and lowest LPIPS, while MultimodalStudio obtains the lowest spectral angle and highest SSIM (\cref{tab:nvs_hsi}). The leading methods differ by less than 0.5\,dB with 48 training views, so no method clearly dominates. The joint Gaussian model also improves PSNR and spectral angle over its hyperspectral-only counterpart.

Mip-NeRF and the Gaussian models all reconstruct the near-infrared better than the visible channels (+2.9\,dB for Mip-NeRF 360). The inter-capture results suggest that band-dependent noise contributes to this gap, alongside scene appearance and reconstruction error. The halogen lamps emit far more light in the near-infrared than in the blue, so comparing repeated captures against each other scores 16.46\,dB in the visible and 27.01\,dB in the near-infrared. Per-object results, spectral analyses, and qualitative comparisons are provided in the supplement (\suppref{sec:supp_nvs_results,fig:supp_gallery_banana,fig:supp_gallery_objects}).

\begin{figure*}[t]
\centering
\newcommand{\sqs}{\fontsize{5.5}{6.5}\selectfont}
\newcommand{\sqn}{\fontsize{6}{7}\selectfont\bfseries\color{hodink}}
\newcommand{\sqp}[1]{\raisebox{-5.5pt}[\height][0pt]{\includegraphics[width=0.186\textwidth]{figures/nvs6_v3/sq_#1.pdf}}}
\newcommand{\sq}[1]{\includegraphics[width=0.094\textwidth]{figures/nvs6_v3/sq_#1.jpg}}
\setlength{\tabcolsep}{1pt}
\renewcommand{\arraystretch}{0.6}
\figfont\color{hodmute}%
\begin{tabular}{@{}ccccccc@{\hspace{3pt}}c@{\hspace{2pt}}c@{}}
 & \parbox[b]{0.094\textwidth}{\centering\makebox[\linewidth]{\sqn Measured}\\[-2pt]{\sqs\phantom{(HSI)}}} & \parbox[b]{0.094\textwidth}{\centering\makebox[\linewidth]{\sqn HS-NeRF\dag}\\[-2pt]{\sqs (HSI)}} & \parbox[b]{0.094\textwidth}{\centering\makebox[\linewidth]{\sqn Mip-NeRF 360}\\[-2pt]{\sqs (HSI)}} & \parbox[b]{0.094\textwidth}{\centering\makebox[\linewidth]{\sqn 3DGS}\\[-2pt]{\sqs (HSI)}} & \parbox[b]{0.094\textwidth}{\centering\makebox[\linewidth]{\sqn MultimodalStudio}\\[-2pt]{\sqs (HSI+RGB)}} & \parbox[b]{0.094\textwidth}{\centering\makebox[\linewidth]{\sqn Joint (ours)}\\[-2pt]{\sqs (HSI+RGB)}} & \parbox[b]{0.186\textwidth}{\centering\makebox[\linewidth]{\hspace{0.12\linewidth}\sqn Reflectance at the ring}\\[-2pt]{\sqs\phantom{all object pixels}}} & \parbox[b]{0.186\textwidth}{\centering\makebox[\linewidth]{\hspace{0.12\linewidth}\sqn Mean absolute error}\\[-2pt]\makebox[\linewidth]{\hspace{0.12\linewidth}\sqs all object pixels}}\\[2pt]
\rotatebox{90}{\parbox{0.75in}{\centering{\sqn Banana}\\[-1pt]{\sqs 0\textdegree}}} & \sq{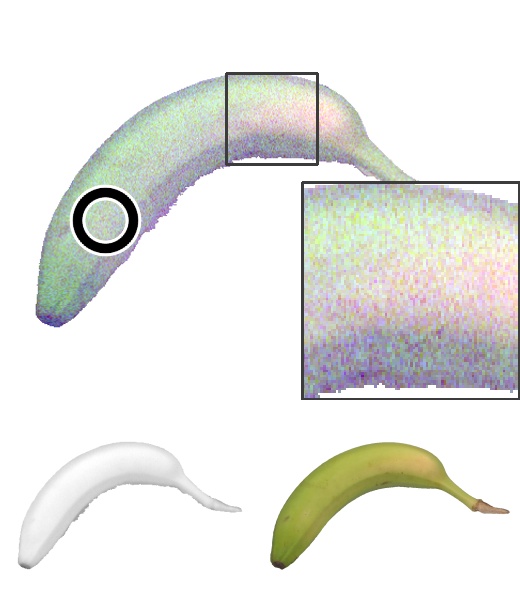} & \sq{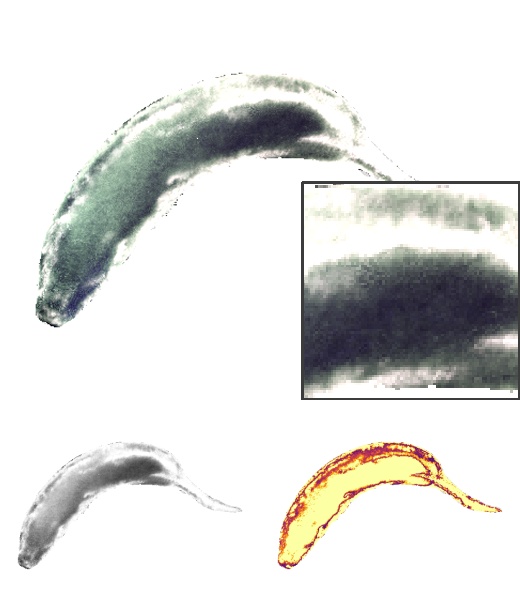} & \sq{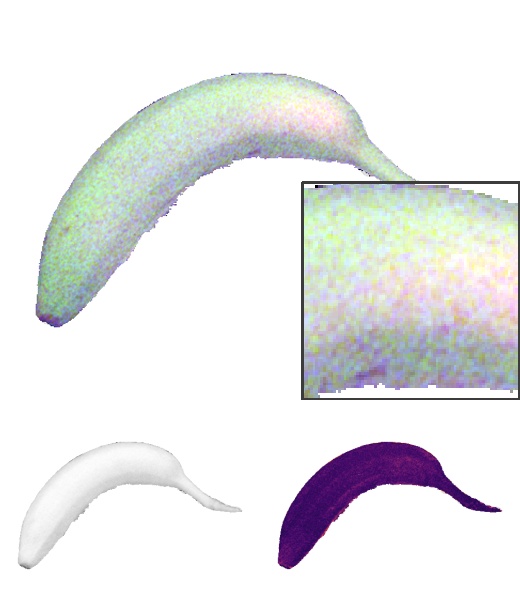} & \sq{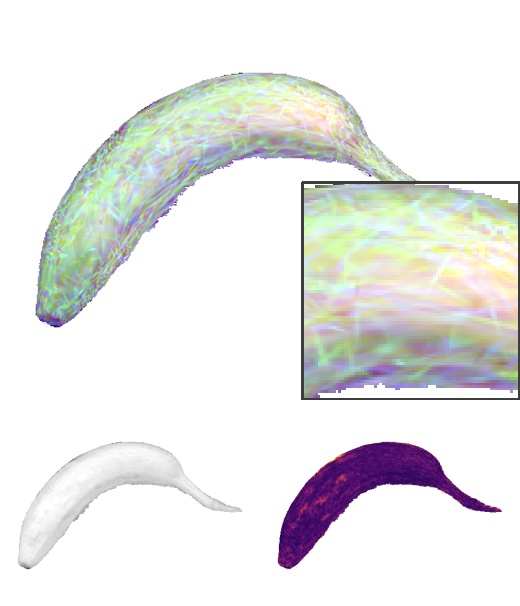} & \sq{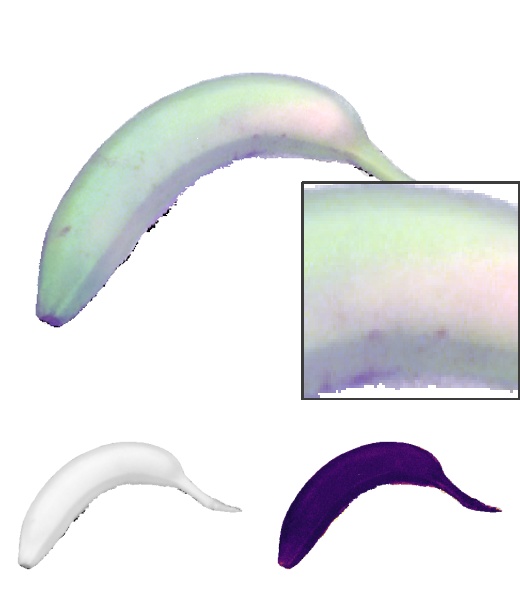} & \sq{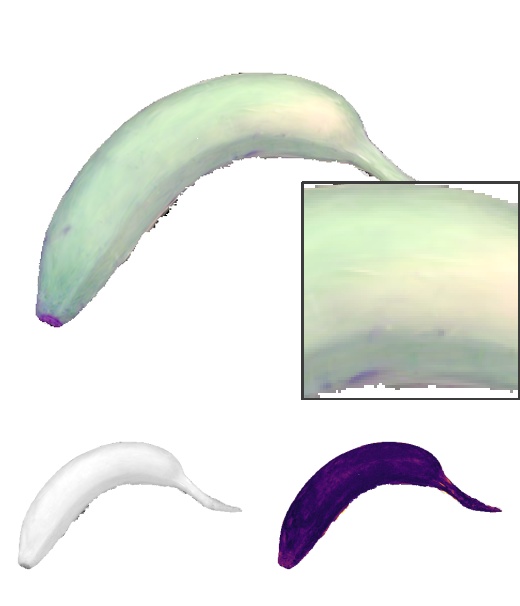} & \sqp{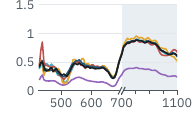} & \sqp{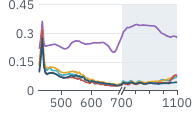}\\[-3.9pt]
 &  & \sqs 9.43\,dB & \sqs 20.84\,dB & \sqs 20.02\,dB & \sqs 20.97\,dB & \sqs\bfseries\color{hodink} 21.73\,dB &  & \\[4.9pt]
\rotatebox{90}{\parbox{0.75in}{\centering{\sqn Egg box}\\[-1pt]{\sqs 60\textdegree}}} & \sq{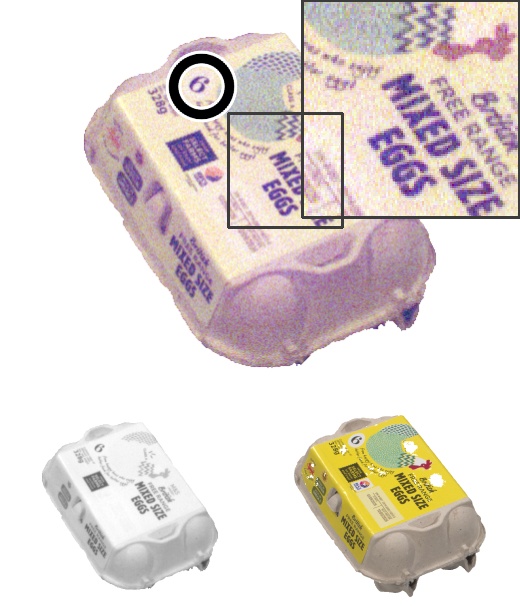} & \sq{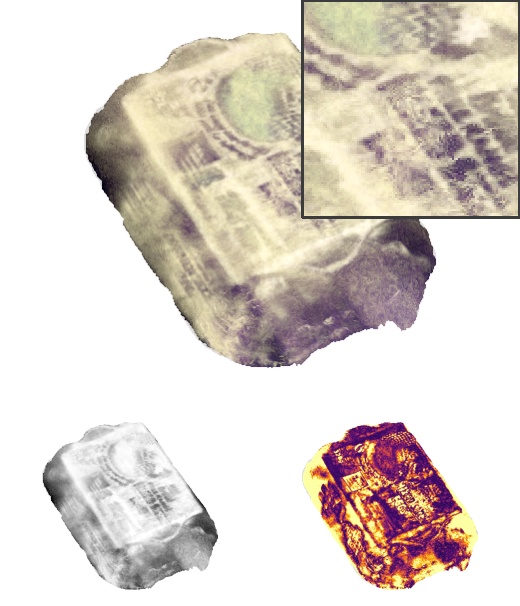} & \sq{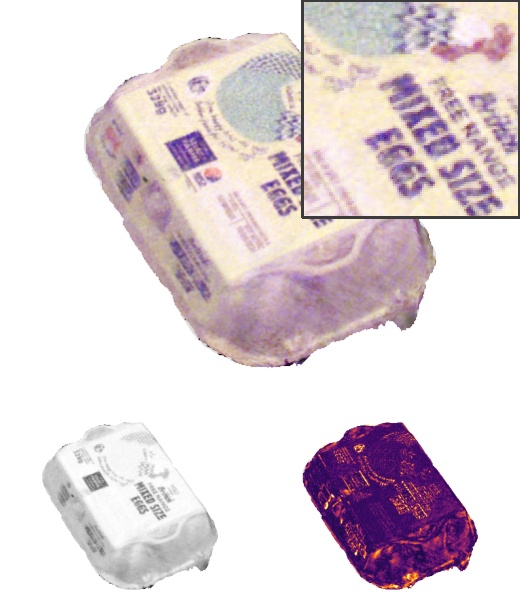} & \sq{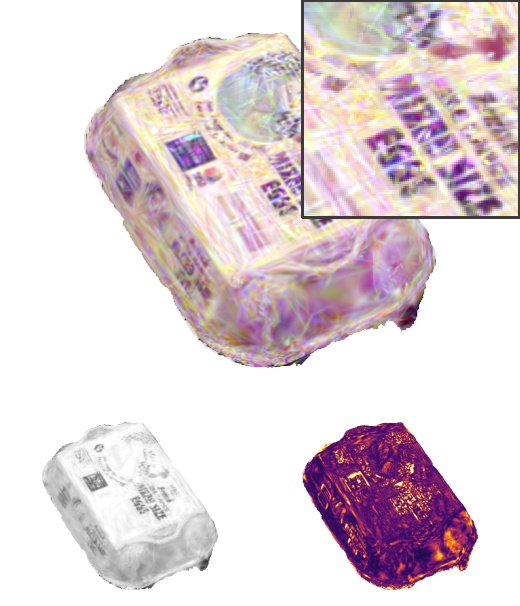} & \sq{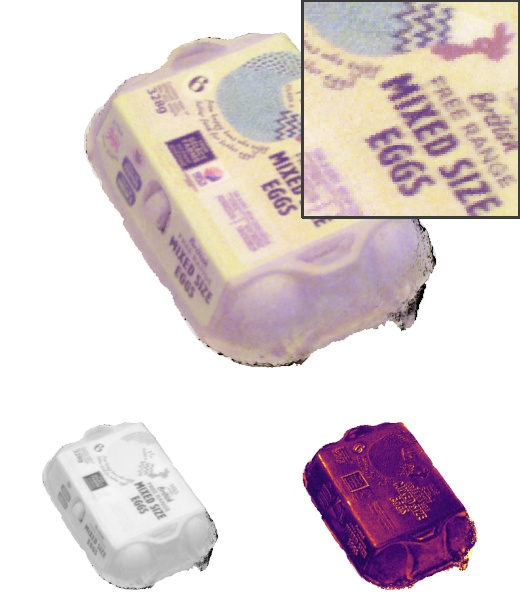} & \sq{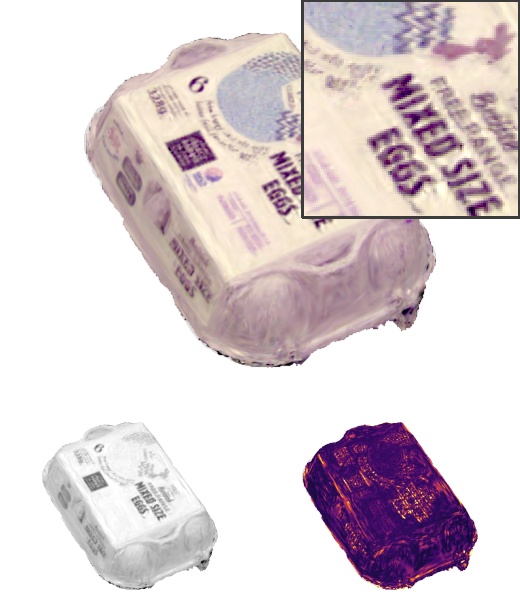} & \sqp{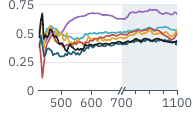} & \sqp{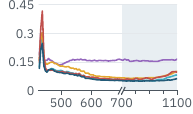}\\[-2pt]
 &  & \sqs 13.81\,dB & \sqs 19.72\,dB & \sqs 17.80\,dB & \sqs 18.69\,dB & \sqs\bfseries\color{hodink} 20.27\,dB &  & \\[3pt]
\rotatebox{90}{\parbox{0.75in}{\centering{\sqn Gloves}\\[-1pt]{\sqs 120\textdegree}}} & \sq{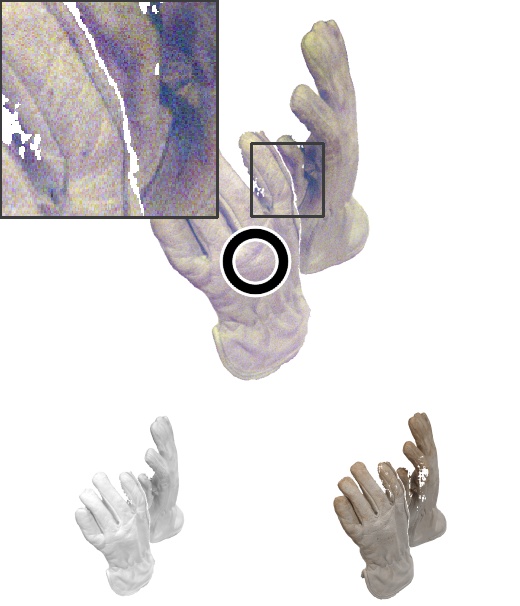} & \sq{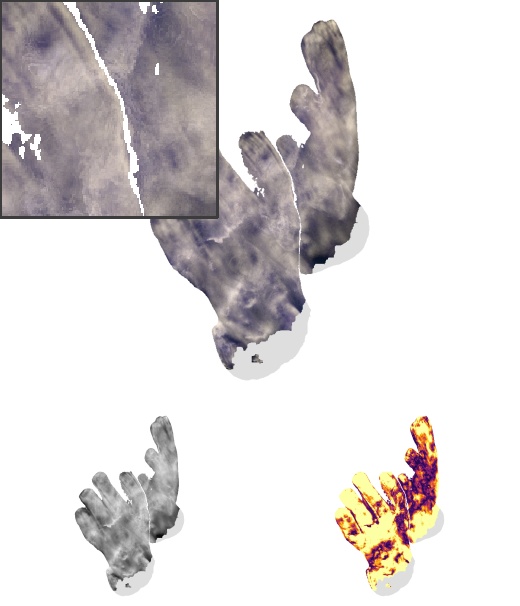} & \sq{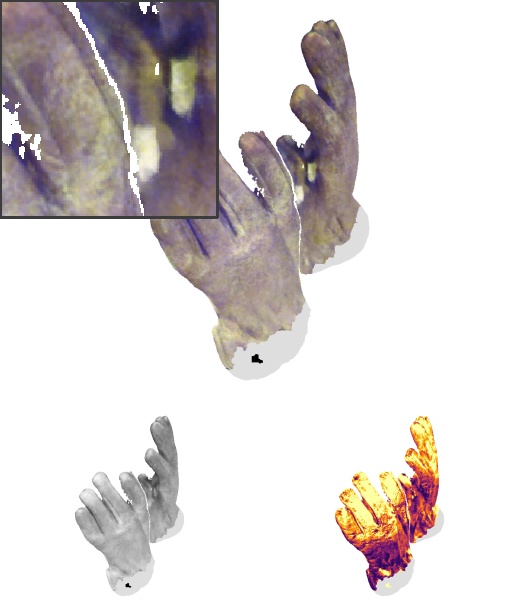} & \sq{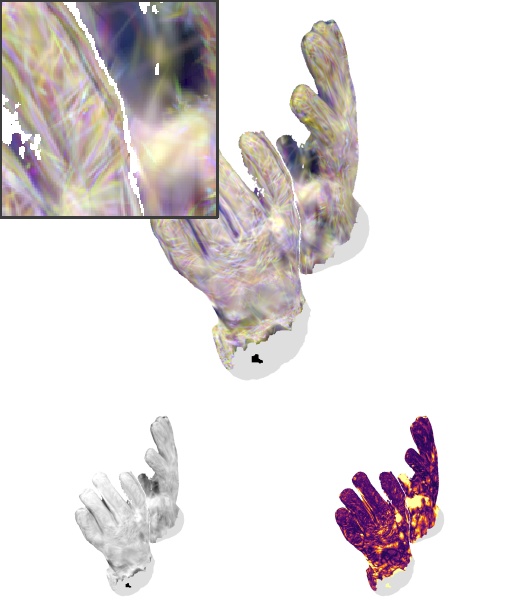} & \sq{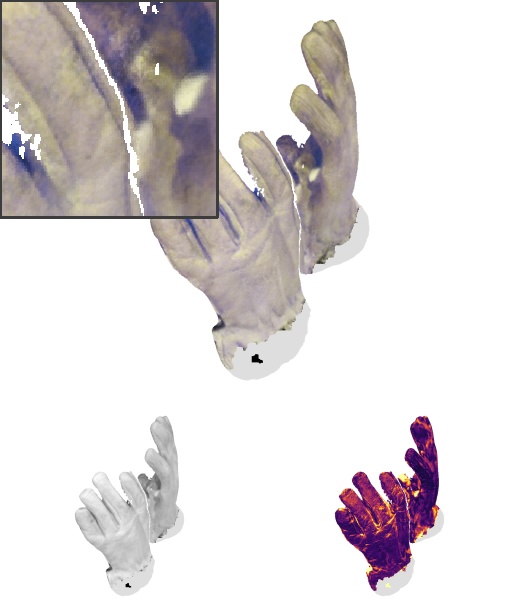} & \sq{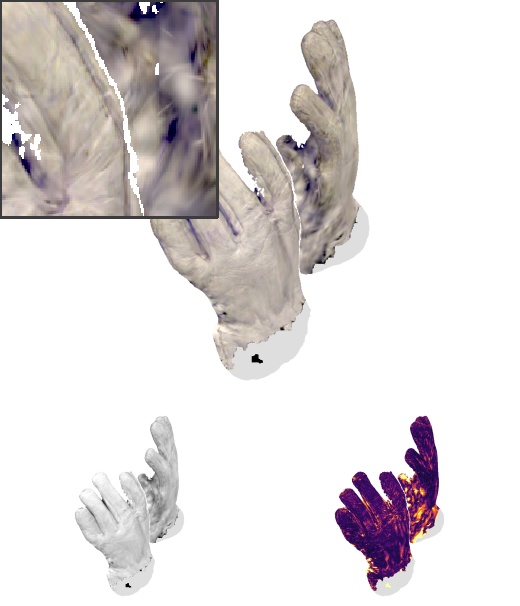} & \sqp{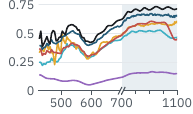} & \sqp{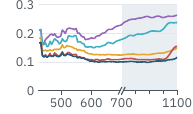}\\[-1.5pt]
 &  & \sqs 10.72\,dB & \sqs 12.24\,dB & \sqs 14.08\,dB & \sqs 15.15\,dB &\sqs\bfseries\color{hodink} 15.20\,dB &  & \\[2.5pt]
\rotatebox{90}{\parbox{0.75in}{\centering{\sqn Roses}\\[-1pt]{\sqs 180\textdegree}}} & \sq{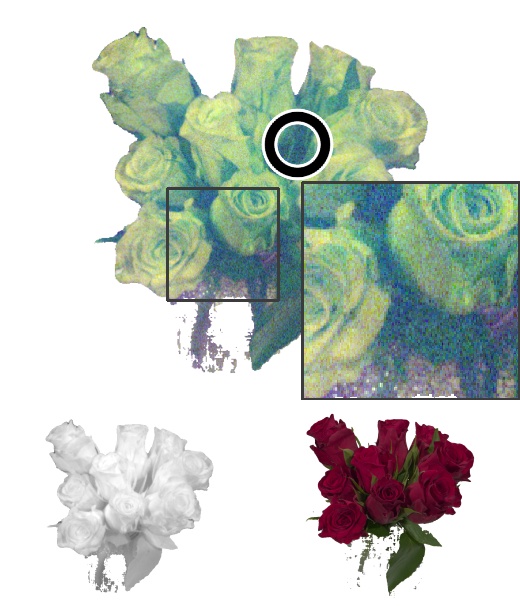} & \sq{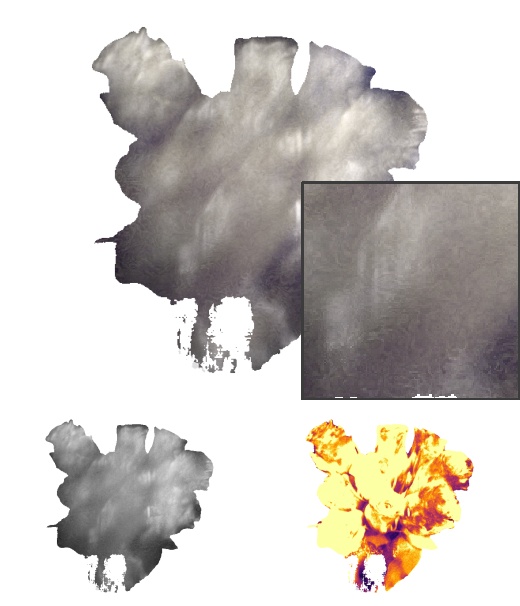} & \sq{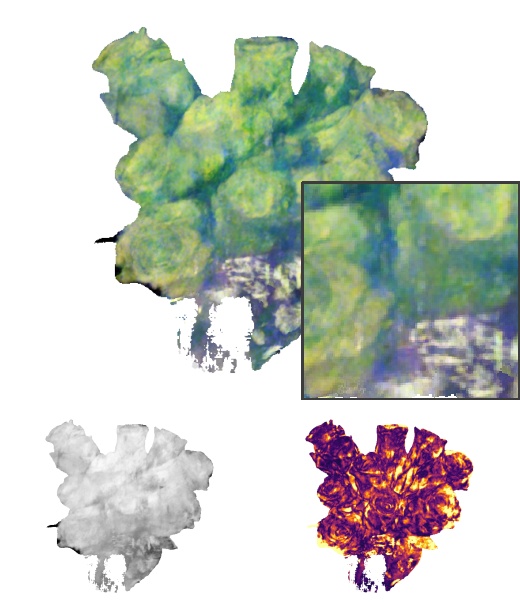} & \sq{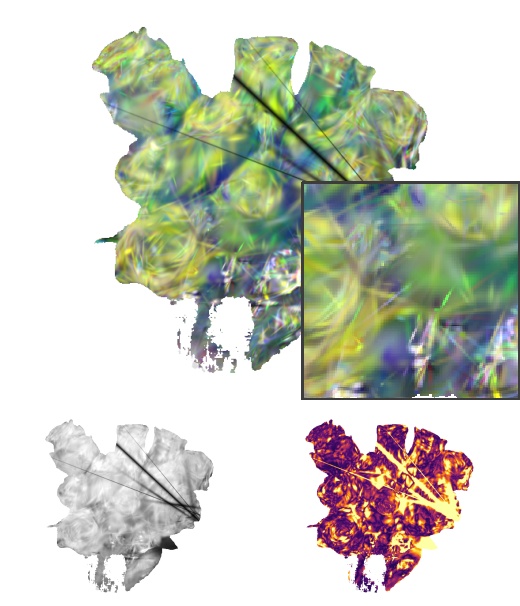} & \sq{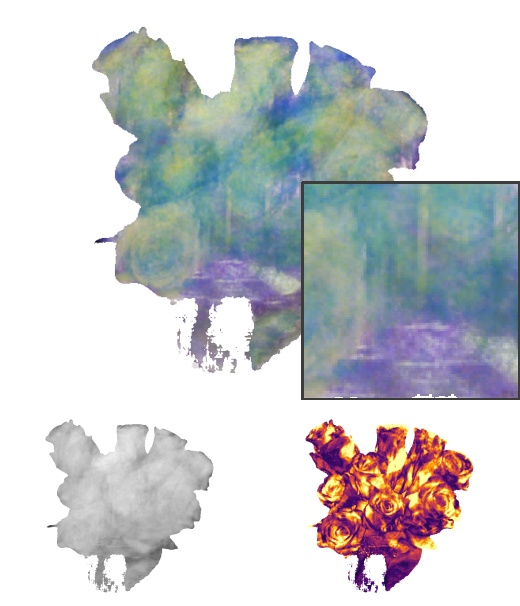} & \sq{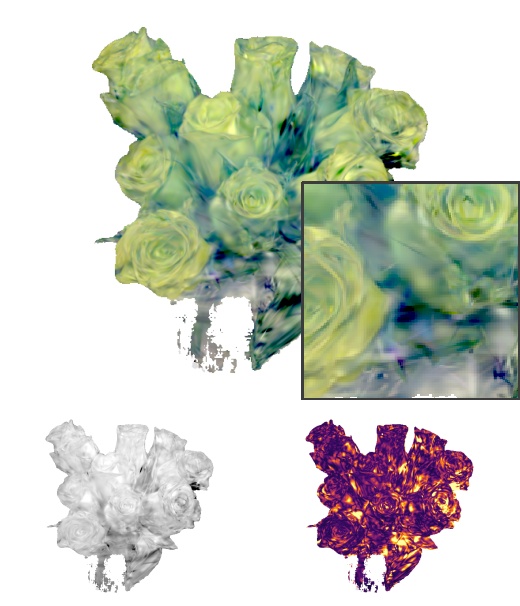} & \sqp{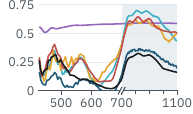} & \sqp{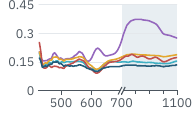}\\[-1.5pt]
 &  & \sqs 9.56\,dB & \sqs 13.51\,dB & \sqs 12.35\,dB & \sqs 13.73\,dB & \sqs\bfseries\color{hodink} 14.27\,dB &  & \\[2.5pt]
\rotatebox{90}{\parbox{0.75in}{\centering{\sqn Fake flowers}\\[-1pt]{\sqs 240\textdegree}}} & \sq{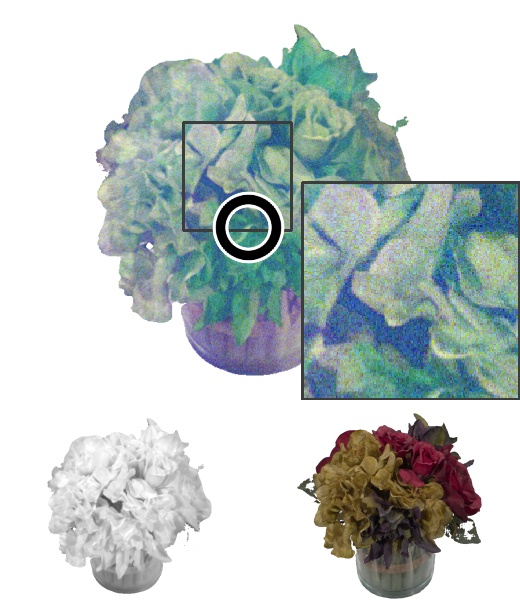} & \sq{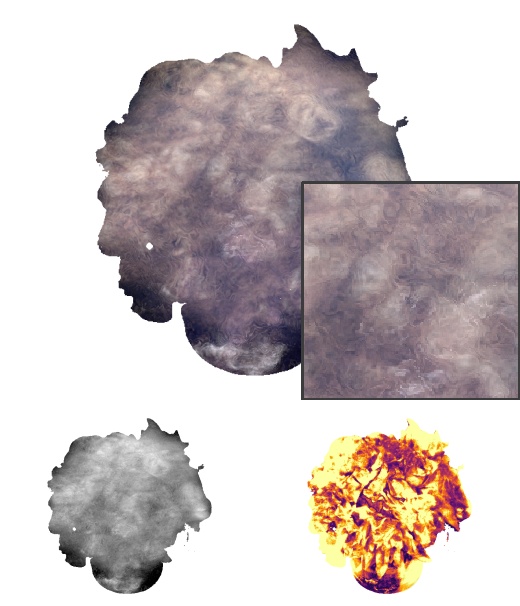} & \sq{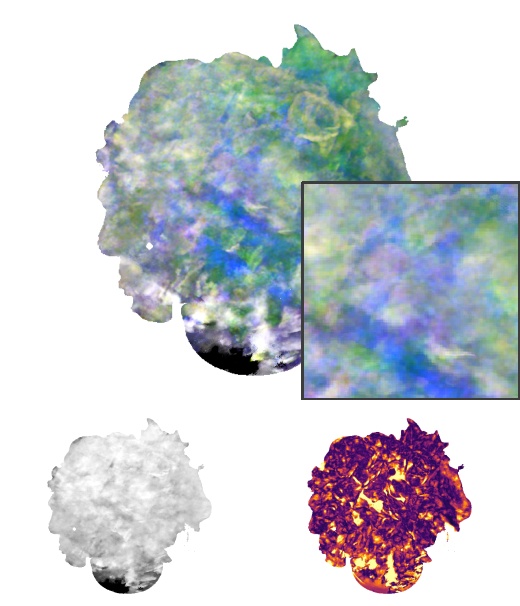} & \sq{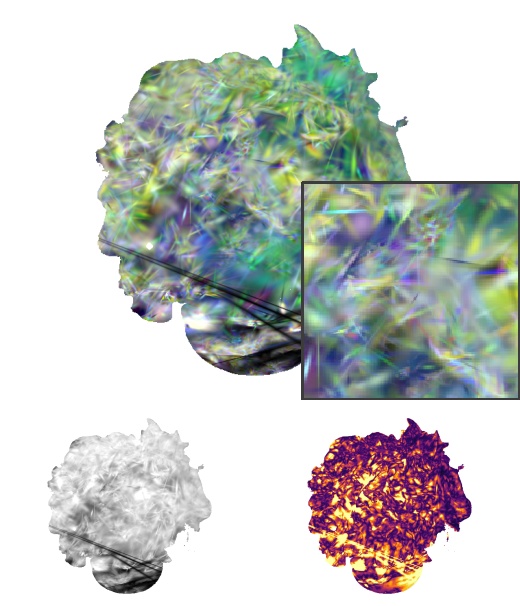} & \sq{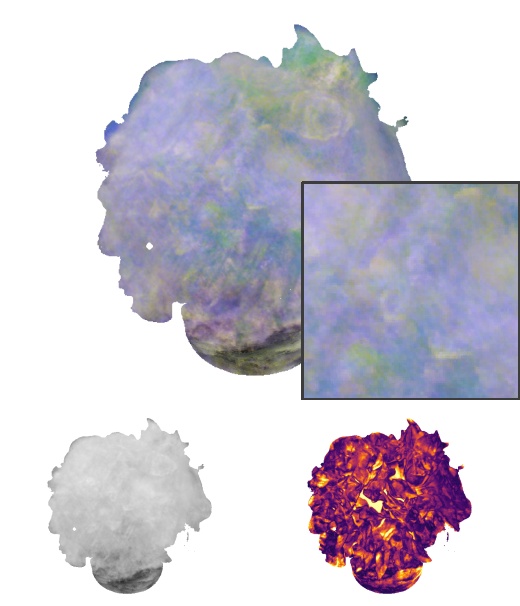} & \sq{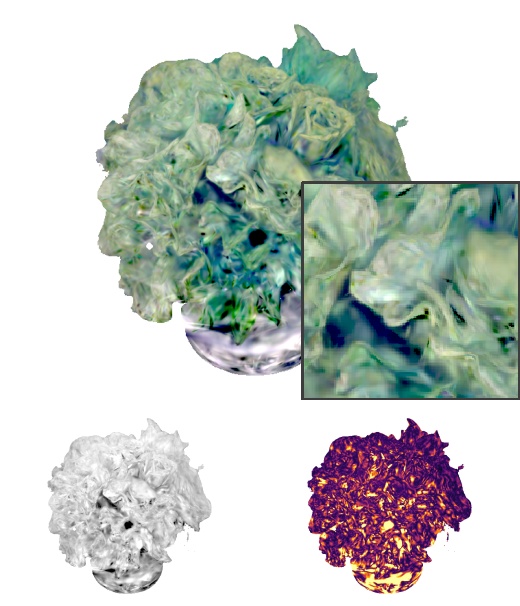} & \sqp{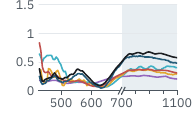} & \sqp{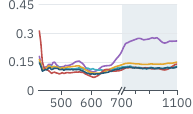}\\[-0.9pt]
 &  & \sqs 11.75\,dB & \sqs 15.80\,dB & \sqs 14.98\,dB & \sqs\bfseries\color{hodink} 16.31\,dB & \sqs 15.57\,dB &  & \\[1.9pt]
\rotatebox{90}{\parbox{0.75in}{\centering{\sqn Skull}\\[-1pt]{\sqs 300\textdegree}}} & \sq{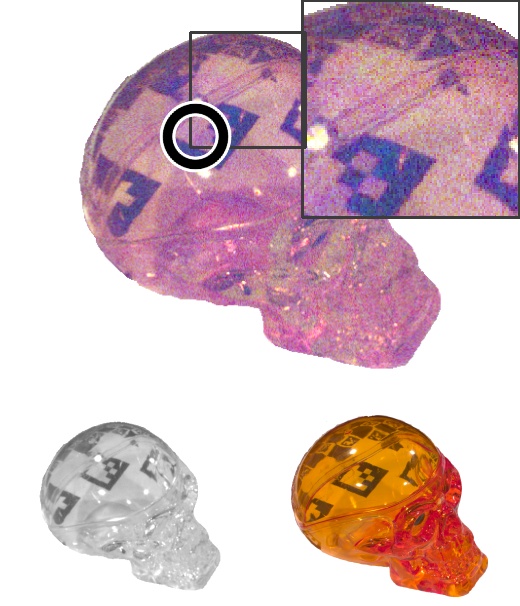} & \sq{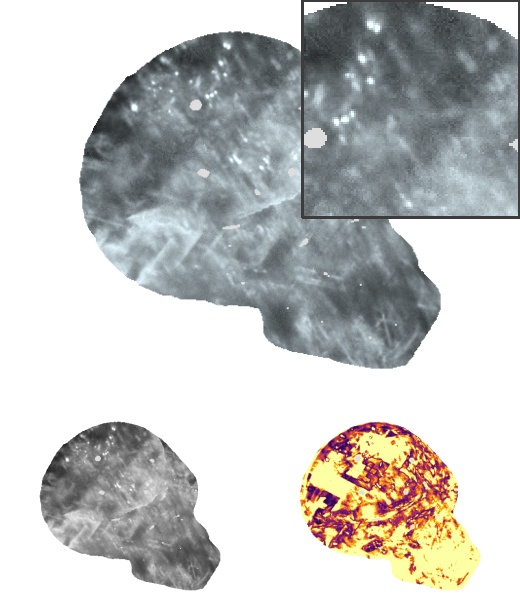} & \sq{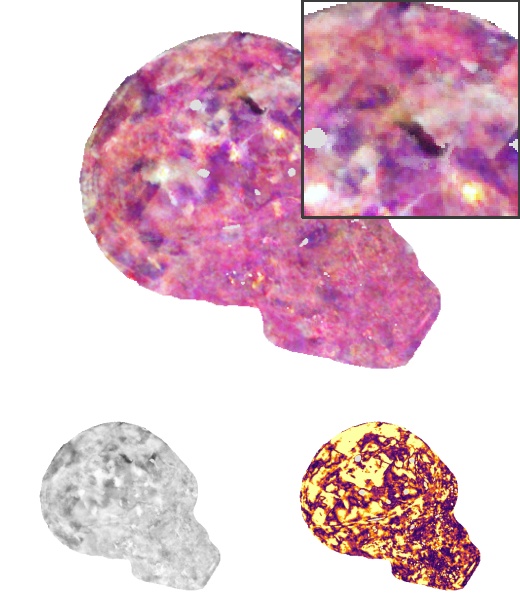} & \sq{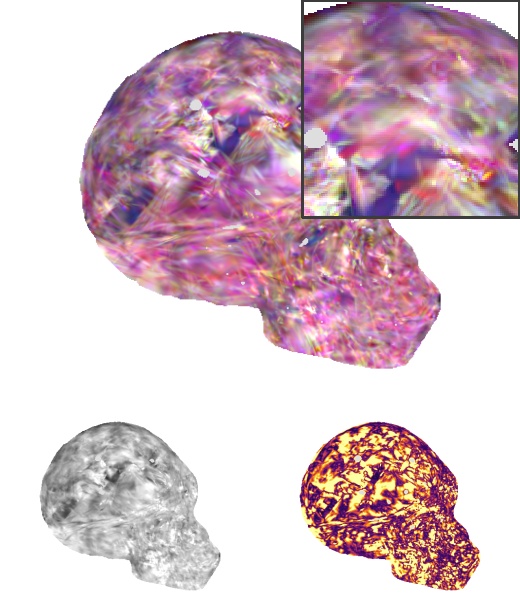} & \sq{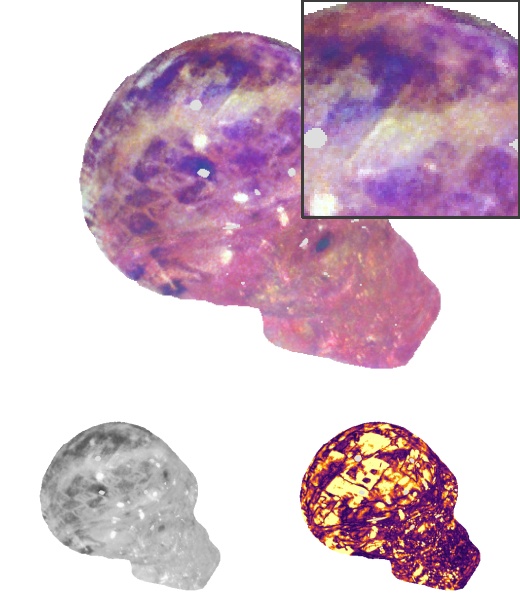} & \sq{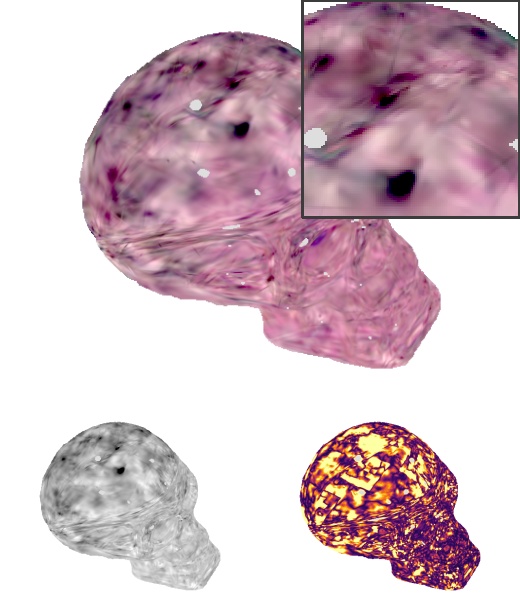} & \sqp{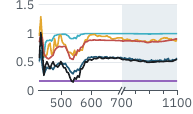} & \sqp{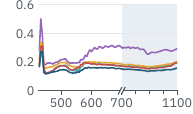}\\[-1.3pt]
 &  & \sqs 9.70\,dB & \sqs 12.91\,dB & \sqs 12.20\,dB & \sqs 12.67\,dB & \sqs\bfseries\color{hodink} 14.02\,dB &  & \\[-0.7pt]
& \multicolumn{6}{c}{\parbox[t]{0.564\textwidth}{\vspace*{1pt}\centering\sqs Each tile shows false colour (650, 550, 450\,nm) with a zoom of the boxed region.\\ \textcolor[gray]{0.871}{\rule{5pt}{4pt}}\,indicates object pixels outside the benchmark mask, where no method was trained or scored.\\ Below each tile are 859\,nm (left) and error (right, \mbox{0\ \includegraphics[width=.045\textwidth,height=4pt]{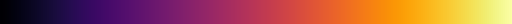}\ 0.25}). Measured shows the RGB view in place of error.}} & \multicolumn{2}{c}{\parbox[t]{0.372\textwidth}{\vspace*{-0.65pt}\centering\makebox[\linewidth]{\hspace{0.06\linewidth}\sqs\bfseries Wavelength (nm)}\\[6.65pt]\sqs\tikz[baseline=-0.6ex]\draw[color={rgb,255:red,26;green,29;blue,33},line width=0.75pt](0,0)--(9pt,0);\,\sqs meas.\ \tikz[baseline=-0.6ex]\draw[color={rgb,255:red,148;green,103;blue,189},line width=0.75pt](0,0)--(9pt,0);\,\sqs HS-NeRF\ \tikz[baseline=-0.6ex]\draw[color={rgb,255:red,63;green,176;blue,196},line width=0.75pt](0,0)--(9pt,0);\,\sqs Mip\ \tikz[baseline=-0.6ex]\draw[color={rgb,255:red,227;green,167;blue,47},line width=0.75pt](0,0)--(9pt,0);\,\sqs 3DGS\ \tikz[baseline=-0.6ex]\draw[color={rgb,255:red,192;green,80;blue,77},line width=0.75pt](0,0)--(9pt,0);\,\sqs MMS\ \tikz[baseline=-0.6ex]\draw[color={rgb,255:red,36;green,91;blue,120},line width=0.75pt](0,0)--(9pt,0);\,\sqs joint}}\\
\end{tabular}

\vspace{-3pt}
\caption{\textbf{Sparse-view hyperspectral reconstruction.} Held-out predictions from six HSI views, with and without RGB. We show false colour (650, 550, 450\,nm), the 859\,nm band, mean absolute error from 425\,nm, and the reflectance at the ringed point.}
\label{fig:sparse_qual}
\vspace{-6pt}
\end{figure*}

\subsection{Sparse-View Cross-Modal Reconstruction}
\label{sec:results_cross}
\begin{table}[t]
\centering
\caption{\textbf{Hyperspectral novel-view synthesis with six training views}, mean over objects. Columns, shading and last two rows as \cref{tab:nvs_hsi}.}
\label{tab:nvs_sparse}
\footnotesize
\setlength{\tabcolsep}{2.6pt}
\resizebox{\columnwidth}{!}{%
\begin{tabular}{@{}l l c c c c c c@{}}
\toprule
Method & Input & PSNR $\uparrow$ & SAM $\downarrow$ & SSIM $\uparrow$ & LPIPS $\downarrow$ & VIS & NIR\\
\midrule
HS-NeRF\dag & HSI & 11.29 & 17.21 & 0.205 & 0.609 & 12.77 & 10.52\\
Mip-NeRF 360 & HSI & \rankthree{18.07} & 13.27 & \rankthree{0.470} & \ranktwo{0.426} & \rankthree{17.35} & \rankthree{18.79}\\
3DGS & HSI & 17.63 & \ranktwo{12.54} & 0.452 & 0.531 & 16.82 & 18.39\\
MultimodalStudio & HSI+RGB & \ranktwo{18.49} & \rankthree{12.76} & \rankone{0.552} & \rankone{0.384} & \ranktwo{17.60} & \ranktwo{19.33}\\
Joint 3DGS & HSI+RGB & \rankone{19.25} & \rankone{10.99} & \ranktwo{0.530} & \rankthree{0.504} & \rankone{18.62} & \rankone{19.76}\\
\midrule
Inter-capture (noise ref.) & -- & 20.46 & 16.43 & 0.506 & 0.256 & 16.99 & 27.49\\
Quantisation (reference) & -- & 36.99 & 2.41 & 0.957 & 0.072 & 36.11 & 37.65\\
\bottomrule
\end{tabular}}
\vspace{-5pt}
\end{table}

\begin{table}[t]
\centering
\caption{\textbf{Hyperspectral views and RGB reconstruction.} Held-out RGB PSNR (dB) by RGB (rows) and HSI views (columns). Blue/orange indicate gains/losses over RGB-only reconstruction. More objects: \cref{fig:supp_grids}.}
\label{tab:cross_two}
\footnotesize
\setlength{\tabcolsep}{3.5pt}
\begin{tabular}{@{}c|ccccc@{}}
\toprule
RGB\,$\downarrow$ HSI\,$\rightarrow$ & 0 & 6 & 12 & 24 & 48\\\midrule
\multicolumn{6}{@{}l}{\textbf{Banana}}\\
6 & 22.22 & \gaincell{22.79}{0.57} & \gaincell{22.90}{0.68} & \gaincell{23.00}{0.78} & \gaincell{22.98}{0.76}\\
11 & 23.62 & \gaincell{23.86}{0.24} & \gaincell{23.99}{0.37} & \gaincell{24.03}{0.41} & \gaincell{24.02}{0.40}\\
21 & 25.29 & \gaincell{25.17}{-0.12} & \gaincell{25.37}{0.08} & \gaincell{25.39}{0.10} & \gaincell{25.50}{0.21}\\
42 & 26.85 & \gaincell{26.91}{0.06} & \gaincell{26.82}{-0.03} & \gaincell{26.76}{-0.09} & \gaincell{26.71}{-0.14}\\
\midrule
\multicolumn{6}{@{}l}{\textbf{Egg box}}\\
6 & 20.70 & \gaincell{21.63}{0.93} & \gaincell{22.08}{1.38} & \gaincell{22.45}{1.75} & \gaincell{22.64}{1.94}\\
11 & 23.13 & \gaincell{23.37}{0.24} & \gaincell{23.70}{0.57} & \gaincell{23.95}{0.82} & \gaincell{24.48}{1.35}\\
21 & 24.64 & \gaincell{24.87}{0.23} & \gaincell{24.99}{0.35} & \gaincell{25.15}{0.51} & \gaincell{25.32}{0.68}\\
42 & 26.64 & \gaincell{26.63}{-0.01} & \gaincell{26.67}{0.03} & \gaincell{26.74}{0.10} & \gaincell{26.61}{-0.03}\\
\midrule
\multicolumn{6}{@{}l}{\textbf{Controller}}\\
6 & 18.22 & \gaincell{18.96}{0.74} & \gaincell{19.15}{0.93} & \gaincell{19.25}{1.03} & \gaincell{19.51}{1.29}\\
11 & 20.02 & \gaincell{19.93}{-0.09} & \gaincell{20.06}{0.04} & \gaincell{20.29}{0.27} & \gaincell{20.44}{0.42}\\
21 & 21.46 & \gaincell{21.57}{0.11} & \gaincell{21.53}{0.07} & \gaincell{21.64}{0.18} & \gaincell{21.77}{0.31}\\
42 & 22.68 & \gaincell{22.70}{0.02} & \gaincell{22.77}{0.09} & \gaincell{22.70}{0.02} & \gaincell{22.97}{0.29}\\
\midrule
\multicolumn{6}{@{}l}{\textbf{Rubik's cube}}\\
6 & 11.31 & \gaincell{12.61}{1.30} & \gaincell{16.21}{4.90} & \gaincell{16.63}{5.32} & \gaincell{17.12}{5.81}\\
11 & 17.36 & \gaincell{18.30}{0.94} & \gaincell{18.96}{1.60} & \gaincell{19.60}{2.24} & \gaincell{19.83}{2.47}\\
21 & 20.35 & \gaincell{20.76}{0.41} & \gaincell{21.14}{0.79} & \gaincell{21.31}{0.96} & \gaincell{20.99}{0.64}\\
42 & 22.94 & \gaincell{23.01}{0.07} & \gaincell{22.59}{-0.35} & \gaincell{23.09}{0.15} & \gaincell{22.78}{-0.16}\\
\bottomrule
\end{tabular}
\vspace{-7pt}
\end{table}

\begin{table}[t]
\centering
\caption{\textbf{RGB views and hyperspectral reconstruction.} Held-out HSI PSNR (dB, from 425\,nm) by HSI views (rows) and RGB images (columns). Colours as in \cref{tab:cross_two}; more objects in \cref{fig:supp_grids_hsi}.}
\label{tab:cross_rgb_hsi}
\footnotesize
\setlength{\tabcolsep}{3.5pt}
\begin{tabular}{@{}c|ccccc@{}}
\toprule
HSI\,$\downarrow$ RGB\,$\rightarrow$ & 0 & 6 & 11 & 21 & 42\\\midrule
\multicolumn{6}{@{}l}{\textbf{Banana}}\\
6 & 18.99 & \gaincell{20.36}{1.37} & \gaincell{20.69}{1.70} & \gaincell{20.94}{1.95} & \gaincell{20.86}{1.87}\\
12 & 20.92 & \gaincell{21.88}{0.96} & \gaincell{21.80}{0.88} & \gaincell{21.93}{1.01} & \gaincell{21.78}{0.86}\\
24 & 21.58 & \gaincell{22.36}{0.78} & \gaincell{22.35}{0.77} & \gaincell{22.33}{0.75} & \gaincell{22.28}{0.70}\\
48 & 22.43 & \gaincell{22.76}{0.33} & \gaincell{22.80}{0.37} & \gaincell{22.83}{0.40} & \gaincell{22.66}{0.23}\\
\midrule
\multicolumn{6}{@{}l}{\textbf{Egg box}}\\
6 & 18.08 & \gaincell{19.77}{1.69} & \gaincell{19.82}{1.74} & \gaincell{20.00}{1.92} & \gaincell{20.16}{2.08}\\
12 & 19.94 & \gaincell{21.00}{1.06} & \gaincell{21.00}{1.06} & \gaincell{20.98}{1.04} & \gaincell{21.07}{1.13}\\
24 & 20.91 & \gaincell{21.78}{0.87} & \gaincell{21.71}{0.80} & \gaincell{21.69}{0.78} & \gaincell{21.66}{0.75}\\
48 & 21.65 & \gaincell{22.21}{0.56} & \gaincell{22.20}{0.55} & \gaincell{22.12}{0.47} & \gaincell{22.04}{0.39}\\
\midrule
\multicolumn{6}{@{}l}{\textbf{Controller}}\\
6 & 18.91 & \gaincell{19.79}{0.88} & \gaincell{19.76}{0.85} & \gaincell{20.07}{1.16} & \gaincell{20.23}{1.32}\\
12 & 20.88 & \gaincell{21.49}{0.61} & \gaincell{21.27}{0.39} & \gaincell{21.56}{0.68} & \gaincell{21.45}{0.57}\\
24 & 21.48 & \gaincell{22.00}{0.52} & \gaincell{21.97}{0.49} & \gaincell{22.04}{0.56} & \gaincell{22.14}{0.66}\\
48 & 22.60 & \gaincell{22.69}{0.09} & \gaincell{22.59}{-0.01} & \gaincell{22.73}{0.13} & \gaincell{22.73}{0.13}\\
\midrule
\multicolumn{6}{@{}l}{\textbf{Rubik's cube}}\\
6 & 13.98 & \gaincell{13.88}{-0.10} & \gaincell{16.95}{2.97} & \gaincell{17.23}{3.25} & \gaincell{18.13}{4.15}\\
12 & 18.78 & \gaincell{19.24}{0.46} & \gaincell{19.52}{0.74} & \gaincell{19.73}{0.95} & \gaincell{20.29}{1.51}\\
24 & 20.54 & \gaincell{21.33}{0.79} & \gaincell{21.34}{0.80} & \gaincell{21.22}{0.68} & \gaincell{21.48}{0.94}\\
48 & 21.38 & \gaincell{22.20}{0.82} & \gaincell{22.22}{0.84} & \gaincell{22.12}{0.74} & \gaincell{21.93}{0.55}\\
\bottomrule
\end{tabular}
\vspace{10pt}
\end{table}

We next investigate whether RGB and hyperspectral measurements provide complementary supervision when observations are sparse. MultimodalStudio~\cite{mms} showed that RGB images improve a sparsely sampled 8-band multispectral modality. HOD enables the same test for 141-band VIS--NIR hyperspectral data. \Cref{fig:sparse,tab:nvs_sparse} compare hyperspectral-only Gaussian splatting against the joint model as the number of hyperspectral training views varies.

With six hyperspectral views and 42 RGB images, joint reconstruction improves held-out hyperspectral PSNR by 1.6\,dB on average relative to hyperspectral-only 3DGS. Qualitative examples are shown in \cref{fig:sparse_qual}. On some objects, such as Rubik's cube, the gain reaches 4.2\,dB. This indicates that the slower and more costly HSI data can be effectively supported by larger amounts of compact and easy-to-capture RGB. The benefit of this decreases as progressively larger numbers of hyperspectral views are added.

Interestingly, improvements from RGB supervision extend into the near-infrared, where RGB provides no direct measurements. One possible explanation is that the shared representation benefits from additional geometric constraints. The joint model also achieves the lowest spectral angle.

The complementary benefit is also observed for RGB novel-view synthesis. Adding 48 hyperspectral views to small numbers of RGB training images improves RGB PSNR (\suppref{tab:hsi_helps_rgb}). With large numbers of RGB images, the improvement is smaller and may vary by object (\suppref{tab:nvs_rgb}). Thus, additional observations from either modality are most beneficial when views of the target modality are limited. \Cref{tab:cross_two,tab:cross_rgb_hsi} report the two directions across view counts. Supplementary ablations examine each modality's contribution to geometry (\suppref{sec:supp_ablation}).

\begin{figure}[t]
\centering
\vspace*{4pt}
\providecommand{\sqs}{}\renewcommand{\sqs}{\fontsize{5.5}{6.5}\selectfont}
\providecommand{\sqn}{}\renewcommand{\sqn}{\fontsize{5.5}{6.5}\selectfont\bfseries\color{hodink}}
\figfont\color{hodmute}%
\setlength{\tabcolsep}{0.5pt}\renewcommand{\arraystretch}{0.6}
\begin{tabular}{@{}ccccccc@{}}
\sqn RGB input & \sqn Measured & \sqn Lin.\ LS & \sqn MST++ & \sqn Restormer & \sqn M3SR & \sqn HYDRA\\[1pt]
\includegraphics[width=0.139\linewidth]{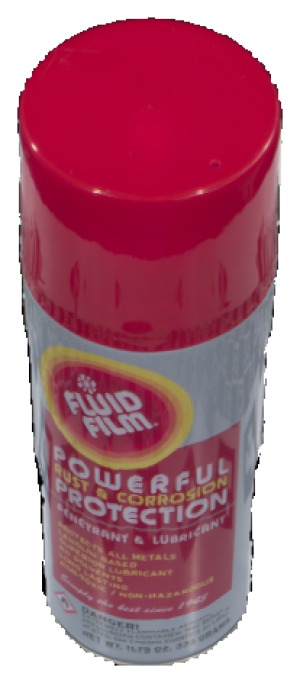} & \includegraphics[width=0.139\linewidth]{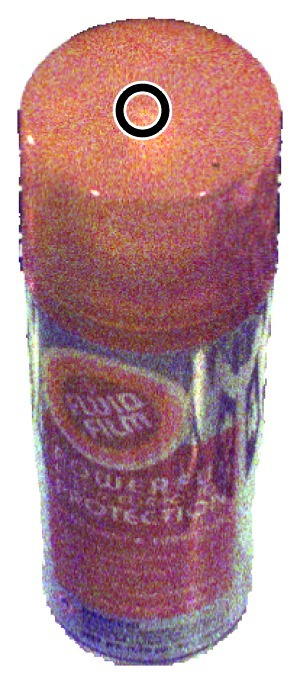} & \includegraphics[width=0.139\linewidth]{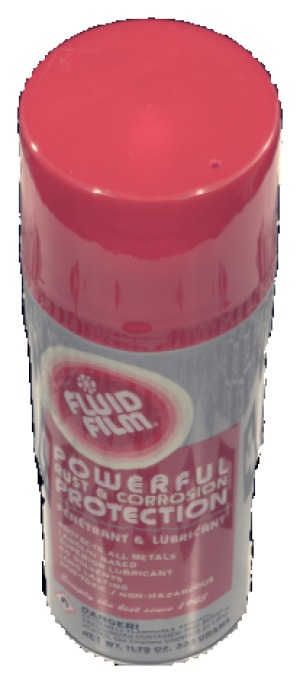} & \includegraphics[width=0.139\linewidth]{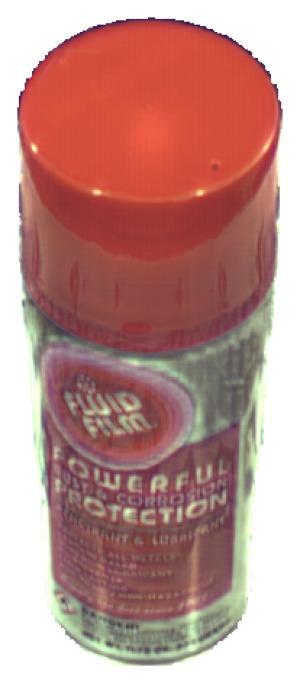} & \includegraphics[width=0.139\linewidth]{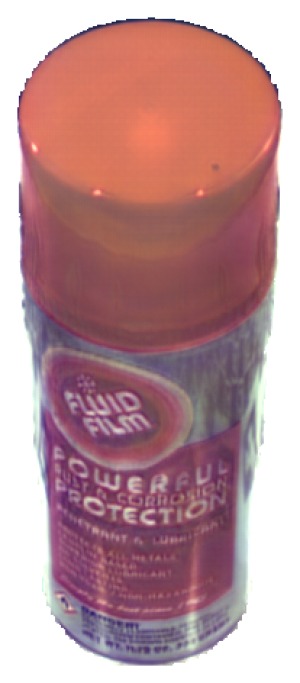} & \includegraphics[width=0.139\linewidth]{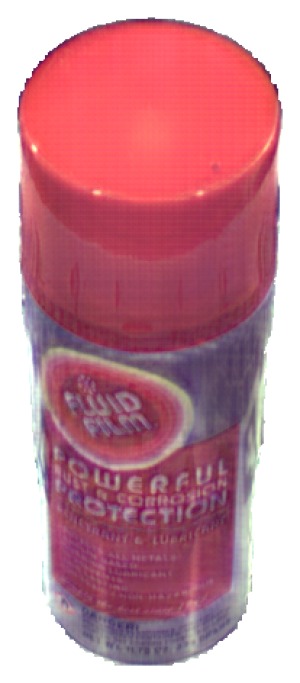} & \includegraphics[width=0.139\linewidth]{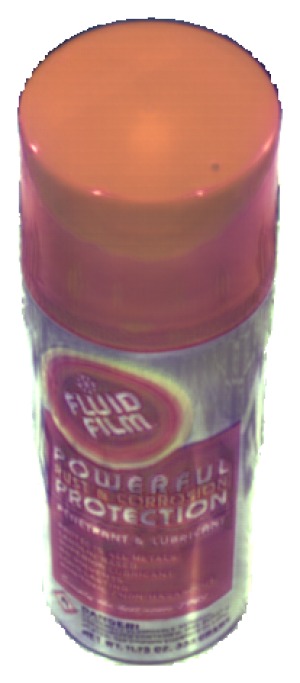}\\
 & \includegraphics[width=0.139\linewidth]{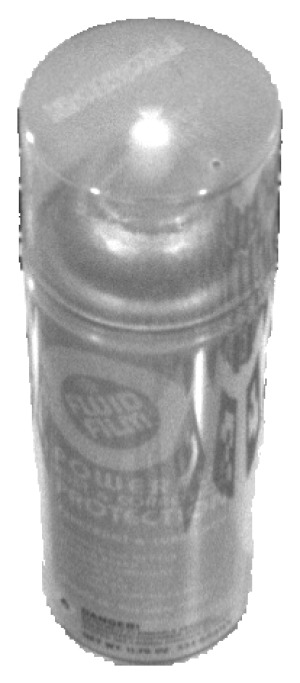} & \includegraphics[width=0.139\linewidth]{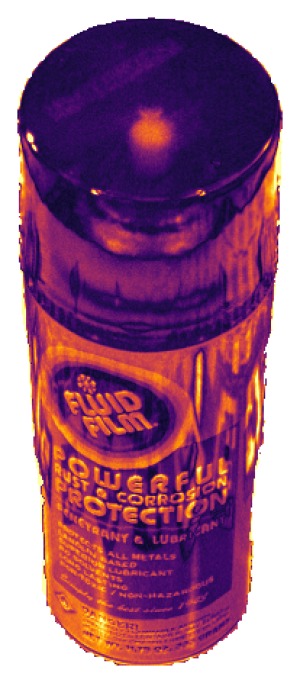} & \includegraphics[width=0.139\linewidth]{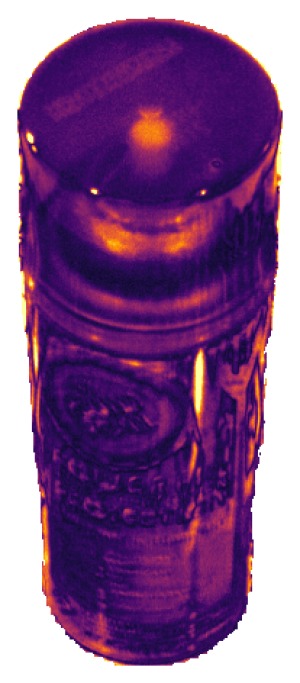} & \includegraphics[width=0.139\linewidth]{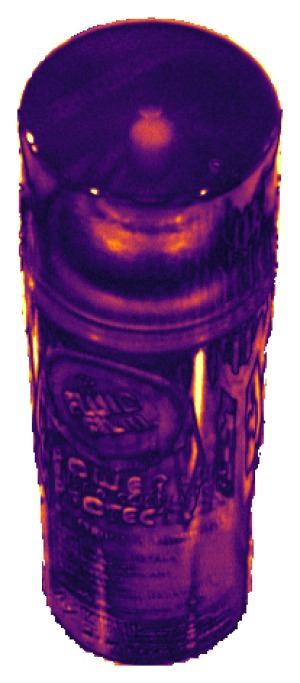} & \includegraphics[width=0.139\linewidth]{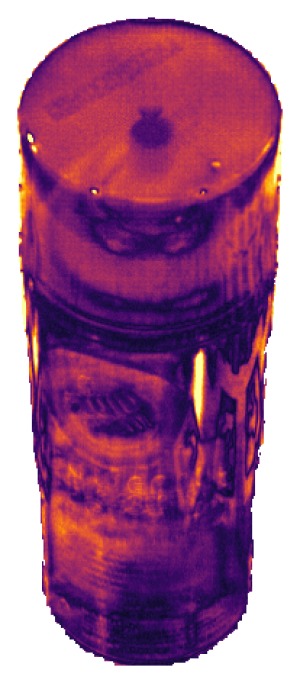} & \includegraphics[width=0.139\linewidth]{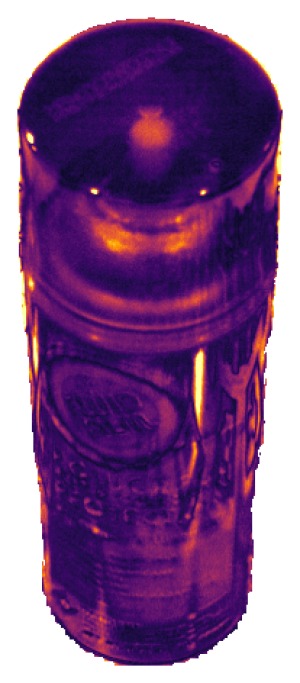}\\
 & \sqs 860\,nm & \sqs 19.0\,dB & \sqs 21.3\,dB & \sqs\bfseries\color{hodink} 22.1\,dB & \sqs 19.4\,dB & \sqs 21.7\,dB\\[8pt]
\multicolumn{7}{c}{\parbox[b]{0.495\linewidth}{\centering\makebox[\linewidth]{\hspace{0.0945\linewidth}\sqn Reflectance at the ring}\\[-2pt]\makebox[\linewidth]{\hspace{0.0945\linewidth}\sqs \phantom{all valid pixels}}}\hfill\parbox[b]{0.495\linewidth}{\centering\makebox[\linewidth]{\hspace{0.0945\linewidth}\sqn Mean absolute error}\\[-2pt]\makebox[\linewidth]{\hspace{0.0945\linewidth}\sqs all valid pixels}}}\\[1pt]
\multicolumn{7}{c}{\includegraphics[width=0.495\linewidth]{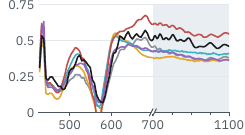}\hfill\includegraphics[width=0.495\linewidth]{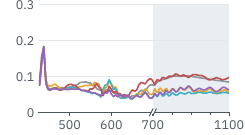}}\\[2pt]
\multicolumn{7}{c}{\makebox[\linewidth]{\hspace{0.0468\linewidth}\sqs\bfseries Wavelength (nm)}}\\[4pt]
\multicolumn{7}{c}{\sqs\tikz[baseline=-0.6ex]\draw[color={rgb,255:red,26;green,29;blue,33},line width=0.75pt](0,0)--(9pt,0);\,\sqs Measured\ \tikz[baseline=-0.6ex]\draw[color={rgb,255:red,138;green,147;blue,155},line width=0.75pt](0,0)--(9pt,0);\,\sqs Lin.\ LS\ \tikz[baseline=-0.6ex]\draw[color={rgb,255:red,227;green,167;blue,47},line width=0.75pt](0,0)--(9pt,0);\,\sqs MST++\ \tikz[baseline=-0.6ex]\draw[color={rgb,255:red,63;green,176;blue,196},line width=0.75pt](0,0)--(9pt,0);\,\sqs Restormer\ \tikz[baseline=-0.6ex]\draw[color={rgb,255:red,192;green,80;blue,77},line width=0.75pt](0,0)--(9pt,0);\,\sqs M3SR\ \tikz[baseline=-0.6ex]\draw[color={rgb,255:red,148;green,103;blue,189},line width=0.75pt](0,0)--(9pt,0);\,\sqs HYDRA}\\
\end{tabular}

\vspace{-4pt}
\caption{\textbf{RGB-to-hyperspectral reconstruction on an unseen aerosol can.} False colour (650, 550, 450\,nm), measured 860\,nm band and mean absolute spectral error.}
\label{fig:rgb2hsi_visuals}
\vspace{-6.5pt}
\end{figure}

\subsection{RGB-to-Hyperspectral Reconstruction}
\label{sec:results_rgb2hsi}

Finally, we evaluate whether existing spectral reconstruction methods generalise to previously unseen objects. RGB images are warped to the hyperspectral camera using calibrated geometry and depth maps
(\suppref{sec:supp_rgb2hsi_protocol}).
We compare spectral reconstruction networks, including MST++~\cite{mstpp}, against a least-squares RGB-to-spectrum baseline. Networks are trained on the training objects and evaluated on the held-out test objects. Implementation details are discussed in \suppref{sec:supp_rgb2hsi_protocol}.

\begin{table}[!htb]
\centering
\caption{\textbf{RGB-to-hyperspectral recovery on unseen objects}, mean over objects. Dark to light blue marks first to third per column among methods trained on HOD.
$^\ddagger$ indicates gradient clipping added to prevent training divergence. ``RAW in'' indicates linear RAW input. ``ARAD-1K'' uses the published MST++ weights, trained on ARAD-1K~\cite{mstpp} only (not on HOD), preventing NIR prediction.
}
\label{tab:rgb2hsi}
\footnotesize
\setlength{\tabcolsep}{3pt}
\begin{tabular}{@{}l c c c c c@{}}
\toprule
Method & PSNR$\uparrow$ & SAM$\downarrow$ & VIS PSNR & NIR PSNR & Gain\\
\midrule
Linear (least squares) & 16.03 & 16.44 & 18.28 & 15.45 & 0.99\\
HSCNN+~\cite{hscnnplus} & 15.66 & 15.63 & 17.90 & 15.19 & 0.83\\
HRNet~\cite{hrnet}$^\ddagger$ & 15.92 & 15.48 & 19.37 & 14.92 & 0.89\\
Restormer~\cite{restormer} & \rankthree{16.71} & \rankthree{14.86} & \ranktwo{19.62} & \ranktwo{16.03} & 0.90\\
MST++~\cite{mstpp} & 16.45 & 15.16 & 19.43 & 15.74 & 0.87\\
GMSR~\cite{gmsr} & 16.39 & 15.48 & 19.33 & 15.54 & 0.89\\
M3SR~\cite{m3sr} & \rankone{16.88} & \ranktwo{14.73} & \rankthree{19.44} & \rankone{16.54} & 0.92\\
DiLAST~\cite{dilast} & 16.48 & 15.43 & 19.42 & 15.75 & 0.95\\
HYDRA~\cite{HYDRA} & \ranktwo{16.75} & 15.02 & \rankone{20.02} & \rankthree{15.99} & 0.91\\
\midrule
MST++, RAW in & 16.41 & \rankone{14.64} & 19.29 & 15.69 & 0.88\\
MST++, ARAD-1K & n/a & 30.23 & 15.04 & n/a & 1.01\\
\bottomrule
\end{tabular}
\end{table}

This protocol differs substantially from traditional image-based datasets such as ARAD-1K, where there is substantial overlap between the training and test distributions. 
As a result, the evaluated methods find this task challenging for unseen objects (\cref{tab:rgb2hsi,fig:rgb2hsi_visuals}). 
Performance varies between objects. The five test scenes are listed in \suppref{tab:supp_rgb2hsi_final}.

The difficulty of such a task is particularly pronounced in the near-infrared. For MST++, mean PSNR falls from 19.4\,dB in the visible spectrum to 15.7\,dB in the NIR. This trend is noticeable across the table. This suggests the visible range of wavelengths given by the RGB strongly supports transfer to the VIS spectral region of the HSI. Unlike spectral novel-view synthesis, RGB-to-hyperspectral prediction has no direct measurements constraining these wavelengths. An MST++ model pretrained on ARAD-1K also transfers poorly to HOD (even on the bands it is trained to predict), illustrating the challenges of cross-dataset spectral prediction.

\section{Limitations}
\label{sec:limitations}
Enabling hyperspectral data capture limits the choice of illumination conditions.
Halogen lamps are the practical option to provide illumination from 400 to 1100\,nm. However, their weaker low-wavelength output leaves
the blue bands noisy and compresses their contrast (\suppref{sec:supp_leak}).
Additionally, unlike more compact
light sources, halogen lamps cannot be safely mounted to the turntable because of their
high heat output.  
Although the 4-point setup mitigates the effect of shadows, some specular highlights are inconsistent between views because of this.
\hod therefore trades consistency of lighting in the object-frame for spectral coverage.

\section{Conclusion}
\label{sec:conclusion}
HOD pairs high-resolution RAW photographs with 141-band VIS--NIR measurements across calibrated viewpoints. 
Instrument characterisation and repeated captures
help the community interpret the spectral observations. 
Our benchmarks demonstrate possible future applications in multi-modal novel-view synthesis and RGB-to-hyperspectral prediction. 
The cross-modal experiments show how additional RGB or hyperspectral observations
can provide complementary information sources in a range of settings. 
Together, these resources support further research into spectral perception, probabilistic
cross-modal synthesis~\cite{eventdiffusion}, 3D reconstruction, and spectrally enriched 3D world models~\cite{lu2026splatwam}.

\clearpage
{\small\bibliographystyle{ieeenat_fullname}\bibliography{references}}

\clearpage
\appendix
\raggedbottom
\renewcommand{\thesection}{\Alph{section}}
\counterwithin{figure}{section}
\counterwithin{table}{section}
\renewcommand{\thetable}{\thesection\arabic{table}}
\renewcommand{\thefigure}{\thesection\arabic{figure}}
\setlength{\textfloatsep}{11pt plus 2pt minus 2pt}
\setlength{\dbltextfloatsep}{11pt plus 2pt minus 2pt}
\setlength{\intextsep}{9pt plus 2pt minus 2pt}
\setcounter{dbltopnumber}{4}
\renewcommand{\dblfloatpagefraction}{.6}
\renewcommand{\dbltopfraction}{.75}

\twocolumn[{%
  \begin{center}
    {\Large\bf HOD: The Hyperspectral Object Dataset\par}
    \vspace{4pt}
    {\large Supplementary Material\par}
  \end{center}
  \vspace{1em}
}]

\section{Release Contents}
\label{sec:supp_release}
\Cref{tab:supp_release} lists what \hod ships. The release holds the raw measurements and the calibration they need, and the released tools derive reflectance cubes, RGB images and camera files from them (\cref{sec:products}).

\begin{table}[t]
\centering\footnotesize
\caption{\textbf{Release contents for \hod.}}
\label{tab:supp_release}
\setlength{\tabcolsep}{3pt}
\renewcommand{\arraystretch}{1.25}
\begin{tabularx}{\columnwidth}{@{}l >{\raggedright\arraybackslash}X r@{}}
\toprule
Item & Content & Size\\
\midrule
\multicolumn{3}{@{}l}{\emph{Per scene}}\\
RGB images & 14-bit RAW with in-camera lossless compression, one per viewpoint (39\,MB) & 2.1--4.3\,GB\\
\addlinespace[2pt]
Hyperspectral snapshots & 200-frame bursts in lossless JPEG XL (155\,MB), five at each repeated viewpoint & 11.5--24.7\,GB\\
\addlinespace[2pt]
Empty-plate snapshots & before and after the scene & 0.4\,GB\\
\addlinespace[2pt]
Poses & both cameras, per viewpoint, in the plate frame & $<$0.1\,MB\\
\addlinespace[2pt]
Metadata & object description, materials, capture record & $<$0.1\,MB\\
\midrule
\multicolumn{3}{@{}l}{\emph{Per capture session}}\\
Reference shots & PTFE board (fluorescent/halogen), WS-2, ColorChecker, dark and mirror ball, at the start and end & 7.5\,GB\\
\addlinespace[2pt]
Empty-plate passes & 54 viewpoints at the start, 16 at the end, both cameras & 13.5\,GB\\
\midrule
\multicolumn{3}{@{}l}{\emph{Shared}}\\
Calibration products & constants used by the processing (camera, colour, wavelength, flat field, leakage), plus the lamp directions and the broad field & 30\,MB\\
\addlinespace[2pt]
Calibration captures & the sessions the products are fitted on & 168\,GB\\
\addlinespace[2pt]
Tools & processing to reflectance cubes with noise maps, RGB images, \texttt{transforms.json} and COLMAP files & 1\,MB\\
\midrule
Total & 54 scenes & 1.43\,TB\\
\bottomrule
\end{tabularx}
\end{table}

\section{Capture Protocol}
\label{sec:supp_capture}
\subsection{Cameras}
The RGB camera is a Sony a7C~II with a Canon New FD 50\,mm f/3.5 Macro lens on an adapter, its focus fixed at 825\,mm. It records 33\,MP ($7008{\times}4672$) 14-bit RAW images with in-camera lossless compression. The lens is set to f/16 such that a 25\,cm object stays in focus on every ring. Over $-140$ to $+220$\,mm of depth, a sharp edge blurs across less than 0.4\,mm, and at the focal plane f/16 is only 0.04\,mm softer than f/8. The hyperspectral (HSI) camera, a BaySpec GoldenEye~\cite{goldeneye} with an 8\,mm lens, runs in its native $1280{\times}1024$ HD mode. As a liquid-crystal Fourier-transform snapshot imager, it records each snapshot as a burst of 200 frames (10\,ms each) while the liquid crystal sweeps its retardance. Every frame is stored losslessly as JPEG XL at $1280{\times}1024$, and the burst is reconstructed pixel by pixel into 141 bands over 400--1100\,nm. The bands sample the spectrum every 5\,nm, at a resolution the manufacturer specifies as 8--60\,nm full width at half maximum, growing with wavelength. The RGB camera exposes for 1/3\,s at ISO~100. The GoldenEye exposes each frame for 10\,ms at f/11, one half-period of the 50\,Hz mains, so the halogens' ripple integrates out of every frame rather than appearing as a false spectral component.

\begin{figure}[t]
\centering
\includegraphics[width=\columnwidth]{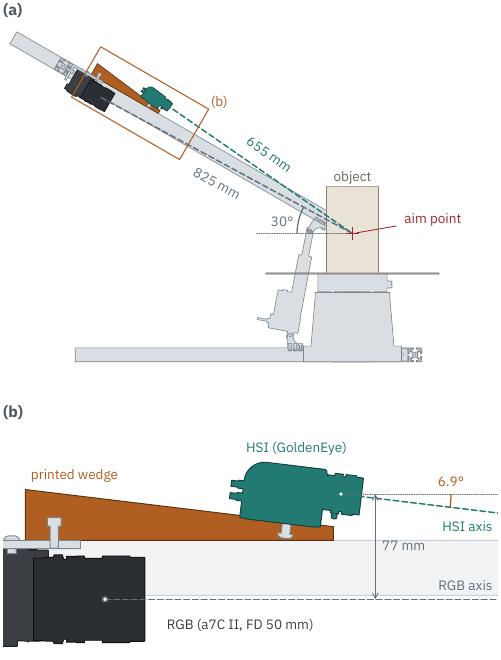}
\caption{\textbf{Camera mount in side view}, drawn from the rig's CAD model at the $30^\circ$ ring. (a)~Both cameras' lines of sight converge on the aim point, 825\,mm from the RGB camera and 655\,mm from the GoldenEye. (b)~The printed wedge pitches the GoldenEye $6.9^\circ$ below the RGB camera's optical axis, from 77\,mm above it.}
\label{fig:supp_rig_side}
\end{figure}

Both cameras hang from one aluminium angle bracket on the boom, so their relative pose is fixed and calibrated once (\cref{sec:supp_pose}). The RGB camera mounts flat under the bracket. The GoldenEye mounts above it, which keeps the object's top surfaces in view at the shallow rings. It also sits 169\,mm further forward, so its wider field ($43^\circ$ against $36^\circ$) frames the object much as the RGB camera's does. A printed wedge pitches it $6.9^\circ$ down onto the object (\cref{fig:supp_rig_side}). Of this, $4.5^\circ$ aims it at the boom's axis of rotation and $2.4^\circ$ aligns the two frames.

\subsection{Viewpoints}
\begin{figure}[t]
\centering
\includegraphics[width=\columnwidth]{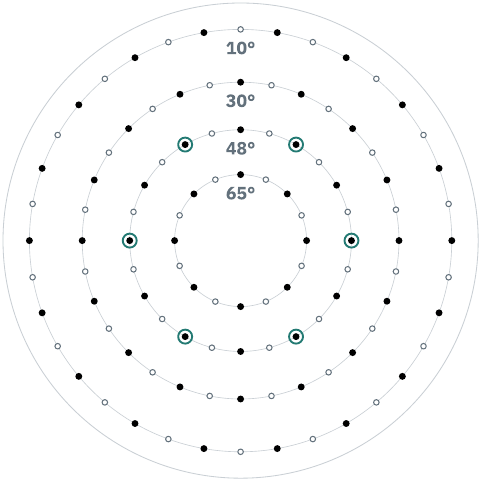}
\caption{\textbf{Viewpoints.} The view sphere seen from above, with each ring labelled by its elevation. Filled dots mark the 54 standard viewpoints, and open dots the extra azimuths of the eight double-density scenes. Teal rings mark the six viewpoints whose hyperspectral snapshot is repeated five times.}
\label{fig:supp_layout}
\end{figure}

The object stands on a 500\,mm printed ChArUco plate on a turntable. The four elevation rings ($10^\circ$, $30^\circ$, $48^\circ$ and $65^\circ$) carry 18, 16, 12 and 8 azimuths, in steps of $20^\circ$, $22.5^\circ$, $30^\circ$ and $45^\circ$, which keeps neighbouring viewpoints $19.4$--$19.9^\circ$ apart on every ring (\cref{fig:supp_layout}). Turning the object over and repeating the 54 viewpoints exposes its underside, giving 108 viewpoints. Eight upright-only scenes with complex geometry are instead captured at twice the azimuth density, which also gives 108 viewpoints.

At every $60^\circ$ on the $48^\circ$ ring, six viewpoints per orientation, the hyperspectral snapshot is repeated five times. Measured over all 54 scenes, the noise is independent between snapshots in every band: snapshots four apart differ no more than consecutive ones. Their mean is therefore $\sqrt{5}\approx2.2\times$ less noisy than a single snapshot. These viewpoints serve as the held-out targets of our novel-view benchmarks (\cref{sec:protocol}).

\subsection{Illumination and References}
Four floodlights, each holding a 400\,W, 118\,mm R7s linear halogen bulb, stand on a square around the turntable. Mirror-ball measurements place them $45$--$48^\circ$ either side of the camera axis and of the axis behind the object, $42$--$44^\circ$ above horizontal. Each lamp's shadow is filled by the other three, keeping the illumination steady as the object turns. Over a full turn, the shading of a matte surface varies by only 3--5\% (\cref{sec:supp_lamps}). A black card hood over the GoldenEye's lens keeps the front lamps' light off its front glass, which otherwise left ghosts in the $10^\circ$ views. Exposures keep diffuse reflections and broad highlights below clipping, and the processing pipeline marks the pixels where the bulbs' reflections in glossy surfaces clip, in both modalities.

\begin{figure*}[t]
\centering
\includegraphics{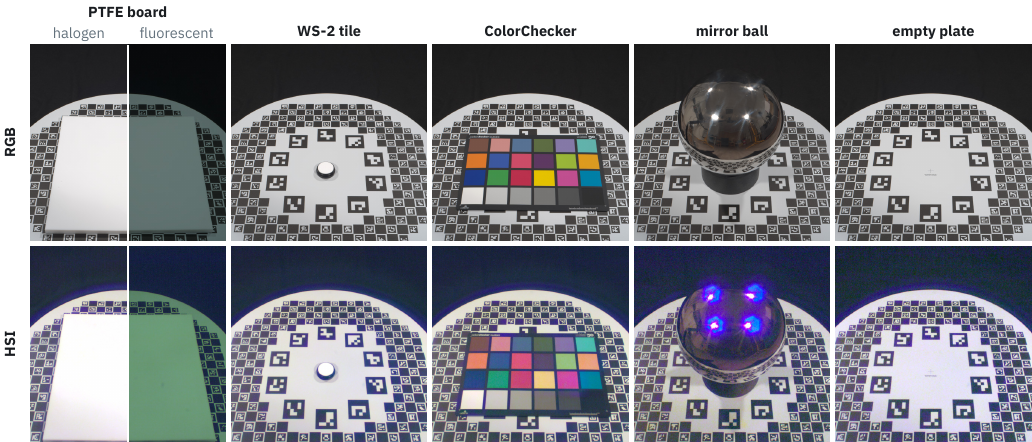}
\caption{\textbf{Reference shots.} The start of one capture session, in RGB (top) and as hyperspectral data rendered to sRGB (bottom, CIE 1931, D65). The PTFE tile joins two shots of the board, under the halogens (left) and the room's fluorescent lamps (right). \textit{Note: the mirror ball's saturated highlights leave residual blue halos in the hyperspectral row (\cref{sec:supp_leak}).}}
\label{fig:supp_refshots}
\end{figure*}

Each capture session starts and ends with reference shots on the plate (\cref{fig:supp_refshots}): a $30{\times}30{\times}1$\,cm PTFE board, a Calibrite ColorChecker, a capped dark frame, a mirror ball for the lamp directions, and dedicated shots of an Avantes WS-2 PTFE reference tile. The board covers the centre of the hyperspectral frame, where the objects sit, and serves as the white reference under the halogens. A second shot under the room's fluorescent lamps checks the wavelength axis (\cref{sec:supp_wavelength}). Reflectance in \hod is relative to this board as placed. The 32\,mm WS-2 tile, nominally about 98\% reflective over 350--1800\,nm, offers an alternative white reference. Each session also opens with an empty-plate pass at all 54 viewpoints, used for masking and the plate's shape, and an empty-plate snapshot before and after every object anchors the lamp level at that object's time (\cref{sec:supp_calib}).

\subsection{Capture Consistency}
\label{sec:supp_consistency}
Several measures keep the captures consistent within and between sessions. Each session starts once the halogens have warmed up, when three frames 30\,s apart agree to within 0.5\%. After every move, the rig is left to settle before the next view, for 15\,s after the boom reaches a new ring and 2\,s after each turntable step. Soft or flexible objects settle for longer, up to 4\,s for the potted rosemary. Each view is checked automatically for consistency as it is captured. A view with fewer than 60 detected plate corners, the number beyond which pose precision stops improving (\cref{sec:supp_pose}), is flagged, and the brightness of the plate's bare outer rim is compared with the session's empty-plate pass at the same ring, flagging any change over 5\%, such as a dimming or failed lamp. At the end of each orientation, frames retaken at earlier viewpoints confirm that the object has moved less than 1\,mm on the plate.

\section{Calibration in Detail}
\label{sec:supp_calib}
\begin{figure*}[t]
\centering
\begin{tikzpicture}[x=1cm,y=1cm,
  every node/.style={font=\figfont\fontsize{6.3}{7.4}\selectfont,text=hodmute},
  st/.style={draw=black!40,fill=black!2,rounded corners=2pt,align=center,text width=1.85cm,
             minimum height=1.2cm,inner sep=2.5pt},
  src/.style={st,draw=hodorange!70,fill=hodorange!10},
  outp/.style={st,draw=hodblue!80,fill=hodblue!12,line width=0.8pt},
  grp/.style={draw=none,fill=black!7,rounded corners=3pt},
  gt/.style={anchor=south west,font=\figfont\fontsize{6.3}{7.4}\selectfont\bfseries,text=hodmute,inner sep=0pt},
  lane/.style={anchor=south west,font=\figfont\fontsize{6.3}{7.4}\selectfont,text=hodmute,inner sep=0pt},
  arr/.style={-{Latex[length=1.7mm]},draw=black!55,line width=0.6pt}]
\def\hd#1{\textbf{\color{hodink}#1}\strut\\[-0.5pt]}
\def\hdw#1{\textbf{\color{hodink}#1}\strut\\[1pt]}
\def\sm#1{{\fontsize{6}{7}\selectfont\color{hodgray}#1\strut\par}}
\def\sref#1{{\mdseries(\labelcref{#1})}}
\def\yb{-2.08}
\def\cx#1{\fpeval{1.013+#1*2.5457}}
\def\gl#1{\fpeval{1.013+#1*2.5457-1.113}}
\def\gr#1{\fpeval{1.013+#1*2.5457+1.113}}
\fill[grp] (\gl1,-0.72) rectangle (\gr3,0.72);
\fill[grp] (\gl4,-0.72) rectangle (\gr5,0.72);
\fill[grp] (\gl1,\yb-0.72) rectangle (\gr2,\yb+0.72);
\fill[grp] (\gl4,\yb-0.72) rectangle (\gr4,\yb+0.72);
\node[gt] at (\gl1,0.8) {Reconstruction and leakage corrections \sref{sec:supp_leak}};
\node[gt] at (\gl4,0.8) {Radiometric calibration \sref{sec:supp_radiometry}};
\node[gt] at (\gl1,\yb+0.8) {RGB colour \sref{sec:supp_rgbcolour}};
\node[gt] at (\gl4,\yb+0.8) {Pose \sref{sec:supp_pose}};
\node[lane] at (0,0.8) {Hyperspectral camera};
\node[lane] at (0,\yb+0.8) {RGB camera};
\node[src] (h0) at (\cx0,0) {\hdw{Burst}\sm{200 frames,\\reference laser}};
\node[st] (h1) at (\cx1,0) {\hdw{Phase model}\sm{replaces the raw laser reading}};
\node[st] (h2) at (\cx2,0) {\hd{Harmonics}\sm{2nd and 3rd, predicted and subtracted}};
\node[st] (h3) at (\cx3,0) {\hd{Halo}\sm{scattered\\harmonic light,\\subtracted}};
\node[st] (h4) at (\cx4,0) {\hd{Flat field}\sm{per-pixel\\response,\\defect mask}};
\node[st] (h5) at (\cx5,0) {\hdw{White reference\smash{$^\dagger$}}\sm{one per snapshot,\\divides each band}};
\node[outp] (ho) at (\cx6,0) {\hdw{Reflectance cube}\sm{141 bands \sref{sec:supp_wavelength}\\noise map \sref{sec:supp_radiometry}}};
\foreach \a/\b in {h0/h1,h1/h2,h2/h3,h3/h4,h4/h5,h5/ho} \draw[arr] (\a) -- (\b);
\node[src] (r0) at (\cx0,\yb) {\hdw{RAW image}\sm{14-bit}};
\node[st] (r1) at (\cx1,\yb) {\hdw{White balance}\sm{after black level, then demosaic}};
\node[st] (r2) at (\cx2,\yb) {\hdw{Colour matrix}\sm{$3{\times}3$, fitted on the ColorChecker}};
\node[outp] (ro) at (\cx3,\yb) {\hdw{RGB image}\sm{linear reflectance under D65}};
\node[st] (p1) at (\cx4,\yb) {\hdw{Plate corners}\sm{ChArUco, found\\in the RAW}};
\node[outp] (p2) at (\cx5,\yb) {\hdw{RGB pose}\sm{intrinsics and the plate's shape\smash{$^\dagger$}}};
\node[outp] (p3) at (\cx6,\yb) {\hdw{HSI pose}\sm{fixed rigid RGB-to-HSI transform}};
\foreach \a/\b in {r0/r1,r1/r2,r2/ro,p1/p2,p2/p3} \draw[arr] (\a) -- (\b);
\draw[arr,rounded corners=3pt] (r0.south) -- ++(0,-0.3) -| (p1.south);
\input{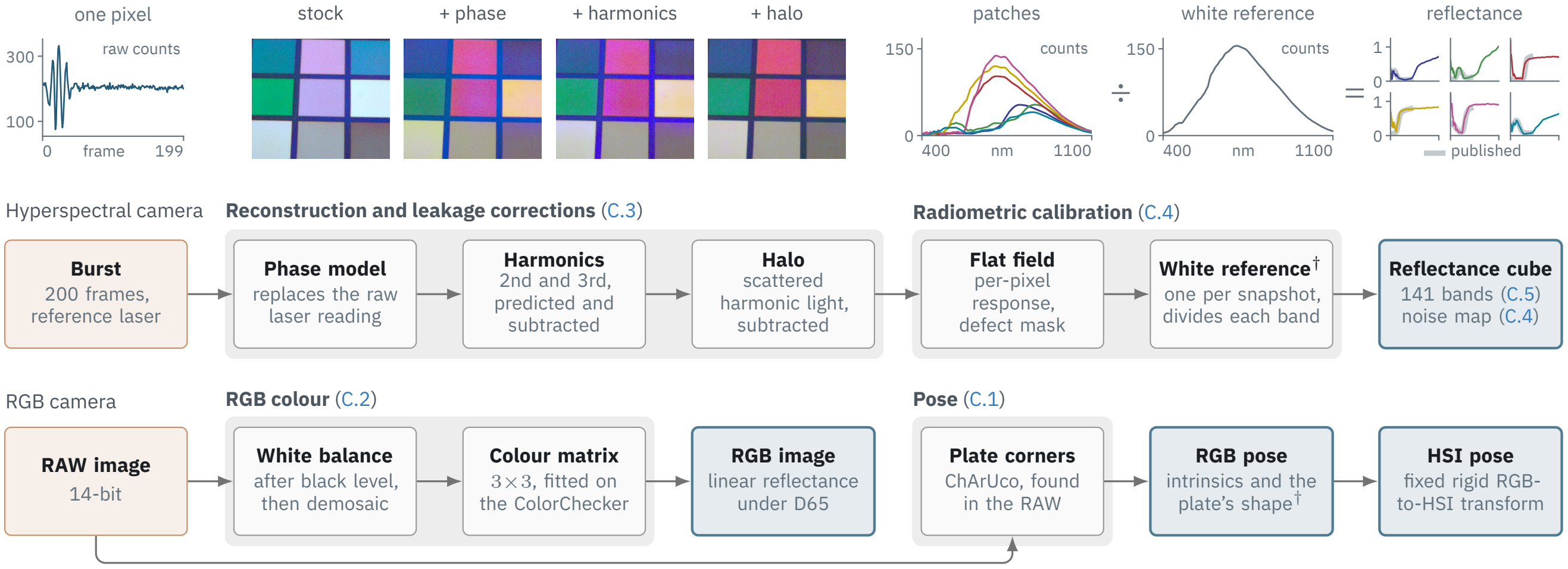}
\end{tikzpicture}
\caption{\textbf{From raw capture to calibrated data.} Stages are grouped by the subsection that describes them, from the raw inputs (orange) to the outputs (blue). The strip above follows the ColorChecker through each stage, ending with six patches' band values divided by the white reference, against their published spectra. $^\dagger$Measured in each capture session, while everything else is fitted once for the cameras.}
\label{fig:supp_pipeline}
\end{figure*}

Each calibration product belongs to the cameras, to the lamp layout or to a capture session (\cref{tab:supp_fitted_on}). Camera and layout products are fitted once, on every capture in the archive that measures them, and hold until a lens, mount or lamp changes. The whole release shares one camera calibration and one lamp layout. Session products track what changes within a capture session, namely the white references and the plate's shape. Each session's reference shots are also scored against the fitted products, as a check that the capture rig has not moved. \Cref{fig:supp_pipeline} summarises how a raw burst becomes reflectance.

\begin{table}[t]
\centering\footnotesize
\caption{\textbf{Calibration products}, with what each is fitted on.}
\label{tab:supp_fitted_on}
\setlength{\tabcolsep}{3pt}
\renewcommand{\arraystretch}{1.25}
\begin{tabularx}{\columnwidth}{@{}l >{\raggedright\arraybackslash}X@{}}
\toprule
Product & Fitted on\\
\midrule
\multicolumn{2}{@{}l}{\emph{Cameras}}\\
Intrinsics, RGB$\to$HSI transform & three sessions with the plate tilted at ${\sim}22^\circ$\\
\addlinespace[2pt]
RGB colour matrix & one session's ColorChecker, start and end\\
\addlinespace[2pt]
HSI flat field, defects & dedicated PTFE captures\\
\addlinespace[2pt]
Leakage (phase, harmonic, ghosts) & filter captures and a filter sweep\\
\addlinespace[2pt]
HSI white shape & every session's PTFE whites and a warming sweep\\
\addlinespace[2pt]
HSI wavelength axis & every session's fluorescent PTFE, start and end, and the filter sweep\\
\midrule
\multicolumn{2}{@{}l}{\emph{Lamp layout}}\\
Lamp directions & every mirror-ball view\\
\addlinespace[2pt]
HSI field & the empty-plate passes\\
\midrule
\multicolumn{2}{@{}l}{\emph{Capture session}}\\
White reference & the session's PTFE whites, per snapshot\\
\addlinespace[2pt]
Plate shape & the session's start pass\\
\bottomrule
\end{tabularx}
\end{table}

\subsection{Pose}
\label{sec:supp_pose}
\begin{figure}[t]
\centering
\includegraphics[width=0.75\columnwidth]{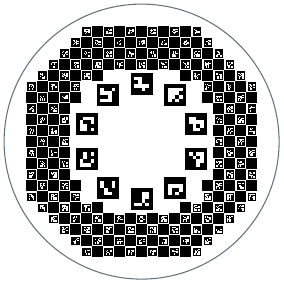}
\caption{\textbf{ChArUco turntable plate}, 500\,mm across. The 15\,mm markers on 20\,mm squares form the grid for the RGB camera, and ten 40\,mm markers in the clear centre stay legible to the GoldenEye.}
\label{fig:supp_plate}
\vspace{-8pt}
\end{figure}

Every pose in \hod is measured against the ChArUco turntable plate, a white Dibond disc with its pattern UV-printed in matte black. The plate turns with the object and so defines a world frame in which the object stays still. Each RGB image is posed from the plate's corners, and the hyperspectral camera's pose follows from the RGB pose through a fixed rigid transform. The RGB poses fit their detected corners with a median residual of 0.24\,px per image, and the transferred hyperspectral poses locate the corners to 0.61\,px RMS on held-out calibration images and to 0.43--0.65\,px in the scenes.

The plate carries markers at two sizes (\cref{fig:supp_plate}). Each marker encodes its id in a grid of black and white cells, and the detector needs about 4\,px across a cell to read it. The RGB camera sees a cell of the 15\,mm grid markers 27\,px wide face-on. The GoldenEye samples the plate about five times more coarsely and sees the same cell only 5\,px wide. At the $10^\circ$ ring it reads only about 50 of the grid's corners, but ten 40\,mm markers in the clear centre, at 16\,px per cell, stay legible to it on every ring. Most objects stand inside this ring and leave the markers visible. The RGB poses use only the true saddle points of the printed pattern, since corners at its edge shift inward under defocus. With an object on the plate, the RGB camera still detects a median of 124 of the 172 printed corners at the $10^\circ$ ring, and never fewer than 72, well above the ${\sim}60$ at which pose precision stops improving.

Beyond detection, an RGB pose depends on three calibrations, namely the plate's scale, the camera's intrinsics and the plate's shape. The scale comes from the plate's printed 20\,mm pitch. The intrinsics cannot come from the capture sweep, which only rotates the plate about its own normal and so cannot separate focal length from distance. They are fitted instead on three sessions with the plate tilted at ${\sim}22^\circ$, where OpenCV's four-term distortion model fits at 0.304\,px RMS. Variations in the plate's construction leave its corners between $-0.315$ and $+0.185$\,mm off a plane, which a flat-plate model turns into residuals of 0.9--1.3\,px. Each session's start pass therefore fits the height of every corner, and with this shape a held-out pass solves at 0.229\,px median.

For the hyperspectral camera, the rigid RGB-to-HSI transform is fitted with its intrinsics on the same tilted-plate sessions, and two of them, fitted separately, agree on it to $0.036^\circ$ and 0.04\,mm. Most of its 0.59\,px residual is a small, viewpoint-dependent tilt of the hyperspectral camera, consistent with minimal flex in the printed mount as its load changes with the boom angle.

\subsection{RGB Colour}
\label{sec:supp_rgbcolour}
Each RGB image is calibrated to linear reflectance under D65, on a scale set by the white reference in the calibration session. The calibration uses ColorChecker shots at the start and end of a calibration session. Each patch is averaged over its middle region in the raw channels, before demosaicing. It is then divided by the brightness of the bare plate at the same point, taken from the empty-plate pass at the $48^\circ$ ring, which removes the uneven illumination across the chart. After white balance on the chart's neutral row, a single $3{\times}3$ matrix maps the camera's RGB to reflectance. Fitted against X-Rite's published values for the 24 patches, it reaches a mean $\Delta E_{00}$ of 2.17.

\subsection{Spectral Leakage}
\label{sec:supp_leak}
\begin{figure}[t]
\centering
\includegraphics[width=\columnwidth]{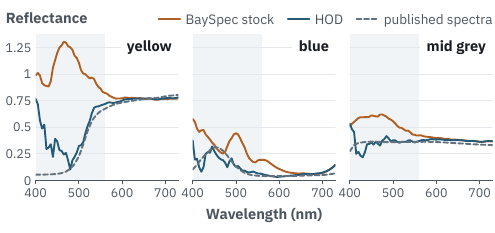}
\caption{\textbf{Spectral leakage before and after correction}, on three ColorChecker patches under the halogens. BaySpec's stock reconstruction and ours are each divided by the white board processed the same way. The published spectra end at 730\,nm, and the shading marks where the leak lands.}
\label{fig:supp_leak_spectra}
\end{figure}

Each pixel's spectrum is reconstructed from how its intensity varies over a burst of 200 frames while the liquid crystal sweeps its retardance. A band is a fringe at its own rate in the crystal's phase, which the camera measures on an internal 850\,nm reference laser. Two effects move red and near-infrared light into the blue bands. Errors in the measured phase spread light at one fringe rate into the next, so 550--750\,nm light reads at 420--520\,nm (645\,nm light at 450\,nm, for example). The liquid crystal also has second and third harmonics, which carry near-infrared light to two and three times its fringe rate, where the visible bands read it. With BaySpec's stock reconstruction for the GoldenEye, the ColorChecker's yellow patch reads 1.2 times the white board at 470--500\,nm, where its published reflectance is 14\% and ours reads 22\% (\cref{fig:supp_leak_spectra}).

Filters placed on the PTFE board measure the leak directly. Each filter blocks known bands, so any signal there is leaked light. A Hoya R72 passes nothing below 690\,nm, so every visible band behind it reads near-infrared leak. A B+W orange 550 blocks 420--520\,nm but passes the 550--750\,nm light that leaks into those bands. A Hoya Starscape has a notch at 570--600\,nm, and stacked with the orange it removes the light that leaks to about 430\,nm, which checks where the leak comes from. The filters are captured under the halogens and, with the halogens off, under a Godox SL60IIBi LED light at 6500\,K. Unlike the halogens, the LED light has almost no output above 750\,nm, so under it the blue bands carry the phase leak alone, without the harmonics. Because the leak changes with the camera's temperature, a further sweep under the halogens leaves the filters in place while the camera warms from 40 to 48\,$^\circ$C and cools again.

Three corrections remove most of the leak. First, the reference laser runs at its lowest pulse setting, where its waveform no longer clips, and a model of the crystal's phase replaces the raw laser reading, free of artefacts at the burst's ends. Every burst begins with the same brief ripple in that reading, so the model replaces each burst's noisy reading of it with the average over 1,219 calibration snapshots. Second, fixed constants for each fringe rate predict a pixel's second and third harmonics from its own red and near-infrared signal, and the prediction is subtracted. Third, part of that harmonic light scatters inside the camera and lands tens of pixels away, as a blue halo beside bright surfaces. A fixed kernel, scaled per band by a fitted amplitude, spreads each pixel's harmonic to model the halo, which is subtracted too. Around saturated highlights, where the pixel's own signal clips, a residual halo remains (\cref{fig:supp_refshots}). On held-out snapshots of the single filters, the light left in the blocked 400--560\,nm bands is 1.1--3.2\% of the near-infrared brightness of the bare board beside each filter, the light the harmonics draw from, against up to 19.1\% without the harmonic and halo corrections.

Even so, the blue remains the weakest part of the cubes, for two reasons. Halogen light is weak in the blue, and the white board at 420\,nm is only 5.6\% as bright as in the near-infrared. In a Fourier-transform imager, every band also carries the shot noise of the whole spectrum, here dominated by the red and near-infrared light, so the blue's small signal sits under a noise floor set by the rest. Checked against published ColorChecker spectra, with no fit, differences between colour patches come through at 45\% of their true magnitude at 420--435\,nm and 74\% at 440--520\,nm. From 560\,nm to 730\,nm, where the published spectra end, they come through within 7\% of their true magnitude. Under the LED light, the same processing reaches 95\% at 440--520\,nm. Beyond its accuracy, the blue is also less consistent between views. The plate's bare margin, which should read the same in every view, varies by 8--9\% in its ratio of 450 to 550\,nm over a scene's views. Bands at 400--415\,nm are unreliable as reflectance, since the white there is below a single pixel's noise.

The final step of the reconstruction, which turns each band's fringe amplitude into a value, has two main variants. The default keeps the weak bands usable by averaging each band below 550\,nm and above 1060\,nm over a neighbourhood of up to several pixels, widest at 400\,nm, so these bands are less sharp than the rest, and a surface dark in the blue reads a noise floor rather than zero. The in-phase variant instead keeps each pixel's own value, with zero-mean noise and no floor, and suits a region's mean spectrum rather than single pixels. A bright surface beside dark ones can also read low in the blue after the halo correction.

\subsection{Radiometric Calibration}
\label{sec:supp_radiometry}
Reflectance in each cube is a band's value, corrected by a per-pixel flat field, divided by the white reference at the same band and camera state. We apply no nominal reflectance for the board, which keeps the scale tied to the measurement alone. For an absolute scale, the ColorChecker's published values put the board as placed at about 95\%. The dark signal is a constant offset of about 22 of the 1,024 levels in the 10-bit raw frames, which does not grow with exposure, and since each band is computed from the frames less their mean, it cancels. The sensor's response is linear in exposure. The white board captured at 10, 20 and 30\,ms lies on a straight line, with the 20\,ms point within 0.1\% of it, so the pipeline applies no response correction.

A flat field, measured once, corrects the pixel-to-pixel response, mostly from sensor defects such as contamination or dust within the sensor stack. It is measured on the PTFE board held about 15\,cm from the lens and moved between 31 snapshots, by dividing each snapshot's mean frame by its own blur and taking the per-pixel median. Two flats from alternate halves agree to 0.10\% RMS, against a pattern of 1.53\% RMS. Pixels the flat field cannot correct, 1,078 in one corner of the frame outside the object capture area, are released as a defect mask.

Every cube comes with a noise map. A model of the sensor gives each pixel's noise in the raw frames. It has two parts, a constant read noise from the electronics and photon shot noise that grows with the frame's brightness. Each band is a weighted sum of those frames, so its noise follows from the weights, the flat field and the white reference. The map is therefore one image per view, scaled by one factor per band. Across the repeated snapshots of all 54 scenes, the measured noise agrees with the map to about 2\% in every band.

\begin{figure}[t]
\centering
\includegraphics[width=\columnwidth]{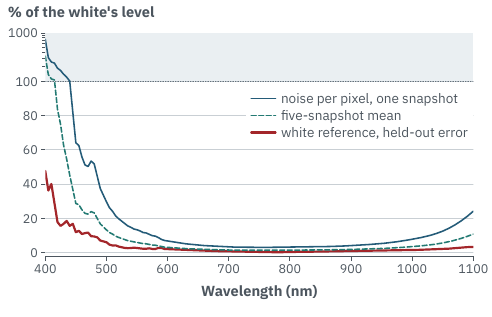}
\caption{\textbf{White-reference error and per-pixel noise by wavelength}, as a percentage of the white's level in each band. The axis is linear to 100\% and compressed above it. The held-out error of the white reference's shape is common to every pixel of a cube, while the noise (median over the 54 scenes) is independent between pixels and falls with averaging. Noise is shown per pixel, before the default reconstruction averages each band below 550\,nm over its neighbourhood.}
\label{fig:supp_white_error}
\end{figure}

Each snapshot needs its own white reference, because the camera's response follows the span of the liquid crystal's sweep, which grows with its temperature. Over one session the white reference's raw brightness rose 2.5\% while its value in BaySpec's stock reconstruction rose 6--9\%, so a white taken at the start of a session no longer holds by its end. The white of each snapshot is therefore built from a shape fitted on 115 captures of the white reference over 38--48\,$^\circ$C, levelled by the session's start and end captures, and anchored in time by the empty-plate snapshots before and after each object. Held out a session at a time, this shape predicts the white with an RMS error of 18\% at 420\,nm, falling to 6\% at 500\,nm and 3\% at 550\,nm (\cref{fig:supp_white_error}).

Finally, the broad response across the frame is measured on the empty plate. Over the central half of the frame, where the objects sit, it stays within $-15$ to $+4\%$ of the centre at the 30--65$^\circ$ rings and within $+17\%$ at the $10^\circ$ ring. The white reference covers the same central region, so reflectance is normalised where the objects are, and the field ships as a separate calibration product that the pipeline uses to check the plate's margin.

\subsection{Wavelength Axis}
\label{sec:supp_wavelength}
Each band's wavelength comes from BaySpec's dispersion model for the liquid crystal, applied to the reference laser's phase. To check its scale on the image itself, every capture session photographs the PTFE board under the room's fluorescent lamps, whose mercury lines at 435.8 and 577/579\,nm are sharp and of known wavelength. Across the 50 snapshots of the five sessions, the bands sit slightly longer than nominal, with the 550\,nm band, for example, responding at 555.3\,nm. For the bands beyond the fluorescent lines, the scale is set by the absorption bands of the Hoya Starscape, a didymium filter, at 682, 745, 805 and 880\,nm. We fit the filter's captures from the temperature sweep of \cref{sec:supp_leak} with the published transmittance of Hoya's didymium glass, convolved with each band's spectral response. The correction found in the visible range fades towards the near-infrared, where the 880\,nm band responds at 879.3\,nm. To validate the fit, we apply it to the filter's 527\,nm band, which lies between the mercury lines, and obtain the same scale.

The processing pipeline keeps the cubes on the nominal 5\,nm grid and labels each band with its corrected wavelength and its uncertainty (\cref{tab:supp_wavelength}). The uncertainty stays below 5\,nm up to 880\,nm, the filter's last absorption band. Beyond it the scale is extrapolated, and the uncertainty grows to 16.1\,nm at 1100\,nm. Since reflectance is a ratio taken on one axis, a wavelength error shifts a band's label rather than its value, and matters only against spectra measured on other instruments.

\begin{table}[t]
\centering\footnotesize
\caption{\textbf{Wavelength uncertainty per band}, common to every processed cube.}
\label{tab:supp_wavelength}
\begin{tabular}{@{}l c c c c c c@{}}
\toprule
Nominal (nm) & 450 & 550 & 650 & 850 & 1000 & 1100\\
$\sigma_\lambda$ (nm) & 2.0 & 2.8 & 3.2 & 3.8 & 9.0 & 16.1\\
\bottomrule
\end{tabular}
\end{table}

\subsection{Lighting}
\label{sec:supp_lamps}
Because the lamps stay fixed while the object turns, the light reaches the object from a different direction in its own frame at every view, so methods that model shading or highlights, such as inverse rendering, need the lamp directions for each view. They are measured with a mirror ball on the plate, whose highlights locate each lamp, and fitted jointly on 16 views from a dedicated session and the two shots of every capture session. Leaving each session out of the fit in turn, the remaining shots give directions that agree with its own to 1.2--1.6$^\circ$ RMS. With four lamps, the light on a matte surface still stays nearly constant as the object turns. The egg box scene in \hod, whose moulded pulp is matte, serves as the test. The shading of untextured points on its sides varies by 3.1--5.0\% over a ring, most at the lowest ring, and on its top by only 0.5--1.8\%.

\FloatBarrier
\providecommand{\suppNvsN}{}\renewcommand{\suppNvsN}{54}
\providecommand{\suppNvsSixN}{}\renewcommand{\suppNvsSixN}{54}
\providecommand{\suppRgbN}{}\renewcommand{\suppRgbN}{54}
\providecommand{\suppNvsJointPsnr}{}\renewcommand{\suppNvsJointPsnr}{19.26}
\providecommand{\suppNvsJointSam}{}\renewcommand{\suppNvsJointSam}{11.20}
\providecommand{\suppNvsPlainPsnr}{}\renewcommand{\suppNvsPlainPsnr}{19.16}
\providecommand{\suppNvsPlainSam}{}\renewcommand{\suppNvsPlainSam}{11.56}
\providecommand{\suppNvsLatentPsnr}{}\renewcommand{\suppNvsLatentPsnr}{18.61}
\providecommand{\suppNvsLatentSam}{}\renewcommand{\suppNvsLatentSam}{11.54}
\providecommand{\suppNvsHsnerfPsnr}{}\renewcommand{\suppNvsHsnerfPsnr}{13.32}
\providecommand{\suppNvsHsnerfSam}{}\renewcommand{\suppNvsHsnerfSam}{15.63}
\providecommand{\suppNvsSixJointPsnr}{}\renewcommand{\suppNvsSixJointPsnr}{17.22}
\providecommand{\suppNvsSixJointSam}{}\renewcommand{\suppNvsSixJointSam}{14.73}
\providecommand{\suppNvsSixPlainPsnr}{}\renewcommand{\suppNvsSixPlainPsnr}{15.76}
\providecommand{\suppNvsSixPlainSam}{}\renewcommand{\suppNvsSixPlainSam}{15.04}
\providecommand{\suppNvsSixHsnerfPsnr}{}\renewcommand{\suppNvsSixHsnerfPsnr}{10.91}
\providecommand{\suppNvsSixHsnerfSam}{}\renewcommand{\suppNvsSixHsnerfSam}{18.94}
\providecommand{\suppSparseInitPlainPsnr}{}\renewcommand{\suppSparseInitPlainPsnr}{15.72}
\providecommand{\suppSparseInitPlainSam}{}\renewcommand{\suppSparseInitPlainSam}{15.08}
\providecommand{\suppSparseInitJointPsnr}{}\renewcommand{\suppSparseInitJointPsnr}{17.22}
\providecommand{\suppSparseInitJointSam}{}\renewcommand{\suppSparseInitJointSam}{14.71}
\providecommand{\suppNvsMipPsnr}{}\renewcommand{\suppNvsMipPsnr}{19.10}
\providecommand{\suppNvsMmsPsnr}{}\renewcommand{\suppNvsMmsPsnr}{19.08}
\providecommand{\suppNvsSixMipPsnr}{}\renewcommand{\suppNvsSixMipPsnr}{15.35}
\providecommand{\suppNvsSixMmsPsnr}{}\renewcommand{\suppNvsSixMmsPsnr}{16.57}
\providecommand{\suppNvsSixLatentPsnr}{}\renewcommand{\suppNvsSixLatentPsnr}{17.30}
\providecommand{\suppNvsJointBeatsPlain}{}\renewcommand{\suppNvsJointBeatsPlain}{40}
\providecommand{\suppNvsJointSamBeatsPlain}{}\renewcommand{\suppNvsJointSamBeatsPlain}{47}
\providecommand{\suppNvsJointBeatsLatent}{}\renewcommand{\suppNvsJointBeatsLatent}{54}
\providecommand{\suppNvsJointOverLatent}{}\renewcommand{\suppNvsJointOverLatent}{0.66}
\providecommand{\suppNvsSixJointBeatsLatent}{}\renewcommand{\suppNvsSixJointBeatsLatent}{19}
\providecommand{\suppNvsSixJointOverLatent}{}\renewcommand{\suppNvsSixJointOverLatent}{-0.07}
\providecommand{\suppUnmixCollapsed}{}\renewcommand{\suppUnmixCollapsed}{13}
\providecommand{\suppUnmixConverged}{}\renewcommand{\suppUnmixConverged}{41}
\providecommand{\suppNvsHardest}{}\renewcommand{\suppNvsHardest}{LEGO Hubble (12.28\,dB)}
\providecommand{\suppNvsEasiest}{}\renewcommand{\suppNvsEasiest}{Banana, day 8 (23.62\,dB)}
\providecommand{\suppRgbPlainPsnr}{}\renewcommand{\suppRgbPlainPsnr}{20.75}
\providecommand{\suppRgbPlainSsim}{}\renewcommand{\suppRgbPlainSsim}{0.748}
\providecommand{\suppRgbJointPsnr}{}\renewcommand{\suppRgbJointPsnr}{20.87}
\providecommand{\suppRgbJointSsim}{}\renewcommand{\suppRgbJointSsim}{0.768}
\providecommand{\suppRgbJointBeats}{}\renewcommand{\suppRgbJointBeats}{34}
\providecommand{\suppHsiGainN}{}\renewcommand{\suppHsiGainN}{54}
\providecommand{\suppHsiGainMean}{}\renewcommand{\suppHsiGainMean}{1.46}
\providecommand{\suppHsiGainMedian}{}\renewcommand{\suppHsiGainMedian}{1.44}
\providecommand{\suppHsiGainMin}{}\renewcommand{\suppHsiGainMin}{0.31}
\providecommand{\suppHsiGainMax}{}\renewcommand{\suppHsiGainMax}{4.19}
\providecommand{\suppHsiGainUp}{}\renewcommand{\suppHsiGainUp}{54}
\providecommand{\suppRgbGainN}{}\renewcommand{\suppRgbGainN}{54}
\providecommand{\suppRgbGainMean}{}\renewcommand{\suppRgbGainMean}{1.35}
\providecommand{\suppRgbGainMedian}{}\renewcommand{\suppRgbGainMedian}{1.08}
\providecommand{\suppRgbGainMin}{}\renewcommand{\suppRgbGainMin}{-0.26}
\providecommand{\suppRgbGainMax}{}\renewcommand{\suppRgbGainMax}{5.81}
\providecommand{\suppRgbGainUp}{}\renewcommand{\suppRgbGainUp}{53}
\providecommand{\suppGridRgbN}{}\renewcommand{\suppGridRgbN}{54}
\providecommand{\suppGridHsiN}{}\renewcommand{\suppGridHsiN}{54}
\providecommand{\suppGridRgbSixFortyEight}{}\renewcommand{\suppGridRgbSixFortyEight}{1.35}
\providecommand{\suppGridRgbFortyTwoFortyEight}{}\renewcommand{\suppGridRgbFortyTwoFortyEight}{0.12}
\providecommand{\suppGridHsiSixFortyTwo}{}\renewcommand{\suppGridHsiSixFortyTwo}{1.45}
\providecommand{\suppGridHsiFortyEightFortyTwo}{}\renewcommand{\suppGridHsiFortyEightFortyTwo}{0.10}

\providecommand{\suppRtwoHTenHscnn}{}\renewcommand{\suppRtwoHTenHscnn}{15.65}
\providecommand{\suppRtwoHTenHscnnNir}{}\renewcommand{\suppRtwoHTenHscnnNir}{14.47}
\providecommand{\suppRtwoHTenHscnnVis}{}\renewcommand{\suppRtwoHTenHscnnVis}{18.83}
\providecommand{\suppRtwoHPubHscnn}{}\renewcommand{\suppRtwoHPubHscnn}{15.62}
\providecommand{\suppRtwoHPubHscnnNir}{}\renewcommand{\suppRtwoHPubHscnnNir}{14.44}
\providecommand{\suppRtwoHPubHscnnVis}{}\renewcommand{\suppRtwoHPubHscnnVis}{18.78}
\providecommand{\suppRtwoHTrainTenHscnn}{}\renewcommand{\suppRtwoHTrainTenHscnn}{17.96}
\providecommand{\suppRtwoHTrainPubHscnn}{}\renewcommand{\suppRtwoHTrainPubHscnn}{19.79}
\providecommand{\suppRtwoHTenHrnet}{}\renewcommand{\suppRtwoHTenHrnet}{15.66}
\providecommand{\suppRtwoHTenHrnetNir}{}\renewcommand{\suppRtwoHTenHrnetNir}{14.37}
\providecommand{\suppRtwoHTenHrnetVis}{}\renewcommand{\suppRtwoHTenHrnetVis}{19.21}
\providecommand{\suppRtwoHPubHrnet}{}\renewcommand{\suppRtwoHPubHrnet}{16.58}
\providecommand{\suppRtwoHPubHrnetNir}{}\renewcommand{\suppRtwoHPubHrnetNir}{15.43}
\providecommand{\suppRtwoHPubHrnetVis}{}\renewcommand{\suppRtwoHPubHrnetVis}{19.60}
\providecommand{\suppRtwoHTrainTenHrnet}{}\renewcommand{\suppRtwoHTrainTenHrnet}{18.24}
\providecommand{\suppRtwoHTrainPubHrnet}{}\renewcommand{\suppRtwoHTrainPubHrnet}{19.50}
\providecommand{\suppRtwoHTenRestormer}{}\renewcommand{\suppRtwoHTenRestormer}{18.04}
\providecommand{\suppRtwoHTenRestormerNir}{}\renewcommand{\suppRtwoHTenRestormerNir}{17.39}
\providecommand{\suppRtwoHTenRestormerVis}{}\renewcommand{\suppRtwoHTenRestormerVis}{19.90}
\providecommand{\suppRtwoHPubRestormer}{}\renewcommand{\suppRtwoHPubRestormer}{17.82}
\providecommand{\suppRtwoHPubRestormerNir}{}\renewcommand{\suppRtwoHPubRestormerNir}{17.25}
\providecommand{\suppRtwoHPubRestormerVis}{}\renewcommand{\suppRtwoHPubRestormerVis}{19.86}
\providecommand{\suppRtwoHTrainTenRestormer}{}\renewcommand{\suppRtwoHTrainTenRestormer}{19.07}
\providecommand{\suppRtwoHTrainPubRestormer}{}\renewcommand{\suppRtwoHTrainPubRestormer}{20.21}
\providecommand{\suppRtwoHTenMst}{}\renewcommand{\suppRtwoHTenMst}{17.58}
\providecommand{\suppRtwoHTenMstNir}{}\renewcommand{\suppRtwoHTenMstNir}{16.92}
\providecommand{\suppRtwoHTenMstVis}{}\renewcommand{\suppRtwoHTenMstVis}{19.66}
\providecommand{\suppRtwoHPubMst}{}\renewcommand{\suppRtwoHPubMst}{16.90}
\providecommand{\suppRtwoHPubMstNir}{}\renewcommand{\suppRtwoHPubMstNir}{15.99}
\providecommand{\suppRtwoHPubMstVis}{}\renewcommand{\suppRtwoHPubMstVis}{19.43}
\providecommand{\suppRtwoHTrainTenMst}{}\renewcommand{\suppRtwoHTrainTenMst}{18.66}
\providecommand{\suppRtwoHTrainPubMst}{}\renewcommand{\suppRtwoHTrainPubMst}{19.83}
\providecommand{\suppRtwoHTenGmsr}{}\renewcommand{\suppRtwoHTenGmsr}{15.88}
\providecommand{\suppRtwoHTenGmsrNir}{}\renewcommand{\suppRtwoHTenGmsrNir}{14.92}
\providecommand{\suppRtwoHTenGmsrVis}{}\renewcommand{\suppRtwoHTenGmsrVis}{19.34}
\providecommand{\suppRtwoHPubGmsr}{}\renewcommand{\suppRtwoHPubGmsr}{16.14}
\providecommand{\suppRtwoHPubGmsrNir}{}\renewcommand{\suppRtwoHPubGmsrNir}{15.07}
\providecommand{\suppRtwoHPubGmsrVis}{}\renewcommand{\suppRtwoHPubGmsrVis}{19.39}
\providecommand{\suppRtwoHTrainTenGmsr}{}\renewcommand{\suppRtwoHTrainTenGmsr}{17.43}
\providecommand{\suppRtwoHTrainPubGmsr}{}\renewcommand{\suppRtwoHTrainPubGmsr}{18.49}
\providecommand{\suppRtwoHTenMthreesr}{}\renewcommand{\suppRtwoHTenMthreesr}{16.59}
\providecommand{\suppRtwoHTenMthreesrNir}{}\renewcommand{\suppRtwoHTenMthreesrNir}{15.41}
\providecommand{\suppRtwoHTenMthreesrVis}{}\renewcommand{\suppRtwoHTenMthreesrVis}{19.62}
\providecommand{\suppRtwoHPubMthreesr}{}\renewcommand{\suppRtwoHPubMthreesr}{\TBD}
\providecommand{\suppRtwoHPubMthreesrNir}{}\renewcommand{\suppRtwoHPubMthreesrNir}{\TBD}
\providecommand{\suppRtwoHPubMthreesrVis}{}\renewcommand{\suppRtwoHPubMthreesrVis}{\TBD}
\providecommand{\suppRtwoHTrainTenMthreesr}{}\renewcommand{\suppRtwoHTrainTenMthreesr}{18.62}
\providecommand{\suppRtwoHTrainPubMthreesr}{}\renewcommand{\suppRtwoHTrainPubMthreesr}{\TBD}
\providecommand{\suppRtwoHTenDilast}{}\renewcommand{\suppRtwoHTenDilast}{16.78}
\providecommand{\suppRtwoHTenDilastNir}{}\renewcommand{\suppRtwoHTenDilastNir}{15.68}
\providecommand{\suppRtwoHTenDilastVis}{}\renewcommand{\suppRtwoHTenDilastVis}{19.70}
\providecommand{\suppRtwoHPubDilast}{}\renewcommand{\suppRtwoHPubDilast}{17.50}
\providecommand{\suppRtwoHPubDilastNir}{}\renewcommand{\suppRtwoHPubDilastNir}{16.72}
\providecommand{\suppRtwoHPubDilastVis}{}\renewcommand{\suppRtwoHPubDilastVis}{19.69}
\providecommand{\suppRtwoHTrainTenDilast}{}\renewcommand{\suppRtwoHTrainTenDilast}{18.95}
\providecommand{\suppRtwoHTrainPubDilast}{}\renewcommand{\suppRtwoHTrainPubDilast}{20.05}
\providecommand{\suppRtwoHTenHydra}{}\renewcommand{\suppRtwoHTenHydra}{18.37}
\providecommand{\suppRtwoHTenHydraNir}{}\renewcommand{\suppRtwoHTenHydraNir}{17.93}
\providecommand{\suppRtwoHTenHydraVis}{}\renewcommand{\suppRtwoHTenHydraVis}{20.02}
\providecommand{\suppRtwoHPubHydra}{}\renewcommand{\suppRtwoHPubHydra}{17.66}
\providecommand{\suppRtwoHPubHydraNir}{}\renewcommand{\suppRtwoHPubHydraNir}{16.91}
\providecommand{\suppRtwoHPubHydraVis}{}\renewcommand{\suppRtwoHPubHydraVis}{20.22}
\providecommand{\suppRtwoHTrainTenHydra}{}\renewcommand{\suppRtwoHTrainTenHydra}{19.06}
\providecommand{\suppRtwoHTrainPubHydra}{}\renewcommand{\suppRtwoHTrainPubHydra}{20.19}
\providecommand{\suppRtwoHLin}{}\renewcommand{\suppRtwoHLin}{15.39}
\providecommand{\suppRtwoHLinVis}{}\renewcommand{\suppRtwoHLinVis}{19.10}
\providecommand{\suppRtwoHLinNir}{}\renewcommand{\suppRtwoHLinNir}{14.15}

\providecommand{\suppExtraVsHsnerfN}{}\renewcommand{\suppExtraVsHsnerfN}{54}
\providecommand{\suppExtraVsHsnerfPsnr}{}\renewcommand{\suppExtraVsHsnerfPsnr}{5.94}
\providecommand{\suppExtraVsHsnerfPsnrLo}{}\renewcommand{\suppExtraVsHsnerfPsnrLo}{5.15}
\providecommand{\suppExtraVsHsnerfPsnrHi}{}\renewcommand{\suppExtraVsHsnerfPsnrHi}{6.76}
\providecommand{\suppExtraVsHsnerfSam}{}\renewcommand{\suppExtraVsHsnerfSam}{-4.43}
\providecommand{\suppExtraVsHsnerfSamLo}{}\renewcommand{\suppExtraVsHsnerfSamLo}{-5.44}
\providecommand{\suppExtraVsHsnerfSamHi}{}\renewcommand{\suppExtraVsHsnerfSamHi}{-3.51}
\providecommand{\suppExtraVsHsnerfWins}{}\renewcommand{\suppExtraVsHsnerfWins}{54}
\providecommand{\suppExtraVsHsnerfSamWins}{}\renewcommand{\suppExtraVsHsnerfSamWins}{54}
\providecommand{\suppExtraVsHsnerfWinsBig}{}\renewcommand{\suppExtraVsHsnerfWinsBig}{54}
\providecommand{\suppExtraVsHsnerfLossBig}{}\renewcommand{\suppExtraVsHsnerfLossBig}{0}
\providecommand{\suppExtraVsUnmixN}{}\renewcommand{\suppExtraVsUnmixN}{41}
\providecommand{\suppExtraVsUnmixPsnr}{}\renewcommand{\suppExtraVsUnmixPsnr}{3.84}
\providecommand{\suppExtraVsUnmixPsnrLo}{}\renewcommand{\suppExtraVsUnmixPsnrLo}{3.03}
\providecommand{\suppExtraVsUnmixPsnrHi}{}\renewcommand{\suppExtraVsUnmixPsnrHi}{4.78}
\providecommand{\suppExtraVsUnmixSam}{}\renewcommand{\suppExtraVsUnmixSam}{-2.46}
\providecommand{\suppExtraVsUnmixSamLo}{}\renewcommand{\suppExtraVsUnmixSamLo}{-3.44}
\providecommand{\suppExtraVsUnmixSamHi}{}\renewcommand{\suppExtraVsUnmixSamHi}{-1.65}
\providecommand{\suppExtraVsUnmixWins}{}\renewcommand{\suppExtraVsUnmixWins}{41}
\providecommand{\suppExtraVsUnmixSamWins}{}\renewcommand{\suppExtraVsUnmixSamWins}{40}
\providecommand{\suppExtraVsUnmixWinsBig}{}\renewcommand{\suppExtraVsUnmixWinsBig}{41}
\providecommand{\suppExtraVsUnmixLossBig}{}\renewcommand{\suppExtraVsUnmixLossBig}{0}
\providecommand{\suppExtraVsMipN}{}\renewcommand{\suppExtraVsMipN}{54}
\providecommand{\suppExtraVsMipPsnr}{}\renewcommand{\suppExtraVsMipPsnr}{0.16}
\providecommand{\suppExtraVsMipPsnrLo}{}\renewcommand{\suppExtraVsMipPsnrLo}{-0.02}
\providecommand{\suppExtraVsMipPsnrHi}{}\renewcommand{\suppExtraVsMipPsnrHi}{0.34}
\providecommand{\suppExtraVsMipSam}{}\renewcommand{\suppExtraVsMipSam}{-0.20}
\providecommand{\suppExtraVsMipSamLo}{}\renewcommand{\suppExtraVsMipSamLo}{-0.51}
\providecommand{\suppExtraVsMipSamHi}{}\renewcommand{\suppExtraVsMipSamHi}{0.03}
\providecommand{\suppExtraVsMipWins}{}\renewcommand{\suppExtraVsMipWins}{31}
\providecommand{\suppExtraVsMipSamWins}{}\renewcommand{\suppExtraVsMipSamWins}{27}
\providecommand{\suppExtraVsMipWinsBig}{}\renewcommand{\suppExtraVsMipWinsBig}{26}
\providecommand{\suppExtraVsMipLossBig}{}\renewcommand{\suppExtraVsMipLossBig}{17}
\providecommand{\suppExtraVsPlainN}{}\renewcommand{\suppExtraVsPlainN}{54}
\providecommand{\suppExtraVsPlainPsnr}{}\renewcommand{\suppExtraVsPlainPsnr}{0.10}
\providecommand{\suppExtraVsPlainPsnrLo}{}\renewcommand{\suppExtraVsPlainPsnrLo}{-0.03}
\providecommand{\suppExtraVsPlainPsnrHi}{}\renewcommand{\suppExtraVsPlainPsnrHi}{0.20}
\providecommand{\suppExtraVsPlainSam}{}\renewcommand{\suppExtraVsPlainSam}{-0.36}
\providecommand{\suppExtraVsPlainSamLo}{}\renewcommand{\suppExtraVsPlainSamLo}{-0.49}
\providecommand{\suppExtraVsPlainSamHi}{}\renewcommand{\suppExtraVsPlainSamHi}{-0.24}
\providecommand{\suppExtraVsPlainWins}{}\renewcommand{\suppExtraVsPlainWins}{40}
\providecommand{\suppExtraVsPlainSamWins}{}\renewcommand{\suppExtraVsPlainSamWins}{47}
\providecommand{\suppExtraVsPlainWinsBig}{}\renewcommand{\suppExtraVsPlainWinsBig}{19}
\providecommand{\suppExtraVsPlainLossBig}{}\renewcommand{\suppExtraVsPlainLossBig}{6}
\providecommand{\suppExtraVsLatentN}{}\renewcommand{\suppExtraVsLatentN}{54}
\providecommand{\suppExtraVsLatentPsnr}{}\renewcommand{\suppExtraVsLatentPsnr}{0.66}
\providecommand{\suppExtraVsLatentPsnrLo}{}\renewcommand{\suppExtraVsLatentPsnrLo}{0.55}
\providecommand{\suppExtraVsLatentPsnrHi}{}\renewcommand{\suppExtraVsLatentPsnrHi}{0.79}
\providecommand{\suppExtraVsLatentSam}{}\renewcommand{\suppExtraVsLatentSam}{-0.34}
\providecommand{\suppExtraVsLatentSamLo}{}\renewcommand{\suppExtraVsLatentSamLo}{-0.46}
\providecommand{\suppExtraVsLatentSamHi}{}\renewcommand{\suppExtraVsLatentSamHi}{-0.25}
\providecommand{\suppExtraVsLatentWins}{}\renewcommand{\suppExtraVsLatentWins}{54}
\providecommand{\suppExtraVsLatentSamWins}{}\renewcommand{\suppExtraVsLatentSamWins}{53}
\providecommand{\suppExtraVsLatentWinsBig}{}\renewcommand{\suppExtraVsLatentWinsBig}{51}
\providecommand{\suppExtraVsLatentLossBig}{}\renewcommand{\suppExtraVsLatentLossBig}{0}
\providecommand{\suppExtraVsMmsN}{}\renewcommand{\suppExtraVsMmsN}{54}
\providecommand{\suppExtraVsMmsPsnr}{}\renewcommand{\suppExtraVsMmsPsnr}{0.18}
\providecommand{\suppExtraVsMmsPsnrLo}{}\renewcommand{\suppExtraVsMmsPsnrLo}{-0.01}
\providecommand{\suppExtraVsMmsPsnrHi}{}\renewcommand{\suppExtraVsMmsPsnrHi}{0.37}
\providecommand{\suppExtraVsMmsSam}{}\renewcommand{\suppExtraVsMmsSam}{0.09}
\providecommand{\suppExtraVsMmsSamLo}{}\renewcommand{\suppExtraVsMmsSamLo}{-0.09}
\providecommand{\suppExtraVsMmsSamHi}{}\renewcommand{\suppExtraVsMmsSamHi}{0.27}
\providecommand{\suppExtraVsMmsWins}{}\renewcommand{\suppExtraVsMmsWins}{33}
\providecommand{\suppExtraVsMmsSamWins}{}\renewcommand{\suppExtraVsMmsSamWins}{22}
\providecommand{\suppExtraVsMmsWinsBig}{}\renewcommand{\suppExtraVsMmsWinsBig}{27}
\providecommand{\suppExtraVsMmsLossBig}{}\renewcommand{\suppExtraVsMmsLossBig}{13}
\providecommand{\suppExtraSixVsHsnerfN}{}\renewcommand{\suppExtraSixVsHsnerfN}{54}
\providecommand{\suppExtraSixVsHsnerfPsnr}{}\renewcommand{\suppExtraSixVsHsnerfPsnr}{6.32}
\providecommand{\suppExtraSixVsHsnerfPsnrLo}{}\renewcommand{\suppExtraSixVsHsnerfPsnrLo}{5.40}
\providecommand{\suppExtraSixVsHsnerfPsnrHi}{}\renewcommand{\suppExtraSixVsHsnerfPsnrHi}{7.24}
\providecommand{\suppExtraSixVsHsnerfSam}{}\renewcommand{\suppExtraSixVsHsnerfSam}{-4.22}
\providecommand{\suppExtraSixVsHsnerfSamLo}{}\renewcommand{\suppExtraSixVsHsnerfSamLo}{-5.22}
\providecommand{\suppExtraSixVsHsnerfSamHi}{}\renewcommand{\suppExtraSixVsHsnerfSamHi}{-3.16}
\providecommand{\suppExtraSixVsHsnerfWins}{}\renewcommand{\suppExtraSixVsHsnerfWins}{54}
\providecommand{\suppExtraSixVsHsnerfSamWins}{}\renewcommand{\suppExtraSixVsHsnerfSamWins}{47}
\providecommand{\suppExtraSixVsHsnerfWinsBig}{}\renewcommand{\suppExtraSixVsHsnerfWinsBig}{54}
\providecommand{\suppExtraSixVsHsnerfLossBig}{}\renewcommand{\suppExtraSixVsHsnerfLossBig}{0}
\providecommand{\suppExtraSixVsMipN}{}\renewcommand{\suppExtraSixVsMipN}{54}
\providecommand{\suppExtraSixVsMipPsnr}{}\renewcommand{\suppExtraSixVsMipPsnr}{1.87}
\providecommand{\suppExtraSixVsMipPsnrLo}{}\renewcommand{\suppExtraSixVsMipPsnrLo}{1.33}
\providecommand{\suppExtraSixVsMipPsnrHi}{}\renewcommand{\suppExtraSixVsMipPsnrHi}{2.48}
\providecommand{\suppExtraSixVsMipSam}{}\renewcommand{\suppExtraSixVsMipSam}{-2.97}
\providecommand{\suppExtraSixVsMipSamLo}{}\renewcommand{\suppExtraSixVsMipSamLo}{-4.67}
\providecommand{\suppExtraSixVsMipSamHi}{}\renewcommand{\suppExtraSixVsMipSamHi}{-1.54}
\providecommand{\suppExtraSixVsMipWins}{}\renewcommand{\suppExtraSixVsMipWins}{53}
\providecommand{\suppExtraSixVsMipSamWins}{}\renewcommand{\suppExtraSixVsMipSamWins}{44}
\providecommand{\suppExtraSixVsMipWinsBig}{}\renewcommand{\suppExtraSixVsMipWinsBig}{49}
\providecommand{\suppExtraSixVsMipLossBig}{}\renewcommand{\suppExtraSixVsMipLossBig}{0}
\providecommand{\suppExtraSixVsPlainN}{}\renewcommand{\suppExtraSixVsPlainN}{54}
\providecommand{\suppExtraSixVsPlainPsnr}{}\renewcommand{\suppExtraSixVsPlainPsnr}{1.46}
\providecommand{\suppExtraSixVsPlainPsnrLo}{}\renewcommand{\suppExtraSixVsPlainPsnrLo}{1.27}
\providecommand{\suppExtraSixVsPlainPsnrHi}{}\renewcommand{\suppExtraSixVsPlainPsnrHi}{1.66}
\providecommand{\suppExtraSixVsPlainSam}{}\renewcommand{\suppExtraSixVsPlainSam}{-0.32}
\providecommand{\suppExtraSixVsPlainSamLo}{}\renewcommand{\suppExtraSixVsPlainSamLo}{-1.01}
\providecommand{\suppExtraSixVsPlainSamHi}{}\renewcommand{\suppExtraSixVsPlainSamHi}{0.45}
\providecommand{\suppExtraSixVsPlainWins}{}\renewcommand{\suppExtraSixVsPlainWins}{54}
\providecommand{\suppExtraSixVsPlainSamWins}{}\renewcommand{\suppExtraSixVsPlainSamWins}{39}
\providecommand{\suppExtraSixVsPlainWinsBig}{}\renewcommand{\suppExtraSixVsPlainWinsBig}{54}
\providecommand{\suppExtraSixVsPlainLossBig}{}\renewcommand{\suppExtraSixVsPlainLossBig}{0}
\providecommand{\suppExtraSixVsLatentN}{}\renewcommand{\suppExtraSixVsLatentN}{54}
\providecommand{\suppExtraSixVsLatentPsnr}{}\renewcommand{\suppExtraSixVsLatentPsnr}{-0.07}
\providecommand{\suppExtraSixVsLatentPsnrLo}{}\renewcommand{\suppExtraSixVsLatentPsnrLo}{-0.12}
\providecommand{\suppExtraSixVsLatentPsnrHi}{}\renewcommand{\suppExtraSixVsLatentPsnrHi}{-0.02}
\providecommand{\suppExtraSixVsLatentSam}{}\renewcommand{\suppExtraSixVsLatentSam}{0.26}
\providecommand{\suppExtraSixVsLatentSamLo}{}\renewcommand{\suppExtraSixVsLatentSamLo}{0.09}
\providecommand{\suppExtraSixVsLatentSamHi}{}\renewcommand{\suppExtraSixVsLatentSamHi}{0.45}
\providecommand{\suppExtraSixVsLatentWins}{}\renewcommand{\suppExtraSixVsLatentWins}{19}
\providecommand{\suppExtraSixVsLatentSamWins}{}\renewcommand{\suppExtraSixVsLatentSamWins}{17}
\providecommand{\suppExtraSixVsLatentWinsBig}{}\renewcommand{\suppExtraSixVsLatentWinsBig}{3}
\providecommand{\suppExtraSixVsLatentLossBig}{}\renewcommand{\suppExtraSixVsLatentLossBig}{9}
\providecommand{\suppExtraSixVsMmsN}{}\renewcommand{\suppExtraSixVsMmsN}{54}
\providecommand{\suppExtraSixVsMmsPsnr}{}\renewcommand{\suppExtraSixVsMmsPsnr}{0.66}
\providecommand{\suppExtraSixVsMmsPsnrLo}{}\renewcommand{\suppExtraSixVsMmsPsnrLo}{0.39}
\providecommand{\suppExtraSixVsMmsPsnrHi}{}\renewcommand{\suppExtraSixVsMmsPsnrHi}{0.95}
\providecommand{\suppExtraSixVsMmsSam}{}\renewcommand{\suppExtraSixVsMmsSam}{-1.12}
\providecommand{\suppExtraSixVsMmsSamLo}{}\renewcommand{\suppExtraSixVsMmsSamLo}{-3.21}
\providecommand{\suppExtraSixVsMmsSamHi}{}\renewcommand{\suppExtraSixVsMmsSamHi}{0.19}
\providecommand{\suppExtraSixVsMmsWins}{}\renewcommand{\suppExtraSixVsMmsWins}{37}
\providecommand{\suppExtraSixVsMmsSamWins}{}\renewcommand{\suppExtraSixVsMmsSamWins}{34}
\providecommand{\suppExtraSixVsMmsWinsBig}{}\renewcommand{\suppExtraSixVsMmsWinsBig}{33}
\providecommand{\suppExtraSixVsMmsLossBig}{}\renewcommand{\suppExtraSixVsMmsLossBig}{9}
\providecommand{\suppExtraHsnerfVis}{}\renewcommand{\suppExtraHsnerfVis}{13.57}
\providecommand{\suppExtraHsnerfNir}{}\renewcommand{\suppExtraHsnerfNir}{13.25}
\providecommand{\suppExtraUnmixVis}{}\renewcommand{\suppExtraUnmixVis}{15.59}
\providecommand{\suppExtraUnmixNir}{}\renewcommand{\suppExtraUnmixNir}{15.31}
\providecommand{\suppExtraMipVis}{}\renewcommand{\suppExtraMipVis}{18.64}
\providecommand{\suppExtraMipNir}{}\renewcommand{\suppExtraMipNir}{19.66}
\providecommand{\suppExtraPlainVis}{}\renewcommand{\suppExtraPlainVis}{18.44}
\providecommand{\suppExtraPlainNir}{}\renewcommand{\suppExtraPlainNir}{20.14}
\providecommand{\suppExtraLatentVis}{}\renewcommand{\suppExtraLatentVis}{18.03}
\providecommand{\suppExtraLatentNir}{}\renewcommand{\suppExtraLatentNir}{19.32}
\providecommand{\suppExtraMmsVis}{}\renewcommand{\suppExtraMmsVis}{18.57}
\providecommand{\suppExtraMmsNir}{}\renewcommand{\suppExtraMmsNir}{19.81}
\providecommand{\suppExtraJointVis}{}\renewcommand{\suppExtraJointVis}{18.59}
\providecommand{\suppExtraJointNir}{}\renewcommand{\suppExtraJointNir}{20.14}
\providecommand{\suppExtraSixHsnerfVis}{}\renewcommand{\suppExtraSixHsnerfVis}{12.32}
\providecommand{\suppExtraSixHsnerfNir}{}\renewcommand{\suppExtraSixHsnerfNir}{10.30}
\providecommand{\suppExtraSixMipVis}{}\renewcommand{\suppExtraSixMipVis}{15.27}
\providecommand{\suppExtraSixMipNir}{}\renewcommand{\suppExtraSixMipNir}{15.37}
\providecommand{\suppExtraSixPlainVis}{}\renewcommand{\suppExtraSixPlainVis}{15.49}
\providecommand{\suppExtraSixPlainNir}{}\renewcommand{\suppExtraSixPlainNir}{16.03}
\providecommand{\suppExtraSixLatentVis}{}\renewcommand{\suppExtraSixLatentVis}{16.97}
\providecommand{\suppExtraSixLatentNir}{}\renewcommand{\suppExtraSixLatentNir}{17.61}
\providecommand{\suppExtraSixMmsVis}{}\renewcommand{\suppExtraSixMmsVis}{16.56}
\providecommand{\suppExtraSixMmsNir}{}\renewcommand{\suppExtraSixMmsNir}{16.87}
\providecommand{\suppExtraSixJointVis}{}\renewcommand{\suppExtraSixJointVis}{16.88}
\providecommand{\suppExtraSixJointNir}{}\renewcommand{\suppExtraSixJointNir}{17.52}
\providecommand{\suppExtraJointPlainVis}{}\renewcommand{\suppExtraJointPlainVis}{0.16}
\providecommand{\suppExtraJointPlainNir}{}\renewcommand{\suppExtraJointPlainNir}{-0.00}
\providecommand{\suppExtraSixJointPlainVis}{}\renewcommand{\suppExtraSixJointPlainVis}{1.39}
\providecommand{\suppExtraSixJointPlainNir}{}\renewcommand{\suppExtraSixJointPlainNir}{1.49}
\providecommand{\suppExtraNVis}{}\renewcommand{\suppExtraNVis}{54}
\providecommand{\suppExtraNNir}{}\renewcommand{\suppExtraNNir}{82}
\providecommand{\suppExtraGrpAllN}{}\renewcommand{\suppExtraGrpAllN}{54}
\providecommand{\suppExtraGrpAllJoint}{}\renewcommand{\suppExtraGrpAllJoint}{19.26}
\providecommand{\suppExtraGrpAllPlain}{}\renewcommand{\suppExtraGrpAllPlain}{19.16}
\providecommand{\suppExtraGrpAllDiffFortyEight}{}\renewcommand{\suppExtraGrpAllDiffFortyEight}{0.10}
\providecommand{\suppExtraGrpAllDiffSix}{}\renewcommand{\suppExtraGrpAllDiffSix}{1.46}
\providecommand{\suppExtraGrpAllUnmix}{}\renewcommand{\suppExtraGrpAllUnmix}{13}
\providecommand{\suppExtraGrpFoodAndPlantsN}{}\renewcommand{\suppExtraGrpFoodAndPlantsN}{14}
\providecommand{\suppExtraGrpFoodAndPlantsJoint}{}\renewcommand{\suppExtraGrpFoodAndPlantsJoint}{19.97}
\providecommand{\suppExtraGrpFoodAndPlantsPlain}{}\renewcommand{\suppExtraGrpFoodAndPlantsPlain}{19.87}
\providecommand{\suppExtraGrpFoodAndPlantsDiffFortyEight}{}\renewcommand{\suppExtraGrpFoodAndPlantsDiffFortyEight}{0.10}
\providecommand{\suppExtraGrpFoodAndPlantsDiffSix}{}\renewcommand{\suppExtraGrpFoodAndPlantsDiffSix}{1.50}
\providecommand{\suppExtraGrpFoodAndPlantsUnmix}{}\renewcommand{\suppExtraGrpFoodAndPlantsUnmix}{0}
\providecommand{\suppExtraGrpHouseholdAndDecorN}{}\renewcommand{\suppExtraGrpHouseholdAndDecorN}{12}
\providecommand{\suppExtraGrpHouseholdAndDecorJoint}{}\renewcommand{\suppExtraGrpHouseholdAndDecorJoint}{18.76}
\providecommand{\suppExtraGrpHouseholdAndDecorPlain}{}\renewcommand{\suppExtraGrpHouseholdAndDecorPlain}{18.51}
\providecommand{\suppExtraGrpHouseholdAndDecorDiffFortyEight}{}\renewcommand{\suppExtraGrpHouseholdAndDecorDiffFortyEight}{0.25}
\providecommand{\suppExtraGrpHouseholdAndDecorDiffSix}{}\renewcommand{\suppExtraGrpHouseholdAndDecorDiffSix}{1.21}
\providecommand{\suppExtraGrpHouseholdAndDecorUnmix}{}\renewcommand{\suppExtraGrpHouseholdAndDecorUnmix}{4}
\providecommand{\suppExtraGrpElectronicsAndRoboticsN}{}\renewcommand{\suppExtraGrpElectronicsAndRoboticsN}{9}
\providecommand{\suppExtraGrpElectronicsAndRoboticsJoint}{}\renewcommand{\suppExtraGrpElectronicsAndRoboticsJoint}{19.62}
\providecommand{\suppExtraGrpElectronicsAndRoboticsPlain}{}\renewcommand{\suppExtraGrpElectronicsAndRoboticsPlain}{19.63}
\providecommand{\suppExtraGrpElectronicsAndRoboticsDiffFortyEight}{}\renewcommand{\suppExtraGrpElectronicsAndRoboticsDiffFortyEight}{-0.01}
\providecommand{\suppExtraGrpElectronicsAndRoboticsDiffSix}{}\renewcommand{\suppExtraGrpElectronicsAndRoboticsDiffSix}{1.50}
\providecommand{\suppExtraGrpElectronicsAndRoboticsUnmix}{}\renewcommand{\suppExtraGrpElectronicsAndRoboticsUnmix}{4}
\providecommand{\suppExtraGrpClothingAndAccessoriesN}{}\renewcommand{\suppExtraGrpClothingAndAccessoriesN}{8}
\providecommand{\suppExtraGrpClothingAndAccessoriesJoint}{}\renewcommand{\suppExtraGrpClothingAndAccessoriesJoint}{20.03}
\providecommand{\suppExtraGrpClothingAndAccessoriesPlain}{}\renewcommand{\suppExtraGrpClothingAndAccessoriesPlain}{20.17}
\providecommand{\suppExtraGrpClothingAndAccessoriesDiffFortyEight}{}\renewcommand{\suppExtraGrpClothingAndAccessoriesDiffFortyEight}{-0.14}
\providecommand{\suppExtraGrpClothingAndAccessoriesDiffSix}{}\renewcommand{\suppExtraGrpClothingAndAccessoriesDiffSix}{1.70}
\providecommand{\suppExtraGrpClothingAndAccessoriesUnmix}{}\renewcommand{\suppExtraGrpClothingAndAccessoriesUnmix}{2}
\providecommand{\suppExtraGrpToolsAndMaterialsN}{}\renewcommand{\suppExtraGrpToolsAndMaterialsN}{4}
\providecommand{\suppExtraGrpToolsAndMaterialsJoint}{}\renewcommand{\suppExtraGrpToolsAndMaterialsJoint}{18.63}
\providecommand{\suppExtraGrpToolsAndMaterialsPlain}{}\renewcommand{\suppExtraGrpToolsAndMaterialsPlain}{18.46}
\providecommand{\suppExtraGrpToolsAndMaterialsDiffFortyEight}{}\renewcommand{\suppExtraGrpToolsAndMaterialsDiffFortyEight}{0.17}
\providecommand{\suppExtraGrpToolsAndMaterialsDiffSix}{}\renewcommand{\suppExtraGrpToolsAndMaterialsDiffSix}{1.34}
\providecommand{\suppExtraGrpToolsAndMaterialsUnmix}{}\renewcommand{\suppExtraGrpToolsAndMaterialsUnmix}{1}
\providecommand{\suppExtraGrpToysAndModelsN}{}\renewcommand{\suppExtraGrpToysAndModelsN}{4}
\providecommand{\suppExtraGrpToysAndModelsJoint}{}\renewcommand{\suppExtraGrpToysAndModelsJoint}{17.22}
\providecommand{\suppExtraGrpToysAndModelsPlain}{}\renewcommand{\suppExtraGrpToysAndModelsPlain}{16.92}
\providecommand{\suppExtraGrpToysAndModelsDiffFortyEight}{}\renewcommand{\suppExtraGrpToysAndModelsDiffFortyEight}{0.29}
\providecommand{\suppExtraGrpToysAndModelsDiffSix}{}\renewcommand{\suppExtraGrpToysAndModelsDiffSix}{1.77}
\providecommand{\suppExtraGrpToysAndModelsUnmix}{}\renewcommand{\suppExtraGrpToysAndModelsUnmix}{0}
\providecommand{\suppExtraGrpBooksAndStationeryN}{}\renewcommand{\suppExtraGrpBooksAndStationeryN}{3}
\providecommand{\suppExtraGrpBooksAndStationeryJoint}{}\renewcommand{\suppExtraGrpBooksAndStationeryJoint}{18.41}
\providecommand{\suppExtraGrpBooksAndStationeryPlain}{}\renewcommand{\suppExtraGrpBooksAndStationeryPlain}{18.32}
\providecommand{\suppExtraGrpBooksAndStationeryDiffFortyEight}{}\renewcommand{\suppExtraGrpBooksAndStationeryDiffFortyEight}{0.09}
\providecommand{\suppExtraGrpBooksAndStationeryDiffSix}{}\renewcommand{\suppExtraGrpBooksAndStationeryDiffSix}{1.22}
\providecommand{\suppExtraGrpBooksAndStationeryUnmix}{}\renewcommand{\suppExtraGrpBooksAndStationeryUnmix}{2}
\providecommand{\suppExtraGrpMixedUnclearN}{}\renewcommand{\suppExtraGrpMixedUnclearN}{14}
\providecommand{\suppExtraGrpMixedUnclearJoint}{}\renewcommand{\suppExtraGrpMixedUnclearJoint}{19.18}
\providecommand{\suppExtraGrpMixedUnclearPlain}{}\renewcommand{\suppExtraGrpMixedUnclearPlain}{19.04}
\providecommand{\suppExtraGrpMixedUnclearDiffFortyEight}{}\renewcommand{\suppExtraGrpMixedUnclearDiffFortyEight}{0.14}
\providecommand{\suppExtraGrpMixedUnclearDiffSix}{}\renewcommand{\suppExtraGrpMixedUnclearDiffSix}{1.36}
\providecommand{\suppExtraGrpMixedUnclearUnmix}{}\renewcommand{\suppExtraGrpMixedUnclearUnmix}{7}
\providecommand{\suppExtraGrpOrganicFoodN}{}\renewcommand{\suppExtraGrpOrganicFoodN}{14}
\providecommand{\suppExtraGrpOrganicFoodJoint}{}\renewcommand{\suppExtraGrpOrganicFoodJoint}{19.97}
\providecommand{\suppExtraGrpOrganicFoodPlain}{}\renewcommand{\suppExtraGrpOrganicFoodPlain}{19.87}
\providecommand{\suppExtraGrpOrganicFoodDiffFortyEight}{}\renewcommand{\suppExtraGrpOrganicFoodDiffFortyEight}{0.10}
\providecommand{\suppExtraGrpOrganicFoodDiffSix}{}\renewcommand{\suppExtraGrpOrganicFoodDiffSix}{1.50}
\providecommand{\suppExtraGrpOrganicFoodUnmix}{}\renewcommand{\suppExtraGrpOrganicFoodUnmix}{0}
\providecommand{\suppExtraGrpPlasticResinN}{}\renewcommand{\suppExtraGrpPlasticResinN}{8}
\providecommand{\suppExtraGrpPlasticResinJoint}{}\renewcommand{\suppExtraGrpPlasticResinJoint}{18.99}
\providecommand{\suppExtraGrpPlasticResinPlain}{}\renewcommand{\suppExtraGrpPlasticResinPlain}{18.92}
\providecommand{\suppExtraGrpPlasticResinDiffFortyEight}{}\renewcommand{\suppExtraGrpPlasticResinDiffFortyEight}{0.07}
\providecommand{\suppExtraGrpPlasticResinDiffSix}{}\renewcommand{\suppExtraGrpPlasticResinDiffSix}{1.69}
\providecommand{\suppExtraGrpPlasticResinUnmix}{}\renewcommand{\suppExtraGrpPlasticResinUnmix}{1}
\providecommand{\suppExtraGrpTextileLeatherN}{}\renewcommand{\suppExtraGrpTextileLeatherN}{8}
\providecommand{\suppExtraGrpTextileLeatherJoint}{}\renewcommand{\suppExtraGrpTextileLeatherJoint}{19.90}
\providecommand{\suppExtraGrpTextileLeatherPlain}{}\renewcommand{\suppExtraGrpTextileLeatherPlain}{20.01}
\providecommand{\suppExtraGrpTextileLeatherDiffFortyEight}{}\renewcommand{\suppExtraGrpTextileLeatherDiffFortyEight}{-0.11}
\providecommand{\suppExtraGrpTextileLeatherDiffSix}{}\renewcommand{\suppExtraGrpTextileLeatherDiffSix}{1.63}
\providecommand{\suppExtraGrpTextileLeatherUnmix}{}\renewcommand{\suppExtraGrpTextileLeatherUnmix}{1}
\providecommand{\suppExtraGrpMetalN}{}\renewcommand{\suppExtraGrpMetalN}{4}
\providecommand{\suppExtraGrpMetalJoint}{}\renewcommand{\suppExtraGrpMetalJoint}{16.85}
\providecommand{\suppExtraGrpMetalPlain}{}\renewcommand{\suppExtraGrpMetalPlain}{16.66}
\providecommand{\suppExtraGrpMetalDiffFortyEight}{}\renewcommand{\suppExtraGrpMetalDiffFortyEight}{0.19}
\providecommand{\suppExtraGrpMetalDiffSix}{}\renewcommand{\suppExtraGrpMetalDiffSix}{0.84}
\providecommand{\suppExtraGrpMetalUnmix}{}\renewcommand{\suppExtraGrpMetalUnmix}{2}
\providecommand{\suppExtraGrpPaperPulpN}{}\renewcommand{\suppExtraGrpPaperPulpN}{4}
\providecommand{\suppExtraGrpPaperPulpJoint}{}\renewcommand{\suppExtraGrpPaperPulpJoint}{19.53}
\providecommand{\suppExtraGrpPaperPulpPlain}{}\renewcommand{\suppExtraGrpPaperPulpPlain}{19.37}
\providecommand{\suppExtraGrpPaperPulpDiffFortyEight}{}\renewcommand{\suppExtraGrpPaperPulpDiffFortyEight}{0.15}
\providecommand{\suppExtraGrpPaperPulpDiffSix}{}\renewcommand{\suppExtraGrpPaperPulpDiffSix}{1.59}
\providecommand{\suppExtraGrpPaperPulpUnmix}{}\renewcommand{\suppExtraGrpPaperPulpUnmix}{1}
\providecommand{\suppExtraGrpTexturedFibrousN}{}\renewcommand{\suppExtraGrpTexturedFibrousN}{25}
\providecommand{\suppExtraGrpTexturedFibrousJoint}{}\renewcommand{\suppExtraGrpTexturedFibrousJoint}{19.05}
\providecommand{\suppExtraGrpTexturedFibrousPlain}{}\renewcommand{\suppExtraGrpTexturedFibrousPlain}{18.93}
\providecommand{\suppExtraGrpTexturedFibrousDiffFortyEight}{}\renewcommand{\suppExtraGrpTexturedFibrousDiffFortyEight}{0.11}
\providecommand{\suppExtraGrpTexturedFibrousDiffSix}{}\renewcommand{\suppExtraGrpTexturedFibrousDiffSix}{1.43}
\providecommand{\suppExtraGrpTexturedFibrousUnmix}{}\renewcommand{\suppExtraGrpTexturedFibrousUnmix}{4}
\providecommand{\suppExtraGrpReflectiveGlossyN}{}\renewcommand{\suppExtraGrpReflectiveGlossyN}{24}
\providecommand{\suppExtraGrpReflectiveGlossyJoint}{}\renewcommand{\suppExtraGrpReflectiveGlossyJoint}{20.05}
\providecommand{\suppExtraGrpReflectiveGlossyPlain}{}\renewcommand{\suppExtraGrpReflectiveGlossyPlain}{19.97}
\providecommand{\suppExtraGrpReflectiveGlossyDiffFortyEight}{}\renewcommand{\suppExtraGrpReflectiveGlossyDiffFortyEight}{0.08}
\providecommand{\suppExtraGrpReflectiveGlossyDiffSix}{}\renewcommand{\suppExtraGrpReflectiveGlossyDiffSix}{1.51}
\providecommand{\suppExtraGrpReflectiveGlossyUnmix}{}\renewcommand{\suppExtraGrpReflectiveGlossyUnmix}{8}
\providecommand{\suppExtraGrpTransparentTranslucentN}{}\renewcommand{\suppExtraGrpTransparentTranslucentN}{5}
\providecommand{\suppExtraGrpTransparentTranslucentJoint}{}\renewcommand{\suppExtraGrpTransparentTranslucentJoint}{16.57}
\providecommand{\suppExtraGrpTransparentTranslucentPlain}{}\renewcommand{\suppExtraGrpTransparentTranslucentPlain}{16.43}
\providecommand{\suppExtraGrpTransparentTranslucentDiffFortyEight}{}\renewcommand{\suppExtraGrpTransparentTranslucentDiffFortyEight}{0.14}
\providecommand{\suppExtraGrpTransparentTranslucentDiffSix}{}\renewcommand{\suppExtraGrpTransparentTranslucentDiffSix}{1.37}
\providecommand{\suppExtraGrpTransparentTranslucentUnmix}{}\renewcommand{\suppExtraGrpTransparentTranslucentUnmix}{1}
\providecommand{\suppExtraNmSpread}{}\renewcommand{\suppExtraNmSpread}{2.2}

\section{Implementation Details}
\label{sec:supp_methods}

\subsection{Data Preparation}
Each object is prepared with the released tools (\cref{sec:supp_release}). They produce developed RGB images at half resolution, undistorted to a pinhole camera ($1748{\times}1164$ for the RGB novel-view runs), reflectance cubes, and cameras from the per-frame ChArUco poses (held fixed, converted to metres). The object masks are built separately, as described below. The six views on the $48^\circ$ ring with five repeated snapshots are held out of every model, in both modalities. Gaussian models start from points carved from the RGB masks at the 48 hyperspectral training views. These include the silhouettes, but not the pixels, of the six views withheld from RGB training.

\label{sec:supp_objmasks}Every method is masked and scored with the same object masks, which are derived from the captures themselves, without a segmentation network or manual editing. Each RGB view is aligned to its empty-plate reference view from the same day by a homography fitted on the printed plate, and pixels whose colour or brightness differs are marked as object. A visual hull carved from the 48 training views then removes pixels that the other views do not support, such as tints on the plate. The hull contains no held-out view, so a held-out mask is cleaned without its own silhouette. For the hyperspectral masks, the same hull is projected into each hyperspectral camera and eroded by one pixel to keep the plate out, and saturated pixels are removed from the test masks. The held-out hyperspectral views are therefore never used to build the masks, the crops, or the initial points. All masks were visually inspected, and the six objects whose masks are visibly too loose or too tight are marked in \cref{sec:supp_nvs_results}.

\subsection{Baselines and Their Adapters}
\label{sec:supp_baselines}
\begin{table*}[t]
\centering
\caption{\textbf{Baseline configurations.} Every method receives the same poses, object masks, training views, and black background, and is scored with the same code on the same pixels. \dag: modified as described in \cref{sec:supp_baselines}.}
\label{tab:supp_repro}
\footnotesize
\setlength{\tabcolsep}{4pt}
\begin{tabular}{@{}l l l l l@{}}
\toprule
Method & Code & Supervision & Budget & Changes from the release\\
\midrule
Mip-NeRF 360 & multinerf (JAX) & HSI (141 ch.) or RGB & 50k steps $\times$ 4,096 rays & none\\
HS-NeRF\dag & nerfstudio 1.1.5 & HSI & 25k steps $\times$ 4,096 rays & field learning rate; no appearance code\\
UnMix-NeRF\dag & released code & HSI & 30k steps $\times$ 4,096 rays & masked spectral loss; empty-space loss\\
MultimodalStudio & released code & HSI + RGB & 100k steps $\times$ 2 $\times$ 2,048 rays & none\\
3DGS & Faster-GS & HSI (141 ch.) or RGB & 30k iterations & none\\
Feature 3DGS & Faster-GS & HSI + RGB (35-ch.\ latent) & 30k iterations & ported to Faster-GS\\
Joint 3DGS (ours) & Faster-GS & HSI + RGB & 30k iterations & --\\
\midrule
RGB-to-HSI networks & own constructors & RGB $\to$ HSI pairs & batch 8 & 141 output bands; losses below\\
\bottomrule
\end{tabular}
\end{table*}
\Cref{tab:supp_repro} lists each baseline's code, supervision, training budget, and changes from its release. Data adaptations for HOD do not count as a modification. These are the band count, the poses and near/far bounds, the black background, and the ray batch (about 4,000 rays per step for every NeRF). A method is daggered (\dag) in the main paper when its objective, architecture, or hyper-parameters are changed. Where a baseline needed a change to work on HOD, the change and how it was chosen are stated below.

\para{Mip-NeRF 360~\cite{mipnerf360}.} We use the released JAX code with 141 output channels (three for RGB). It trains for 50k steps of 4,096 rays, with near and far planes that bracket the turntable volume. Each object takes about 2\,h\,40\,min and 22\,GB.

\para{HS-NeRF\dag~\cite{hsnerf}.} We run the authors' configuration on nerfstudio 1.1.5~\cite{nerfstudio} for 25k steps of 4,096 rays. At the released field learning rate ($10^{-2}$), every band renders the same grey on HOD, as plain nerfacto also does. The \dag\ variant uses $5{\times}10^{-4}$ for the field ($10^{-2}$ for the proposal networks) and disables the per-image appearance code, a learned embedding of each training image. With it, unseen views render 1.3--2.8$\times$ too dark. The field learning rate was selected on the banana's held-out views in both the dense and the sparse setting, and the appearance code was disabled on the evidence of held-out scores on several objects. Both choices were made on held-out views, which favours HS-NeRF\dag's scores.

\para{UnMix-NeRF\dag~\cite{unmixnerf}.} The released code and the UnMix-NeRF paper disagree in three places. In the code, the specular term is off by default, the appearance-code flag is inverted, and 36,864 rays are sampled per step. We follow the code for the specular term (off) and the appearance code, and the paper for the learning rate ($10^{-2}$). As with every NeRF, we use 4,096 rays per step, here for 30k steps. The model's spectrum is the product of a sigmoid scale, endmembers, and abundances. On object-centric captures, where 55--70\% of every crop is black background, the released model drives the sigmoid into saturation within the first few steps and renders an all-zero spectrum. The \dag\ variant therefore computes the spectral loss on object rays only and adds an empty-space loss (weight 0.1) on background rays, both defined by the mask that every method receives. With these changes, UnMix-NeRF converges on \suppUnmixConverged{} of the released objects. On the others, which are mostly dark (mean foreground reflectance of 0.26 or less), the scale still saturates while geometry and abundances train normally. We report these runs as collapsed rather than scoring them (\cref{tab:supp_nvs54_hsi48}). Dark, low-reflectance materials are common in real objects but largely absent from existing multi-view hyperspectral data, which is why HOD exposes this failure mode.

\para{MultimodalStudio~\cite{mms}.} The hyperspectral cubes and the RGB images are given to its framework as two calibrated pinhole sensors with HOD's poses, and its camera optimiser is switched off. We use its released grid configuration (\texttt{grid\_unbalanced}) with 2,048 rays per modality per step for 100k steps. The rendered held-out views are scored with the same code and pixels as every other method.

\para{Gaussian models.} 3DGS with 141 channels per Gaussian~\cite{gs}, Feature 3DGS with a 35-channel latent and a $1{\times}1$ decoder~\cite{feature3dgs}, and our joint model are all built on Faster-GS~\cite{fastergs} and trained for 30k iterations. 3DGS renders all 141 bands in every iteration and is trained with $0.8\,\mathrm{L1}+0.2\,\mathrm{D\text{-}SSIM}$ on the cube. In the released Feature 3DGS rasteriser, the feature gradient does not reach the geometry, so a feature loss cannot move a Gaussian. Our Faster-GS re-implementation keeps this behaviour. Feature 3DGS is the joint model below with the cube loss restricted to the latents and the decoder, so its geometry comes from the RGB images alone (the ``geometry from RGB only'' row of \cref{tab:ablation}). The original Feature 3DGS distils the features of a 2D foundation model into its latent. Ours is supervised by the cubes instead, so it is a Feature 3DGS-style baseline rather than the released method.

\para{Joint 3DGS (ours).}\label{sec:supp_joint} Each Gaussian carries the view-dependent colour of 3DGS for the RGB images and a 35-channel latent, initialised to zero, for the cubes. A hyperspectral view is rendered by splatting the latents with the same Gaussians, and a learned linear $1{\times}1$ convolution with bias decodes each pixel to the 141 bands. Training interleaves the RGB and hyperspectral training views, one view per iteration, in a new random order on every pass. An RGB image contributes $0.8\,\mathrm{L1}+0.2\,\mathrm{D\text{-}SSIM}$. A cube contributes the L1 distance between the decoded and the measured cube on all bands, over the valid object pixels with saturated pixels excluded. Both losses move and densify the Gaussians. Geometry, opacity, and colour use the Faster-GS learning rates and densification schedule (every 100 iterations from 600 to 14,900, opacity reset every 3,000). The latents use a learning rate of $10^{-3}$ and the decoder uses Adam at $10^{-4}$, as in Feature 3DGS. The model therefore adds only 35 numbers per Gaussian and a $35{\times}141$ decoder to 3DGS.

\subsection{Faster-GS Port}
\label{sec:supp_fastergs}
Our port uses Faster-GS to render the spectral channels in groups of three, with its Gaussian geometry and blending operations unchanged. Rendering is restricted to the object crop. The joint model and its spectral decoder are described in \cref{sec:supp_joint}, with training time and memory reported in \cref{tab:supp_cost}.

\subsection{RGB-to-Hyperspectral Protocol}
\label{sec:supp_rgb2hsi_protocol}
\para{Splits.} The results in the main paper's \cref{tab:rgb2hsi} are the mean over eleven object-held-out folds. Each fold trains on ten objects and tests on the remaining one, and \cref{tab:supp_rgb2hsi} gives the per-object results. A separate 49/5 experiment with a larger training set trains on 49 of the 54 released scenes and tests on the other five, namely \texttt{boot01}, \texttt{pineapple01}, \texttt{rosemary01}, \texttt{savoy01}, and \texttt{fluidfilm02} (aerosol can). Its aggregate and per-scene results are in \cref{tab:supp_r2h54,tab:supp_rgb2hsi_final}. The five-scene split described in the main paper refers to this separate experiment and not to the eleven-fold results in its table. Repeated captures of the same object remain in the same split. Both experiments use the pairing and training procedure described below.

\para{Pairing RGB images with cubes.} The two cameras share a rig, but the hyperspectral camera is offset from the RGB camera, so no homography aligns them. Each RGB image is warped into its hyperspectral view with depth from the object's joint 3DGS model (\cref{sec:supp_fastergs}), trained on the training views only. The depth is the alpha-weighted camera depth over the Gaussians, rendered in both cameras. A hyperspectral pixel is valid only if it lies inside the object mask, the model covers it (accumulated opacity above 0.5) in both cameras, its back-projected point lands inside the RGB image, and the RGB camera sees the same surface there (its own rendered depth within 4\,mm of the point's). The last condition removes pixels occluded from the RGB camera. The warp uses no cube of a held-out view, since cubes enter it only through the training views of the joint model. Over the 2,592 paired views of the 54 objects, 79\% of the masked pixels are valid on average (26\% at worst). For the held-out views of the five test objects, the figures are 72\% (boot), 68\% (pineapple), 41\% (rosemary), 86\% (savoy cabbage), and 94\% (aerosol can). The pairs are also checked directly on the object surface, independently of the plate fiducials that set the poses. Each warped RGB image and the visible bands of its cube are reduced to band-passed luminance. The two are cross-correlated over the interior of the object, with one shifted against the other by up to six hyperspectral pixels either way. A well-aligned pair correlates best at zero shift. The best shift is within one pixel of zero on 54\% of views and within two pixels on 77\%.

\para{Network training.} The reconstruction networks use an L1 loss, batch size 8, $128^2$ patches with at least half their pixels valid, and a learning rate of $4{\times}10^{-4}$. HYDRA uses the two-stage losses described below. Each eleven-fold run uses about 420 paired views from ten objects, and the 49/5 experiment uses 2,058 paired views from 49 objects. The networks from the MST++ model zoo (MST++, HSCNN+, HRNet, Restormer) and the three newer ones (GMSR, M3SR, DiLAST) use their released architectures at their default sizes. The only change is the last layer, a $3{\times}3$ convolution from their 31 output bands to HOD's 141 bands. HRNet diverged within the first 1,100 steps as published, so its gradients are clipped to norm 1 (marked $^\ddagger$ in \cref{tab:rgb2hsi}). Inputs are reflect-padded to a multiple of 32. DiLAST builds its window attention for a fixed $128^2$ input, so at test time it sees each view as overlapping $128^2$ tiles at half-tile stride, and the tile predictions are averaged. The linear baseline is a least-squares map from RGB to the bands, accumulated as normal equations view by view.

\para{Evaluation.} The least-squares baseline is fitted on the same training views as the networks. Each held-out view is scored over valid pixels and bands from 425\,nm. We report PSNR with peak reflectance 1, spectral angle averaged over pixels, and gain (mean predicted divided by mean measured reflectance). Visible and near-infrared PSNR use bands below and at or above 700\,nm, respectively. On the 49/5 split, scores are averaged over the six views of each of the five test objects, giving each object equal weight.

\para{HYDRA.} HYDRA~\cite{HYDRA} predicts the latent code of a spectral teacher and decodes it. Its student network is the Restormer from HYDRA's released code, with the architecture of its trained checkpoint (four levels, width 48, 2/3/3/4 blocks, three refinement blocks, the dual-pixel skip) and 36 outputs. The teacher is a 36-component PCA (PCA-36) fitted on each fold's own training cubes, in place of HYDRA's autoencoder, which compresses HOD spectra less well than PCA (\cref{sec:supp_compression}). Training is split equally between HYDRA's two stages. The student first regresses the frozen teacher's latent (L1). The student and the teacher's decoder (a $1{\times}1$ convolution initialised to the PCA basis and mean) are then trained together on the spectra (L2). Each PCA coefficient is divided by its standard deviation on the training pixels (the decoder absorbs the scale), so the latent loss is not dominated by the first component. Each stage has its own Adam state and cosine schedule. Batch size, patches, and learning rate are the same as for the other networks.

\para{MST++ variants.} Two further rows of \cref{tab:rgb2hsi} are variants of MST++. For ``MST++, RAW in'', MST++ is retrained on the same folds with linear RGB images (demosaiced RAW in linear sRGB, 1.0 for a perfect diffuse reflector, clipped photosites at the maximum) instead of the sRGB ones. These go through the same undistortion, resampling, and depth warp, and are scored on the same pixels. For ``MST++, ARAD-1K'', the released MST++ weights, trained on ARAD-1K, are applied to the held-out views without retraining, with the input normalised per image as in its own test code. Its 31 bands (400--700\,nm) are interpolated linearly to HOD's bands below 700\,nm, so it is scored on the visible bands only.

\FloatBarrier
\section{Extended Results}
\label{sec:supp_results}

\subsection{Hyperspectral Novel Views over the Full Dataset}
\label{sec:supp_nvs54}
\begin{table*}[t]
\centering
\caption{\textbf{Hyperspectral novel-view synthesis over the released dataset.} Feature 3DGS, MultimodalStudio, and the joint model also see the 42 RGB training images. The other methods see the hyperspectral views only.}
\label{tab:supp_nvs54_means}
\footnotesize
\setlength{\tabcolsep}{3pt}
\begin{tabular}{@{}l l cccc cccc@{}}
\toprule
 & & \multicolumn{4}{c}{48 HSI views (54 objects)} & \multicolumn{4}{c}{6 HSI views (54 objects)}\\
\cmidrule(lr){3-6}\cmidrule(lr){7-10}
Method & Input & PSNR$\uparrow$ & SAM$\downarrow$ & SSIM$\uparrow$ & LPIPS$\downarrow$ & PSNR$\uparrow$ & SAM$\downarrow$ & SSIM$\uparrow$ & LPIPS$\downarrow$\\
\midrule
HS-NeRF\dag~\cite{hsnerf} & HSI & 13.32 & 15.63 & 0.312 & 0.550 & 10.91 & 18.94 & 0.198 & 0.640\\
UnMix-NeRF\dag~\cite{unmixnerf} & HSI & 15.22$^\ddagger$ & 12.06 & 0.390 & 0.587 & -- & -- & -- & --\\
Mip-NeRF 360~\cite{mipnerf360} & HSI & 19.10 & 11.40 & 0.544 & \textbf{0.461} & 15.35 & 17.70 & 0.362 & 0.532\\
3DGS~\cite{gs} & HSI & 19.16 & 11.56 & \textbf{0.571} & 0.486 & 15.76 & 15.04 & 0.364 & 0.575\\
Feature 3DGS~\cite{feature3dgs} & HSI+RGB & 18.61 & 11.54 & 0.522 & 0.520 & \textbf{17.30} & \textbf{14.46} & 0.413 & 0.548\\
MultimodalStudio~\cite{mms} & HSI+RGB & 19.08 & \textbf{11.11} & 0.544 & 0.482 & 16.57 & 15.85 & \textbf{0.425} & \textbf{0.497}\\
Joint 3DGS (ours) & HSI+RGB & \textbf{19.26} & 11.20 & 0.554 & 0.505 & 17.22 & 14.73 & 0.414 & 0.548\\
\bottomrule
\end{tabular}
\par\smallskip\parbox{\textwidth}{\scriptsize Mean over all objects of PSNR (dB), spectral angle (degrees), SSIM, and LPIPS on the six held-out views at $48^\circ$, bands from 425\,nm, inside the object mask. Best in bold. $^\ddagger$UnMix-NeRF\dag: mean over the 41 objects where it converges (\cref{sec:supp_baselines}). Per object: \cref{tab:supp_nvs54_hsi48,tab:supp_nvs54_hsi6}.}
\end{table*}

\begin{table*}[t]
\centering
\scriptsize
\setlength{\tabcolsep}{3pt}
\begin{minipage}[t]{.48\textwidth}\centering\textbf{Hyperspectral views help RGB} (54 objects)\\[2pt]
\begin{tabular}{@{}c ccccc@{}}
RGB\,$\downarrow$ HSI\,$\rightarrow$ & 0 & 6 & 12 & 24 & 48\\\midrule
6 & 16.68 & \gaincell{17.06}{0.38} & \gaincell{17.39}{0.71} & \gaincell{17.69}{1.01} & \gaincell{18.03}{1.35}\\
11 & 18.15 & \gaincell{18.30}{0.15} & \gaincell{18.46}{0.31} & \gaincell{18.79}{0.64} & \gaincell{19.17}{1.02}\\
21 & 19.31 & \gaincell{19.46}{0.15} & \gaincell{19.61}{0.30} & \gaincell{19.81}{0.50} & \gaincell{20.03}{0.72}\\
42 & 20.76 & \gaincell{20.80}{0.04} & \gaincell{20.85}{0.09} & \gaincell{20.91}{0.15} & \gaincell{20.88}{0.12}\\
\end{tabular}
\end{minipage}\hfill
\begin{minipage}[t]{.48\textwidth}\centering\textbf{RGB helps hyperspectral} (54 objects)\\[2pt]
\begin{tabular}{@{}c ccccc@{}}
HSI\,$\downarrow$ RGB\,$\rightarrow$ & 0 & 6 & 11 & 21 & 42\\\midrule
6 & 15.76 & \gaincell{16.33}{0.57} & \gaincell{16.51}{0.75} & \gaincell{16.77}{1.01} & \gaincell{17.21}{1.45}\\
12 & 17.31 & \gaincell{17.77}{0.46} & \gaincell{17.82}{0.51} & \gaincell{18.00}{0.69} & \gaincell{18.23}{0.92}\\
24 & 18.45 & \gaincell{18.73}{0.28} & \gaincell{18.72}{0.27} & \gaincell{18.75}{0.30} & \gaincell{18.91}{0.46}\\
48 & 19.16 & \gaincell{19.30}{0.14} & \gaincell{19.33}{0.17} & \gaincell{19.30}{0.14} & \gaincell{19.26}{0.10}\\
\end{tabular}
\end{minipage}
\caption{\textbf{Held-out PSNR as views of the other modality are added.} Values are the joint model's mean over the 54 objects, in dB. Left: RGB PSNR for each number of RGB training images (rows) as hyperspectral training views are added (columns). Column 0 uses the RGB images alone. Right: hyperspectral PSNR (bands from 425\,nm) for each number of hyperspectral training views (rows) as RGB images are added (columns). Column 0 is 3DGS on the HSI cubes alone. Cells are tinted by their gain over column 0.}
\label{tab:supp_grids54}\label{tab:hsi_helps_rgb}\label{fig:supp_grids}\label{fig:supp_grids_hsi}
\end{table*}

\Cref{tab:supp_nvs54_means} extends the benchmark of \cref{tab:nvs_hsi,tab:nvs_sparse}, which average over a subset of the objects, to every released object. \Cref{sec:supp_nvs_results} lists the results for each object.

With 48 hyperspectral views, the joint model has the highest PSNR and the lowest spectral angle of the Gaussian models over the \suppNvsN{} objects. It reaches \suppNvsJointPsnr\,dB and $\suppNvsJointSam^\circ$, against \suppNvsPlainPsnr\,dB and $\suppNvsPlainSam^\circ$ for 3DGS on the cubes alone. In spectral angle, it is better than 3DGS on \suppNvsJointSamBeatsPlain{} of the \suppNvsN{} objects. Mip-NeRF~360 and MultimodalStudio reach \suppNvsMipPsnr\,dB and \suppNvsMmsPsnr\,dB. At this view count, the PSNR differences between these four methods are small, and a paired comparison over the objects does not separate them (\cref{sec:supp_extra_paired}). Feature 3DGS, whose spectral loss cannot shape the geometry (\cref{sec:supp_baselines}), reaches \suppNvsLatentPsnr\,dB. The joint model beats it on all \suppNvsN{} objects, by \suppNvsJointOverLatent\,dB on average, which is consistent with hyperspectral supervision improving the shared geometry.

With six hyperspectral views, the joint model, which also sees the 42 RGB images, reaches \suppNvsSixJointPsnr\,dB against \suppNvsSixPlainPsnr\,dB for 3DGS on the six cubes, and it is better on every object (\cref{sec:supp_grids54}). Mip-NeRF~360 reaches \suppNvsSixMipPsnr\,dB and MultimodalStudio, which also sees the RGB images, \suppNvsSixMmsPsnr\,dB. Feature 3DGS reaches \suppNvsSixLatentPsnr\,dB, marginally above the joint model ($\suppExtraSixVsLatentPsnr$\,dB for the joint model, averaged over objects, \cref{sec:supp_extra_paired}). Its geometry comes from the RGB images alone, so this result and the two-object ablation (\cref{sec:supp_ablation}) are consistent with the RGB images shaping the geometry when hyperspectral views are few. Of the two, only the joint model is at or near the best in both settings. A sparse set of hyperspectral views gains substantially from RGB images, which are easy to capture.

The methods designed for hyperspectral scenes find HOD hard. HS-NeRF\dag\ reaches \suppNvsHsnerfPsnr\,dB. UnMix-NeRF\dag\ converges on \suppUnmixConverged{} objects and collapses on \suppUnmixCollapsed{}, mostly dark ones (\cref{sec:supp_baselines}). HOD's object-centric captures of dark, glossy, thin, and transparent materials expose these failure modes. The spread across objects is wide, from \suppNvsHardest{} to \suppNvsEasiest{} for the joint model. The thin, transparent, and finely structured objects (the LEGO model, the rosemary, the glass cup) are among the hardest. The dataset therefore has headroom for future methods.

\begin{figure*}[p]
\centering
\includegraphics[width=.967\textwidth]{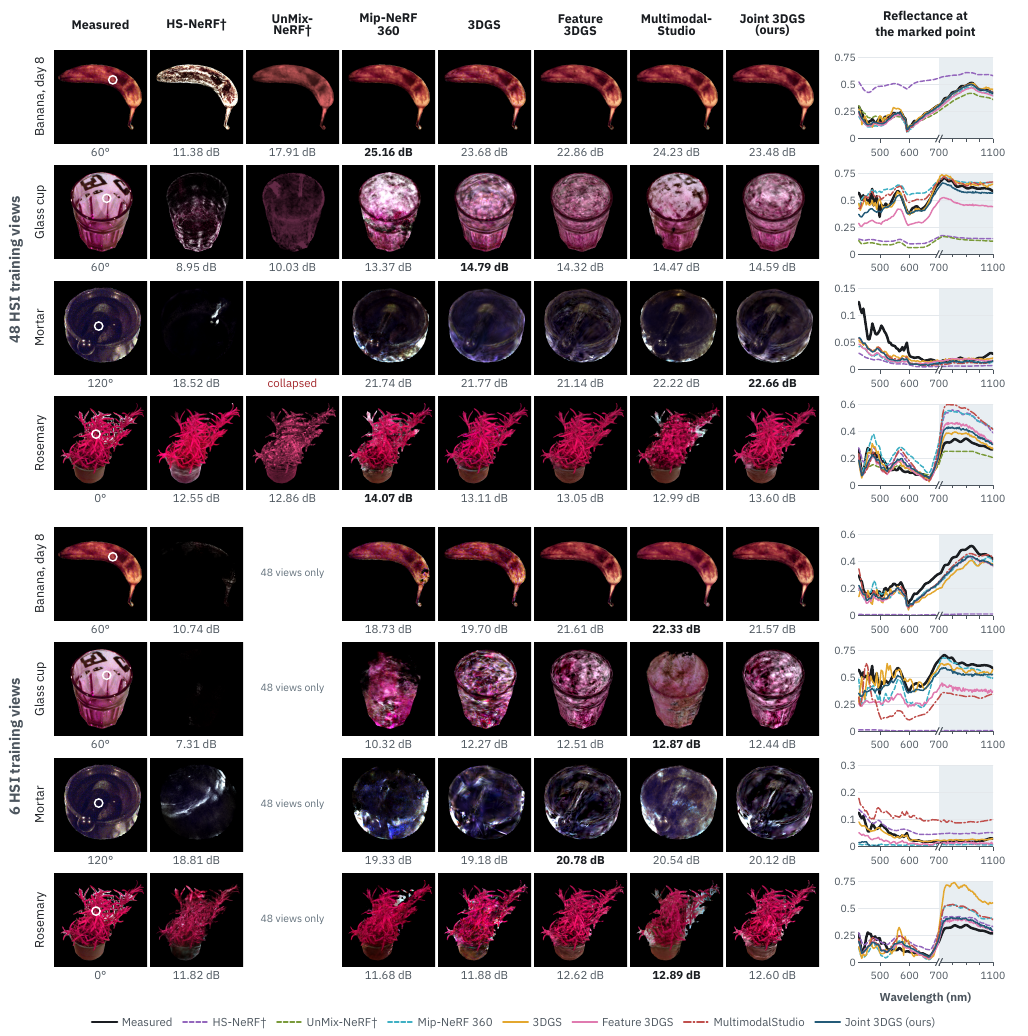}
\caption{\textbf{Held-out hyperspectral views from every method}, with 48 (top) and six (bottom) hyperspectral training views. The objects are the one with the highest joint-model PSNR (banana, day 8), a transparent and a textured object among the lowest (glass cup, rosemary), and a dark object (mortar). Each is shown at the held-out view whose joint-model PSNR is closest to its median, the same view in both settings. The images are colour-infrared composites (the bands nearest 850, 650 and 575\,nm as R, G, B), so surfaces that are bright in the near-infrared appear red. They are masked for display only, and the PSNR under each render uses the benchmark mask, with the best in each row in bold. ``collapsed'' marks an UnMix-NeRF\dag\ run whose spectrum collapsed to zero and has no score. UnMix-NeRF\dag\ is evaluated with 48 views only. Right: reflectance at the marked point (mean over a $5{\times}5$ pixel patch).}
\label{fig:supp_qual_nvs}
\end{figure*}

\Cref{fig:supp_qual_nvs} compares the methods qualitatively on one held-out view of four objects that span the benchmark: an easy glossy object, a transparent glass, a dark mortar, and a fine-structured plant. With 48 hyperspectral views, the 3DGS-based methods, Mip-NeRF 360, and MultimodalStudio are within 2.3\,dB of each other on every view, and the best of them differs from object to object. HS-NeRF\dag\ renders the banana much brighter and the glass cup much darker than measured, and UnMix-NeRF\dag\ renders the dark mortar black. With six views, the three methods that also use the RGB images (Feature 3DGS, MultimodalStudio, and the joint model) have the three highest PSNRs on all four views. The joint model is within 0.8\,dB of the best and 0.2--1.9\,dB above 3DGS trained on the same six hyperspectral views. On the rosemary, every method reproduces the rise in reflectance from 650 to 800\,nm, but the methods differ in its height.

\subsection{Cross-Modal Gains}
\label{sec:supp_grids54}
\begin{figure*}[t]
\centering
\includegraphics[width=\textwidth]{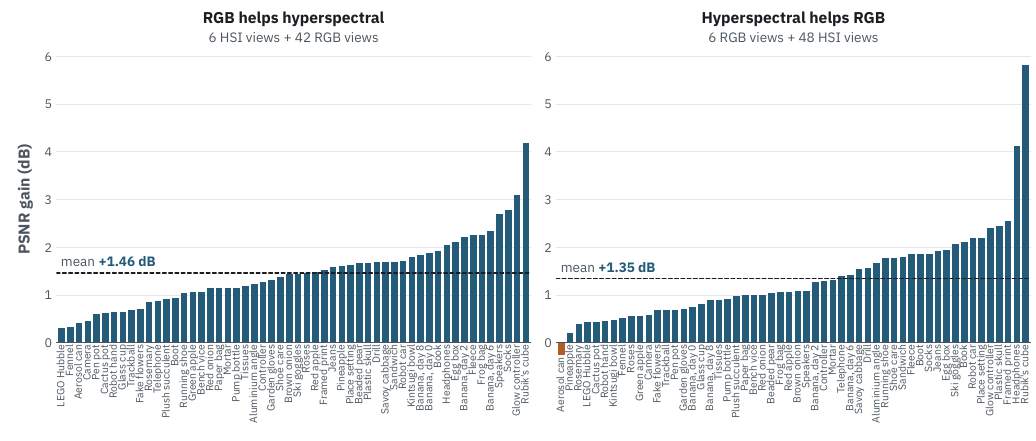}
\caption{\textbf{Cross-modal gain on every object.} Left: hyperspectral PSNR of the joint model with six HSI views and the 42 RGB images, minus 3DGS on the six HSI views alone. Right: RGB PSNR of the joint model with six RGB images and 48 HSI views, minus the same six images alone. Held-out views at $48^\circ$, inside the mask.}
\label{fig:supp_gains54}
\end{figure*}
\begin{table*}[t]
\centering
\caption{\textbf{RGB-to-hyperspectral recovery on the 49/5 split.} Models are trained on 49 objects (2,058 paired views) and evaluated on six held-out views of each of five test objects. Scores are averaged over the 30 views. Network training is described in \cref{sec:supp_rgb2hsi_protocol}. PSNR is in dB and SAM in degrees. Gain is the mean predicted reflectance divided by the mean measured reflectance, ideally 1. $^\ddagger$: gradient clipping. $\dag$: PCA-36 teacher for HYDRA.}
\label{tab:supp_r2h54}
\footnotesize
\setlength{\tabcolsep}{3pt}
\begin{tabular}{@{}l ccccc@{}}
\toprule
Method & PSNR$\uparrow$ & SAM$\downarrow$ & VIS PSNR & NIR PSNR & Gain\\
\midrule
Least squares & 15.39 & 14.78 & 19.10 & 14.15 & 0.93\\
HSCNN+~\cite{hscnnplus} & 15.65 & 14.13 & 18.83 & 14.47 & 0.87\\
HRNet~\cite{hrnet}$^\ddagger$ & 15.66 & 11.88 & 19.21 & 14.37 & 0.91\\
Restormer~\cite{restormer} & 18.04 & 11.71 & 19.90 & 17.39 & 0.87\\
MST++~\cite{mstpp} & 17.58 & 11.84 & 19.66 & 16.92 & 0.87\\
GMSR~\cite{gmsr} & 15.88 & 12.73 & 19.34 & 14.92 & 0.78\\
M3SR~\cite{m3sr} & 16.59 & 12.48 & 19.62 & 15.41 & 0.82\\
DiLAST~\cite{dilast} & 16.78 & 11.92 & 19.70 & 15.68 & 0.91\\
HYDRA\dag~\cite{HYDRA} & \textbf{18.37} & \textbf{11.51} & \textbf{20.02} & \textbf{17.93} & 0.92\\
\bottomrule
\end{tabular}
\end{table*}

\Cref{fig:supp_gains54} gives the two cross-modal comparisons of the main paper for every object, and \cref{tab:supp_grids54} gives the PSNR for every combination of view counts. Through the joint model, the 42 RGB images raise six-view hyperspectral PSNR on all \suppHsiGainN{} objects, by \suppHsiGainMean\,dB on average (median \suppHsiGainMedian, range \suppHsiGainMin{} to \suppHsiGainMax\,dB). In the other direction, 48 hyperspectral views raise six-image RGB PSNR on all but one object, by \suppRgbGainMean\,dB on average (median \suppRgbGainMedian). The table shows that the two modalities are complementary. The gain is largest when the target modality is sparse and falls to \suppGridRgbFortyTwoFortyEight\,dB (RGB) and \suppGridHsiFortyEightFortyTwo\,dB (hyperspectral) when it is dense, consistent with the added modality supplying what the scarce one lacks.

The sparse-setting gains are well above run-to-run variation. Six repeat runs of one banana capture at six hyperspectral views, with the same seed on four GPU types, span 0.27\,dB for 3DGS and 0.08\,dB for the joint model (\cref{sec:supp_ablation}), against a mean six-view gain of \suppHsiGainMean\,dB. The two-object ablation (\cref{tab:ablation}) also tests the effect of initial geometry. Started from random points instead of the visual hull, the joint model reaches 20.51\,dB at six hyperspectral views, against 20.54\,dB from the hull, while removing the RGB supervision drops it to 15.15\,dB. On these two objects, the benefit of RGB supervision therefore does not depend on the visual-hull initialisation.

\subsection{RGB-to-Hyperspectral Recovery on Unseen Objects}
\label{sec:supp_rgb2hsi_final}
\begin{table*}[t]
\centering
\caption{\textbf{RGB-to-hyperspectral recovery per held-out scene}, 49/5 split, with the models of \cref{tab:supp_r2h54}. PSNR (dB)\,/\,spectral angle (degrees), mean over each object's six held-out views.}
\label{tab:supp_rgb2hsi_final}
\footnotesize
\setlength{\tabcolsep}{3pt}
\begin{tabular}{@{}l ccccc@{}}
\toprule
Method & Boot & Pineapple & Rosemary & Savoy cabbage & Aerosol can\\
\midrule
Least squares & 18.26\,/\,18.4 & 15.39\,/\,14.0 & 13.12\,/\,14.7 & 12.65\,/\,15.4 & 17.54\,/\,11.4\\
HSCNN+ & 18.29\,/\,19.4 & 14.68\,/\,13.9 & 14.69\,/\,12.6 & 15.76\,/\,10.5 & 14.82\,/\,14.3\\
HRNet$^\ddagger$ & 18.38\,/\,15.3 & 15.48\,/\,10.9 & 14.30\,/\,11.8 & 16.43\,/\,8.4 & 13.71\,/\,13.0\\
Restormer & 18.82\,/\,15.9 & 17.59\,/\,10.4 & 15.82\,/\,11.8 & 17.21\,/\,10.1 & 20.78\,/\,10.3\\
MST++ & 18.95\,/\,15.7 & 15.36\,/\,11.1 & 15.65\,/\,11.9 & 17.70\,/\,9.3 & 20.25\,/\,11.2\\
GMSR & 18.23\,/\,17.4 & 14.20\,/\,12.4 & 13.29\,/\,12.3 & 13.51\,/\,10.6 & 20.18\,/\,10.9\\
M3SR & 17.84\,/\,19.2 & 16.38\,/\,10.4 & 14.39\,/\,12.2 & 17.42\,/\,8.6 & 16.91\,/\,12.1\\
DiLAST & 18.67\,/\,16.1 & 15.29\,/\,10.8 & 15.67\,/\,11.5 & 17.39\,/\,8.8 & 16.86\,/\,12.4\\
HYDRA\dag & 19.37\,/\,15.1 & 15.89\,/\,11.1 & 16.90\,/\,10.8 & 18.72\,/\,10.2 & 20.95\,/\,10.4\\
\bottomrule
\end{tabular}
\end{table*}

\begin{table*}[t]
\centering
\caption{\textbf{Object-held-out RGB-to-hyperspectral recovery, per fold.} PSNR\,/\,SAM on the held-out object's six views, for the eleven folds averaged in \cref{tab:rgb2hsi}. MST++ is broken down into visible ($<$700\,nm) and NIR PSNR and gain. The larger 49/5 split is reported in \cref{tab:supp_r2h54,tab:supp_rgb2hsi_final}. \dag PCA-36 teacher in place of HYDRA's autoencoder (\cref{sec:supp_rgb2hsi_protocol}). $^\ddagger$HRNet with gradient clipping, without which its training diverged on seven folds. The last row is the standard deviation over the eleven folds.}
\label{tab:supp_rgb2hsi}
\footnotesize
\setlength{\tabcolsep}{2.4pt}
\resizebox{\textwidth}{!}{%
\begin{tabular}{@{}l cc ccc | c c c c c c c@{}}
\toprule
& \multicolumn{2}{c}{PSNR\,/\,SAM} & \multicolumn{3}{c|}{MST++ breakdown} & \multicolumn{7}{c}{PSNR\,/\,SAM}\\
Held-out object & Least sq. & MST++ & VIS & NIR & Gain & HSCNN+ & HRNet$^\ddagger$ & Restormer & GMSR & M3SR & DiLAST & HYDRA\dag\\
\midrule
Banana & 15.82\,/\,13.3 & 13.63\,/\,15.1 & 18.78 & 12.00 & 0.75 & 16.52\,/\,13.9 & 15.73\,/\,13.7 & 14.25\,/\,14.2 & 14.69\,/\,13.8 & 14.30\,/\,13.3 & 14.89\,/\,14.2 & 14.70\,/\,13.0\\
Egg box & 16.58\,/\,11.4 & 18.92\,/\,9.0 & 17.28 & 20.49 & 0.94 & 15.20\,/\,11.1 & 17.82\,/\,10.1 & 19.20\,/\,9.2 & 18.44\,/\,9.9 & 18.43\,/\,9.5 & 18.64\,/\,9.5 & 19.26\,/\,8.3\\
Brown onion & 16.43\,/\,8.9 & 18.38\,/\,7.3 & 18.64 & 18.29 & 0.86 & 12.41\,/\,9.3 & 14.81\,/\,8.7 & 18.44\,/\,7.4 & 16.24\,/\,7.5 & 19.37\,/\,7.3 & 19.99\,/\,7.9 & 20.28\,/\,6.8\\
Succulent & 11.61\,/\,16.1 & 9.64\,/\,17.0 & 17.01 & 7.77 & 0.44 & 9.85\,/\,17.5 & 9.76\,/\,15.8 & 9.67\,/\,16.0 & 9.80\,/\,16.6 & 9.58\,/\,16.0 & 9.64\,/\,16.6 & 9.87\,/\,17.9\\
Mug & 18.32\,/\,11.8 & 20.26\,/\,12.5 & 20.33 & 20.22 & 0.90 & 20.84\,/\,11.8 & 20.59\,/\,11.0 & 21.27\,/\,11.6 & 21.09\,/\,11.6 & 21.23\,/\,12.0 & 21.61\,/\,11.2 & 21.53\,/\,12.8\\
Camera & 17.31\,/\,27.9 & 17.01\,/\,23.2 & 23.98 & 15.18 & 0.62 & 17.09\,/\,23.4 & 17.01\,/\,25.0 & 16.96\,/\,24.4 & 17.40\,/\,24.3 & 17.22\,/\,24.5 & 17.08\,/\,24.0 & 17.01\,/\,24.4\\
Rubik's & 16.12\,/\,21.4 & 15.38\,/\,18.9 & 16.02 & 15.20 & 1.10 & 13.44\,/\,19.1 & 16.58\,/\,19.0 & 15.13\,/\,17.4 & 15.66\,/\,19.2 & 16.29\,/\,17.7 & 15.44\,/\,18.7 & 15.79\,/\,17.2\\
Aerosol can & 17.55\,/\,11.4 & 21.24\,/\,10.5 & 20.21 & 22.08 & 0.92 & 16.58\,/\,11.9 & 14.46\,/\,12.1 & 22.07\,/\,9.7 & 18.70\,/\,11.3 & 20.03\,/\,9.5 & 16.51\,/\,11.8 & 21.66\,/\,9.0\\
Red onion & 14.12\,/\,12.3 & 13.25\,/\,10.3 & 18.52 & 11.60 & 0.60 & 15.13\,/\,12.7 & 12.43\,/\,12.3 & 13.98\,/\,9.5 & 12.82\,/\,11.0 & 13.30\,/\,11.0 & 14.57\,/\,9.5 & 12.51\,/\,13.1\\
Trackball & 15.27\,/\,23.2 & 14.62\,/\,25.6 & 21.94 & 12.76 & 1.61 & 17.45\,/\,19.8 & 17.00\,/\,21.7 & 14.43\,/\,25.8 & 15.76\,/\,25.2 & 14.55\,/\,23.8 & 13.89\,/\,26.6 & 14.15\,/\,23.4\\
Controller & 17.20\,/\,23.0 & 18.61\,/\,17.3 & 20.99 & 17.55 & 0.79 & 17.73\,/\,21.6 & 18.94\,/\,20.9 & 18.40\,/\,18.3 & 19.68\,/\,19.8 & 21.32\,/\,17.6 & 19.00\,/\,19.6 & 17.46\,/\,19.4\\
\midrule
SD, 11 folds & 1.87\,/\,6.3 & 3.48\,/\,5.9 & 2.34 & 4.44 & 0.31 & 2.96\,/\,4.8 & 3.02\,/\,5.4 & 3.64\,/\,6.2 & 3.22\,/\,6.0 & 3.69\,/\,5.7 & 3.33\,/\,6.2 & 3.79\,/\,6.0\\
\bottomrule
\end{tabular}}
\end{table*}

To complement the eleven-fold results in \cref{tab:rgb2hsi}, we evaluate a separate split with a larger training set. Each network is trained once on 49 objects and tested on five held-out objects. \Cref{tab:supp_r2h54} gives the scores averaged over the test objects, and \cref{tab:supp_rgb2hsi_final} gives them for each object.

On the 49/5 split, HYDRA (\suppRtwoHTenHydra\,dB), Restormer (\suppRtwoHTenRestormer\,dB) and MST++ (\suppRtwoHTenMst\,dB) lead, and the per-scene results vary substantially (\cref{tab:supp_rgb2hsi_final}). The spread across networks is wider than in the eleven-fold experiment, which has a smaller training set (\cref{tab:supp_rgb2hsi}). HOD extends evaluation into the near-infrared, beyond the 400--700\,nm range of ARAD-1K~\cite{arad1k}. This is the more challenging range in both experiments, and it is where the strongest learned model gains most over least squares. There, least squares reaches \suppRtwoHLinNir\,dB and HYDRA \suppRtwoHTenHydraNir\,dB, while in the visible all methods score between 18.8 and 20.0\,dB. These results suggest that learned image and material cues can help predict near-infrared reflectance beyond a simple linear colour mapping.

\begin{figure*}[p]
\centering
\figfont\color{hodmute}
\newcommand{\rtnode}[3]{\node[anchor=base] at ({#1},{#2}) {\scriptsize #3};}
\newcommand{\rttiles}[3]{\foreach \col/\tn in {#3}{\node[anchor=north west] at ({12+\col*51.51},{#1}) {\includegraphics[width=48.51bp]{figures/results/supp_r2h_qual_#2_\tn.jpg}};}}
\newcommand{\rtblock}[8]{
  \rtnode{165.03}{#1+6}{\bfseries\color{hodink} #4}
  \foreach \col/\head in {0/RGB input,1/Measured,2/Least squares,3/MST++,4/Restormer,5/HYDRA}{\rtnode{36.255+\col*51.51}{#1+20}{\color{hodink} \head}}
  \rtnode{414}{#1+20}{\bfseries\color{hodink} Reflectance at the ring}
  \foreach \rw/\lab in {0/550\,nm,1/850\,nm,2/Error}{\node[rotate=90] at (4.5,{#1+27+\rw*(#3+3)+#3/2}) {\scriptsize \lab};}
  \rttiles{#1+27}{#2}{0/rgb,1/meas550,2/linear550,3/mstpp550,4/restormer550,5/hydra550}
  \rttiles{#1+27+#3+3}{#2}{1/meas850,2/linear850,3/mstpp850,4/restormer850,5/hydra850}
  \rttiles{#1+27+2*#3+6}{#2}{2/linearerr,3/mstpperr,4/restormererr,5/hydraerr}
  \rtnode{87.765}{#1+44.98+3*#3}{dB, all\,/\,NIR}
  \rtnode{139.275}{#1+44.98+3*#3}{#5}
  \rtnode{190.785}{#1+44.98+3*#3}{#6}
  \rtnode{242.295}{#1+44.98+3*#3}{#7}
  \rtnode{293.805}{#1+44.98+3*#3}{#8}
  \node[anchor=north west] at (323,{#1+24}) {\includegraphics{figures/results/supp_r2h_qual_#2_spec.pdf}};
}
\begin{tikzpicture}[x=1bp,y=-1bp,every node/.style={inner sep=0pt,outer sep=0pt}]
\useasboundingbox (0,0) rectangle (495,517.96);
\rtblock{0}{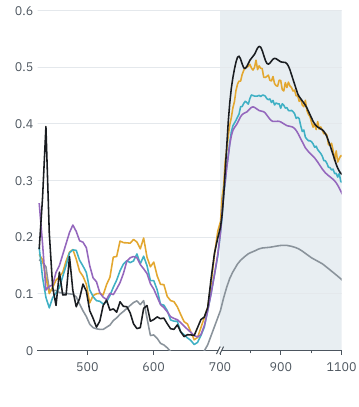}{52.3908}{Savoy cabbage, held-out view 120\textdegree}{12.86\,/\,10.98}{18.45\,/\,17.59}{18.45\,/\,17.74}{\bfseries\color{hodink} 18.65\,/\,18.01}
\rtblock{228.18}{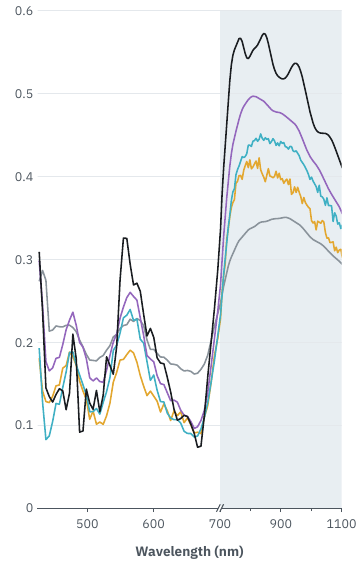}{77.616}{Rosemary, held-out view 300\textdegree}{13.25\,/\,12.28}{15.77\,/\,15.59}{15.92\,/\,15.42}{\bfseries\color{hodink} 17.09\,/\,16.68}
\end{tikzpicture}\\[4pt]
{\scriptsize\tikz[baseline=-0.6ex]\draw[color={rgb,255:red,26;green,29;blue,33},line width=0.75pt](0,0)--(9pt,0);\,Measured\quad
\tikz[baseline=-0.6ex]\draw[color={rgb,255:red,138;green,147;blue,155},line width=0.75pt](0,0)--(9pt,0);\,Least squares\quad
\tikz[baseline=-0.6ex]\draw[color={rgb,255:red,227;green,167;blue,47},line width=0.75pt](0,0)--(9pt,0);\,MST++\quad
\tikz[baseline=-0.6ex]\draw[color={rgb,255:red,63;green,176;blue,196},line width=0.75pt](0,0)--(9pt,0);\,Restormer\quad
\tikz[baseline=-0.6ex]\draw[color={rgb,255:red,148;green,103;blue,189},line width=0.75pt](0,0)--(9pt,0);\,HYDRA}
\caption{\textbf{RGB-to-hyperspectral recovery on two unseen plants}, with the models of \cref{tab:supp_r2h54} (49/5 split). Each object is shown at the held-out view where HYDRA's PSNR is nearest its mean over the six views. Rows: the bands nearest 550 and 850\,nm in grey, and the mean absolute error over all bands, from 0 (black) to 0.25 (yellow). Under the tiles: PSNR (dB) over all bands\,/\,near-infrared bands on this view, best in bold. Plots: reflectance at the ring marked on the measured 850\,nm tile.}
\label{fig:supp_r2h_qual}
\end{figure*}

The per-scene breakdown (\cref{tab:supp_rgb2hsi_final}) shows that the networks' advantage over least squares depends on the object. On the two leafy objects, the savoy cabbage and the rosemary, every network beats least squares. Leaves turn bright in the near-infrared, beyond the red edge of chlorophyll (the sharp rise in leaf reflectance around 700\,nm), which least squares fails to predict. On the savoy cabbage, it reaches only 10.77\,dB in the near-infrared and HYDRA 18.40\,dB, against 12.65 and 18.72\,dB over all bands as listed in the table. On the rosemary, HYDRA reaches 16.90\,dB against 13.12\,dB over all bands. \Cref{fig:supp_r2h_qual} shows one view of each. At 550\,nm all methods give a similar picture of the leaves, but at 850\,nm, where the measured leaves are bright beyond the red edge, least squares predicts them much darker. On the savoy view, it reaches 10.98\,dB in the near-infrared against 17.59 to 18.01\,dB for the networks. The networks reproduce the red edge in the spectra, but at the marked rosemary pixel they still fall below the measured near-infrared reflectance.

On the other three objects, the best network is 1.1 to 3.4\,dB above least squares. On two of them, the aerosol can and the pineapple, several networks nonetheless fall below it. HYDRA is best on four of the five objects and Restormer on the pineapple.

\subsection{Object-Held-Out Folds}
\label{sec:supp_r2h_more}

\Cref{tab:supp_rgb2hsi} gives the per-object results underlying \cref{tab:rgb2hsi}. Each fold holds out one of eleven objects and trains on the other ten. The PSNR of MST++ has a standard deviation of 3.5\,dB across the folds, larger in the near-infrared (4.4\,dB) than in the visible (2.3\,dB). This variation illustrates the difficulty of generalising to unseen materials.

\subsection{Training Cost}
\label{sec:supp_further}

\definecolor{galerr}{RGB}{0,0,4}
\begin{figure*}[t]
\centering
\newcommand{\gc}[2][black]{\parbox[c][\dimexpr.1\textwidth+2pt\relax][c]{.127\textwidth}{\centering\tikz{\node[fill=#1,inner sep=0pt,outer sep=0pt,minimum width=.127\textwidth,minimum height=.1\textwidth]{\includegraphics[width=\dimexpr.127\textwidth-.8pt\relax,height=\dimexpr.1\textwidth-.8pt\relax,keepaspectratio]{figures/results/#2}};}}}
\figfont\color{hodmute}
\setlength{\tabcolsep}{1pt}
\begin{tabular}{@{}c ccccccc@{}}
& \scriptsize\bfseries\color{hodink} Measured & \scriptsize\bfseries\color{hodink} 3DGS 141-ch & \scriptsize\bfseries\color{hodink} Feature 3DGS & \scriptsize\bfseries\color{hodink} Joint & \scriptsize\bfseries\color{hodink} 141-ch error & \scriptsize\bfseries\color{hodink} Feature error & \scriptsize\bfseries\color{hodink} Joint error\\
\rotatebox{90}{\scriptsize 0\textdegree} & \gc{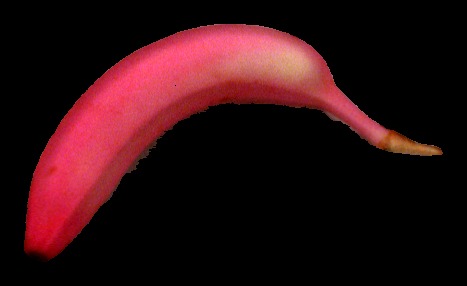} & \gc{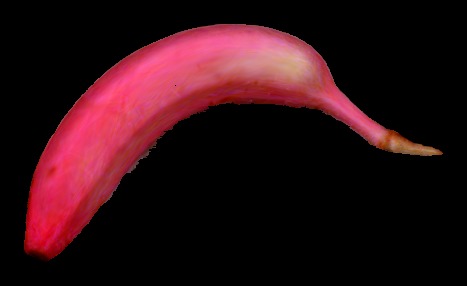} & \gc{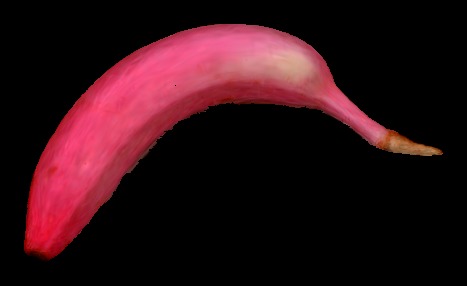} & \gc{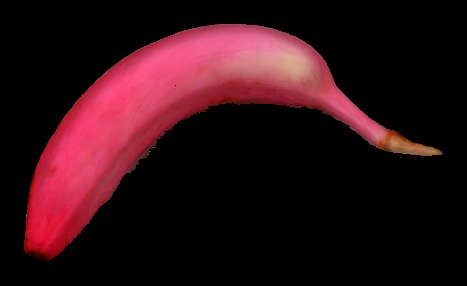} & \gc[galerr]{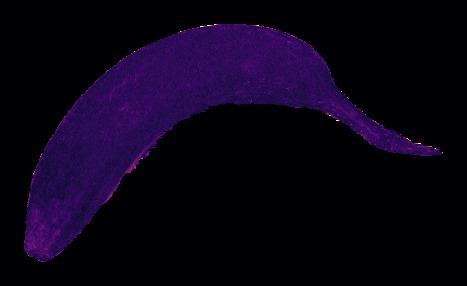} & \gc[galerr]{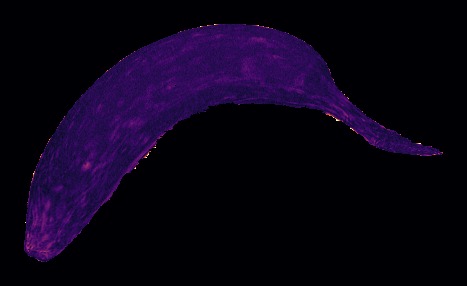} & \gc[galerr]{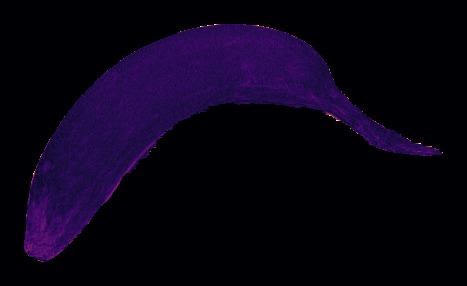}\\
\rotatebox{90}{\scriptsize 60\textdegree} & \gc{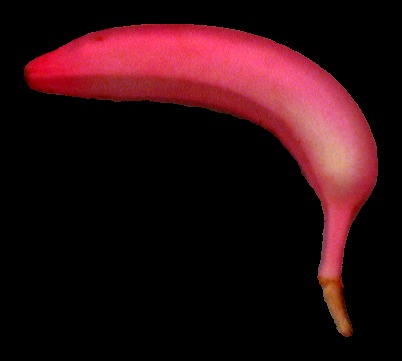} & \gc{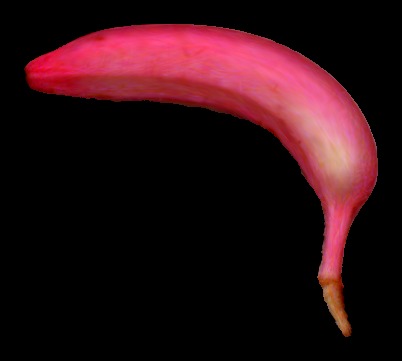} & \gc{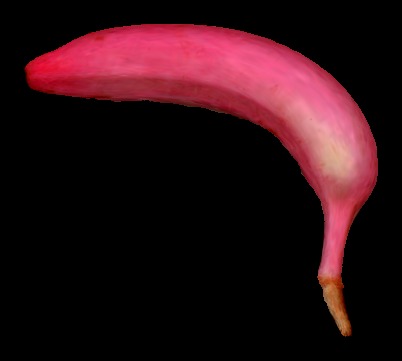} & \gc{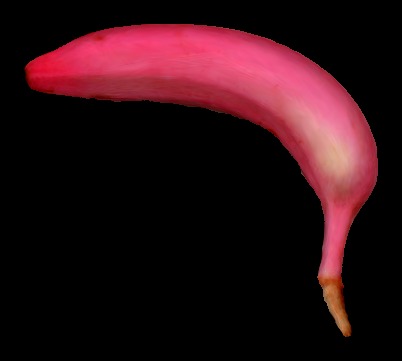} & \gc[galerr]{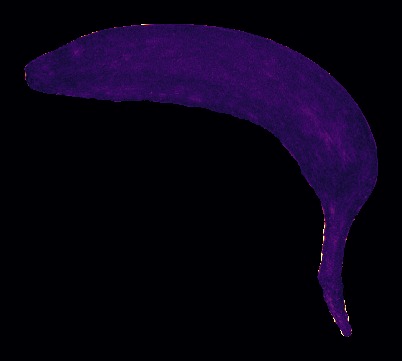} & \gc[galerr]{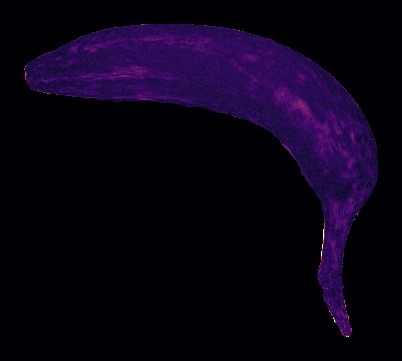} & \gc[galerr]{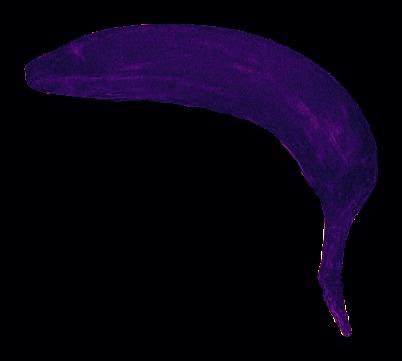}\\
\rotatebox{90}{\scriptsize 120\textdegree} & \gc{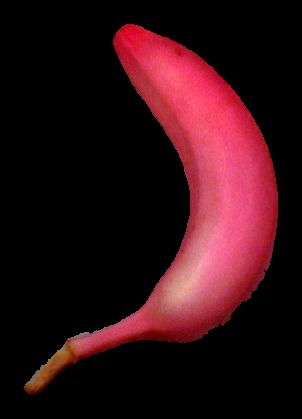} & \gc{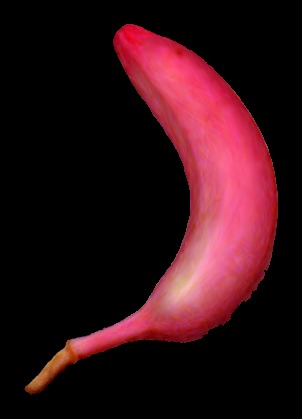} & \gc{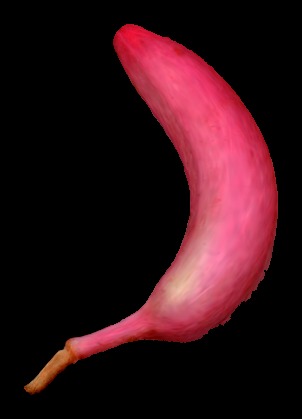} & \gc{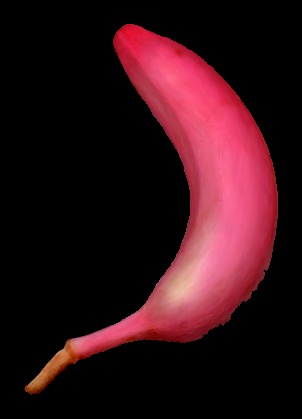} & \gc[galerr]{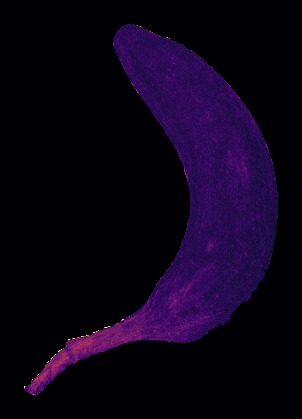} & \gc[galerr]{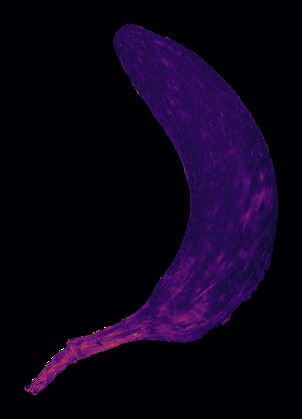} & \gc[galerr]{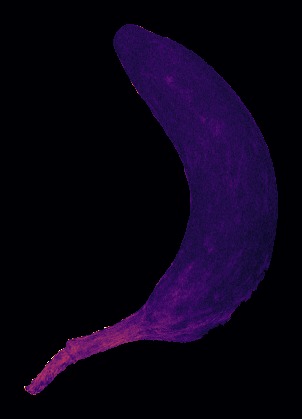}\\
\rotatebox{90}{\scriptsize 180\textdegree} & \gc{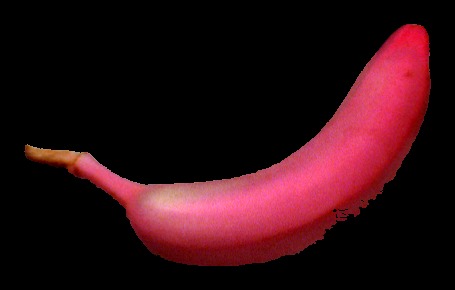} & \gc{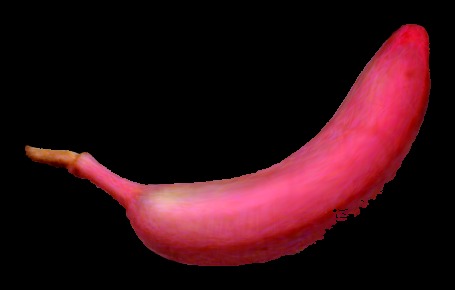} & \gc{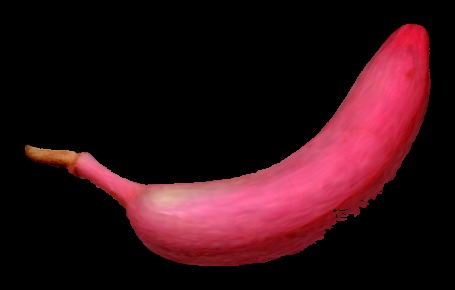} & \gc{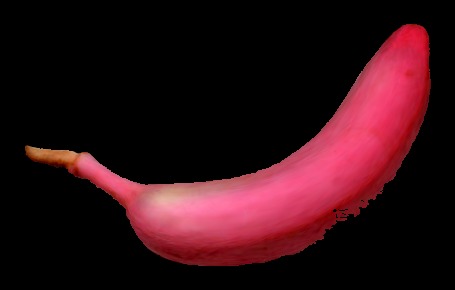} & \gc[galerr]{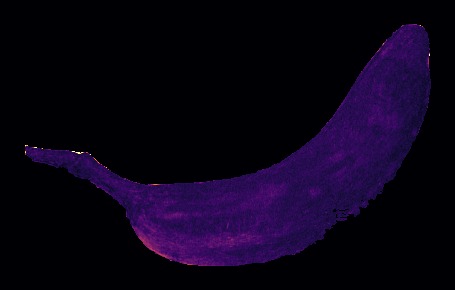} & \gc[galerr]{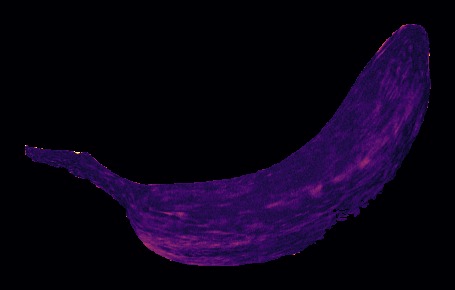} & \gc[galerr]{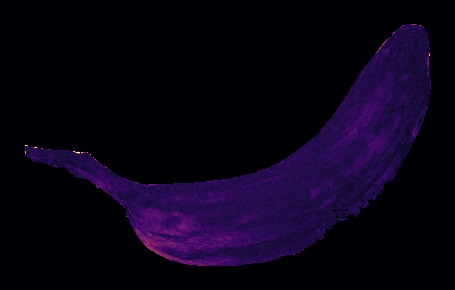}\\
\rotatebox{90}{\scriptsize 240\textdegree} & \gc{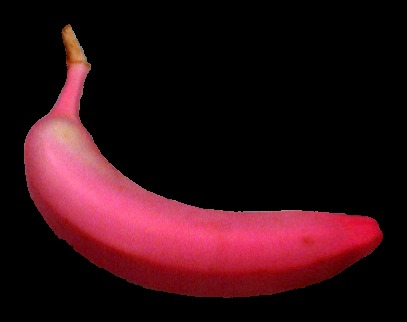} & \gc{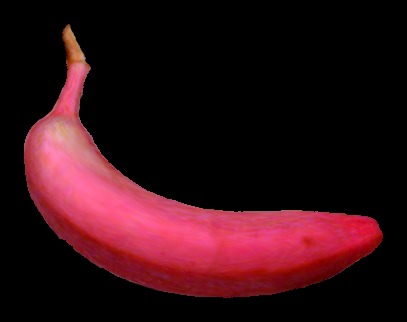} & \gc{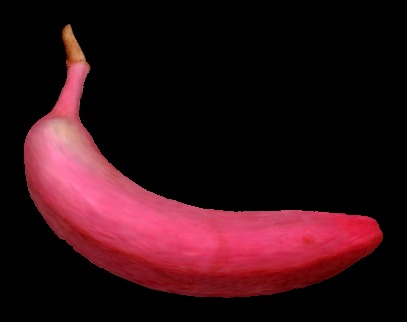} & \gc{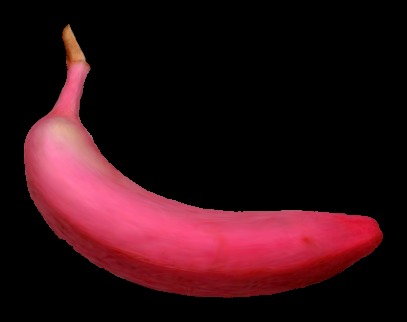} & \gc[galerr]{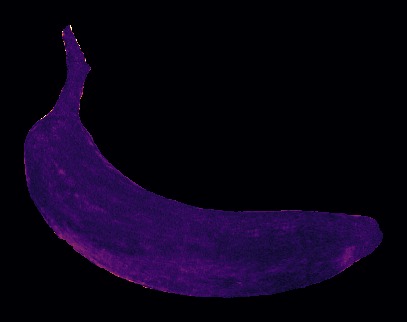} & \gc[galerr]{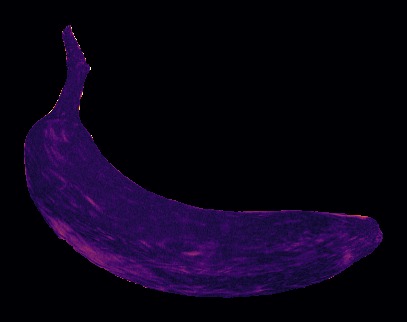} & \gc[galerr]{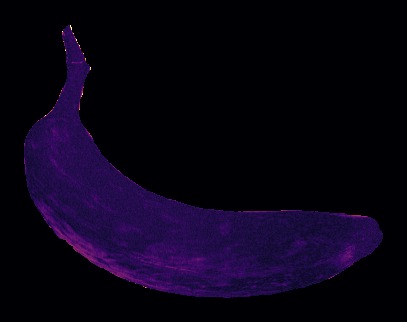}\\
\rotatebox{90}{\scriptsize 300\textdegree} & \gc{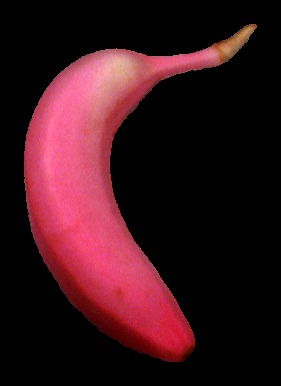} & \gc{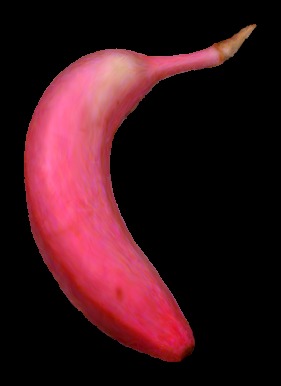} & \gc{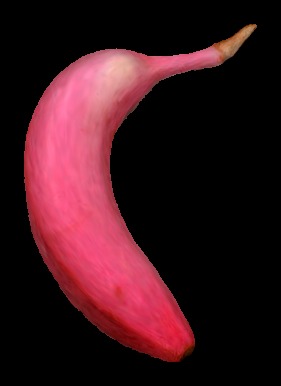} & \gc{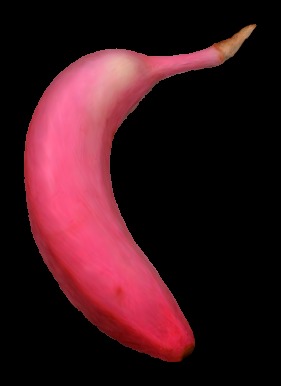} & \gc[galerr]{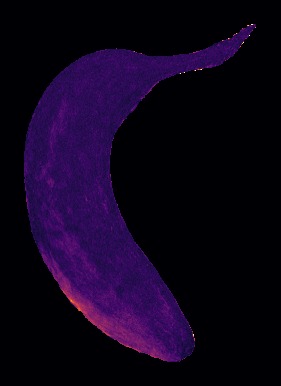} & \gc[galerr]{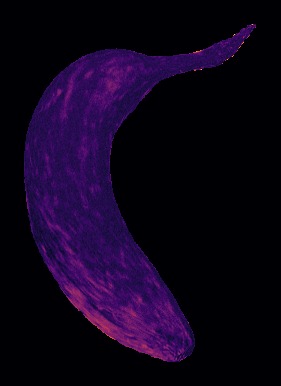} & \gc[galerr]{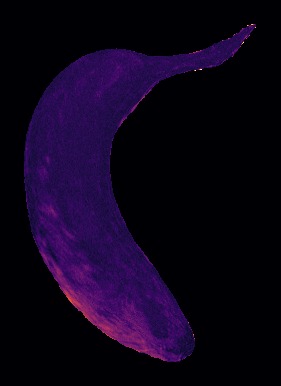}\\
\end{tabular}
\caption{\textbf{Banana (day 0), all six held-out views} for the three Gaussian models, whose mean PSNRs are 22.43, 22.01 and 22.68\,dB (\cref{tab:supp_nvs54_hsi48}). Measured views and renders are colour-infrared composites, with the bands nearest 850, 650 and 575\,nm as R, G, B, so surfaces that are bright in the near-infrared appear red. The error tiles show the mean absolute reflectance error over the bands, from 0 (black) to 0.25 (yellow).}
\label{fig:supp_gallery_banana}
\end{figure*}

\begin{figure*}[t]
\centering
\newcommand{\gd}[2][black]{\parbox[c][\dimexpr.105\textwidth+2pt\relax][c]{.1\textwidth}{\centering\tikz{\node[fill=#1,inner sep=0pt,outer sep=0pt,minimum width=.1\textwidth,minimum height=.105\textwidth]{\includegraphics[width=\dimexpr.1\textwidth-.8pt\relax,height=\dimexpr.105\textwidth-.8pt\relax,keepaspectratio]{figures/results/#2}};}}}
\figfont\color{hodmute}
\setlength{\tabcolsep}{1pt}
\begin{tabular}{@{}c ccc ccc ccc@{}}
& \multicolumn{3}{c}{\scriptsize\bfseries\color{hodink} Egg box (22.04\,dB)} & \multicolumn{3}{c}{\scriptsize\bfseries\color{hodink} Brown onion (21.34\,dB)} & \multicolumn{3}{c}{\scriptsize\bfseries\color{hodink} Plush succulent (17.98\,dB)}\\
& \scriptsize\bfseries\color{hodink} Measured & \scriptsize\bfseries\color{hodink} Joint & \scriptsize\bfseries\color{hodink} Error & \scriptsize\bfseries\color{hodink} Measured & \scriptsize\bfseries\color{hodink} Joint & \scriptsize\bfseries\color{hodink} Error & \scriptsize\bfseries\color{hodink} Measured & \scriptsize\bfseries\color{hodink} Joint & \scriptsize\bfseries\color{hodink} Error\\
\rotatebox{90}{\scriptsize 0\textdegree} & \gd{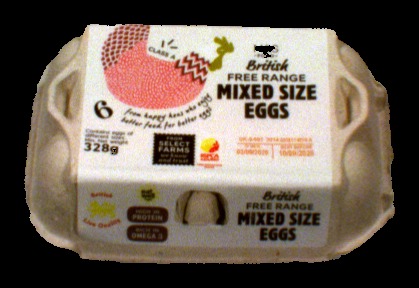} & \gd{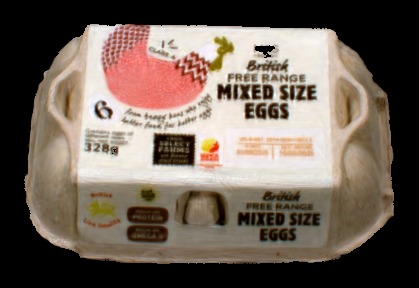} & \gd[galerr]{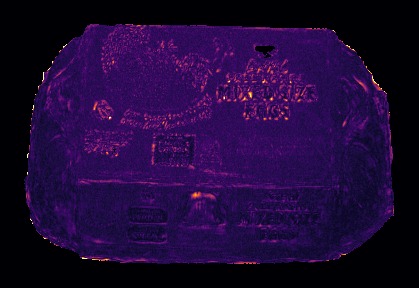} & \gd{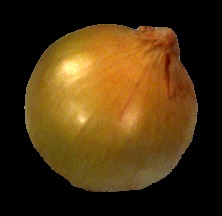} & \gd{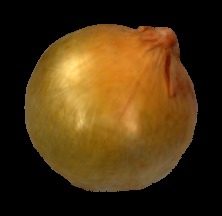} & \gd[galerr]{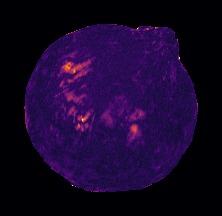} & \gd{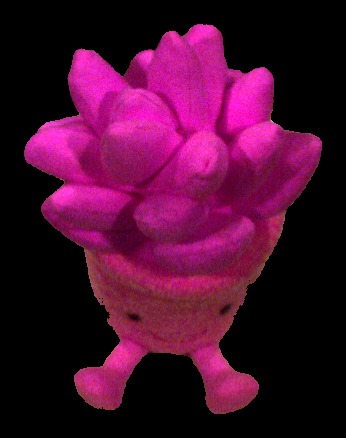} & \gd{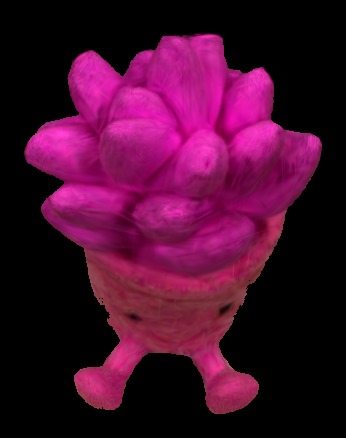} & \gd[galerr]{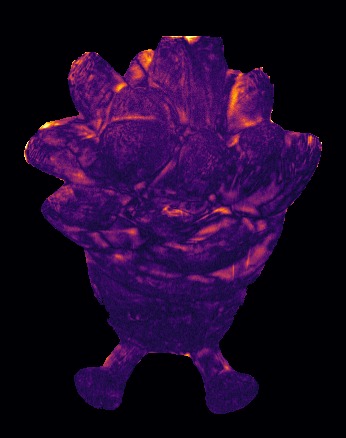}\\
\rotatebox{90}{\scriptsize 60\textdegree} & \gd{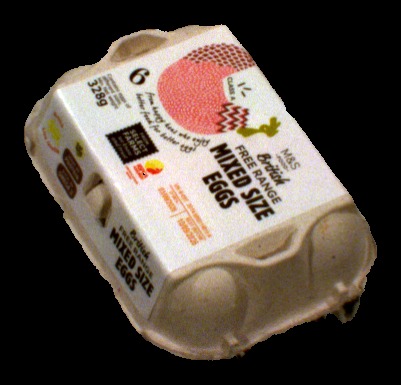} & \gd{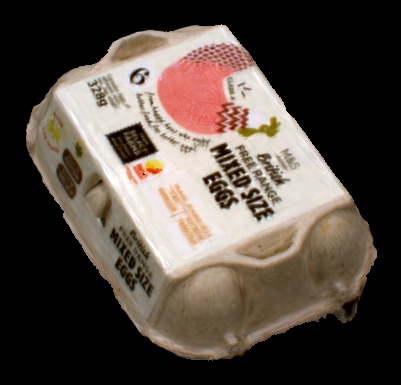} & \gd[galerr]{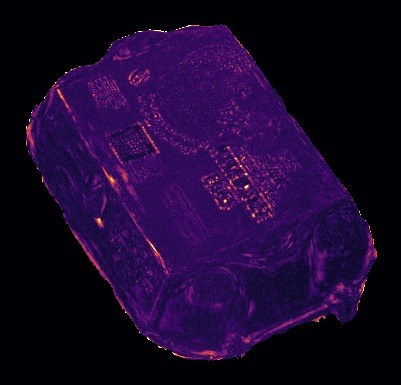} & \gd{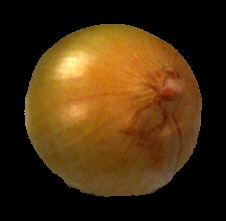} & \gd{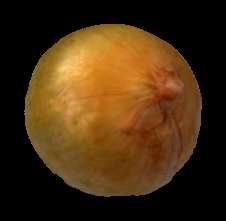} & \gd[galerr]{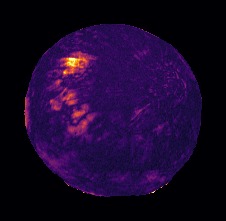} & \gd{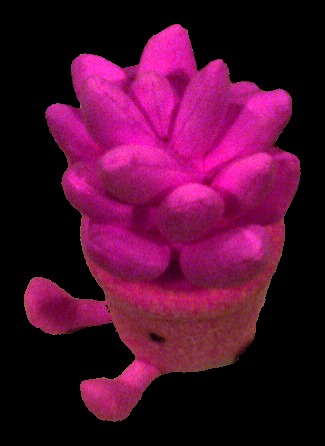} & \gd{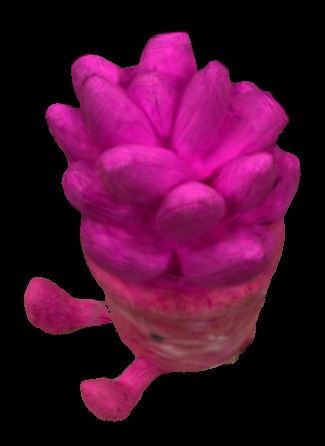} & \gd[galerr]{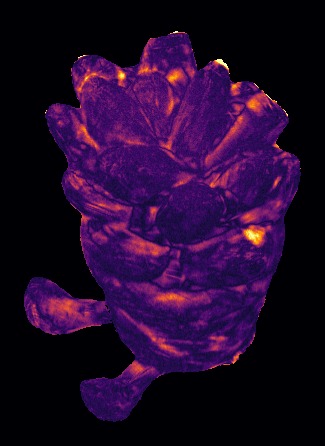}\\
\rotatebox{90}{\scriptsize 120\textdegree} & \gd{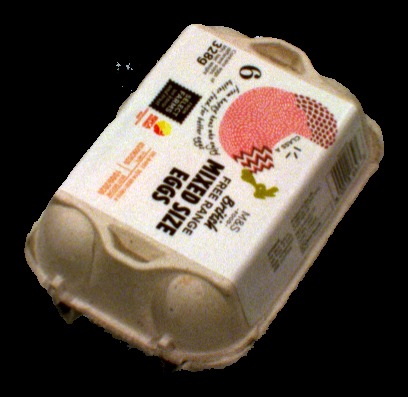} & \gd{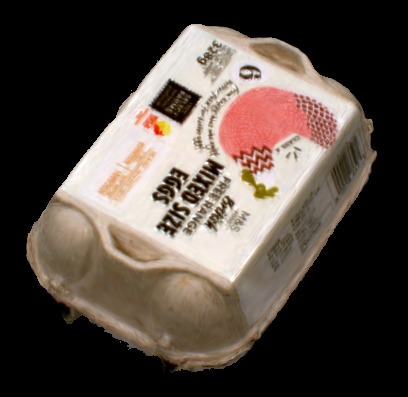} & \gd[galerr]{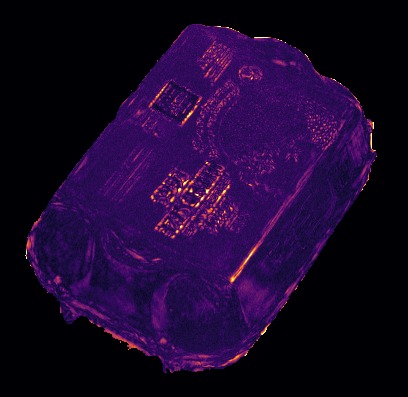} & \gd{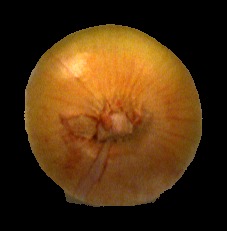} & \gd{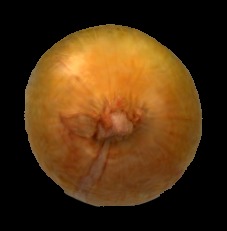} & \gd[galerr]{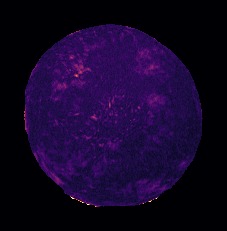} & \gd{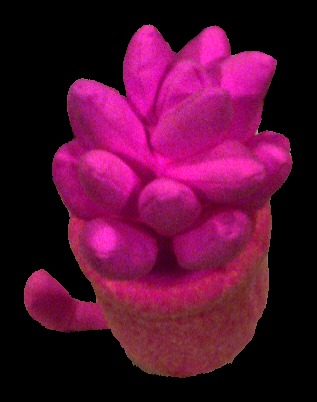} & \gd{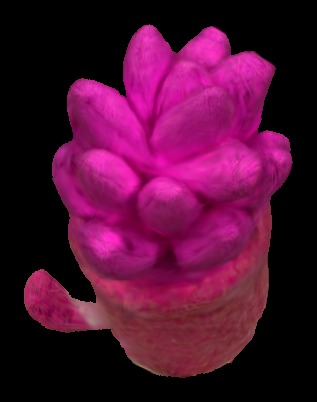} & \gd[galerr]{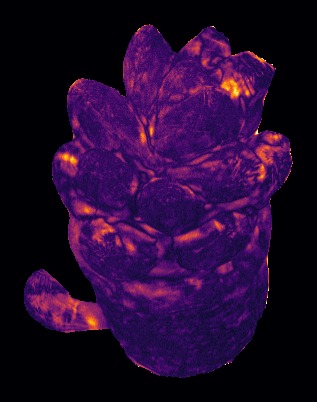}\\
\rotatebox{90}{\scriptsize 180\textdegree} & \gd{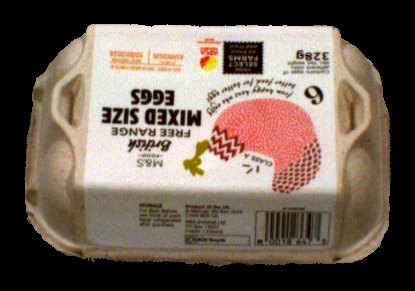} & \gd{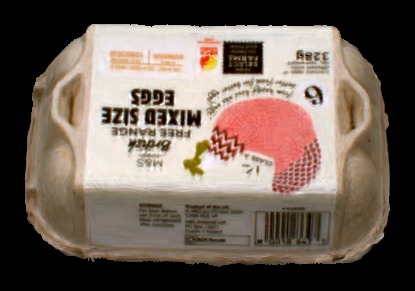} & \gd[galerr]{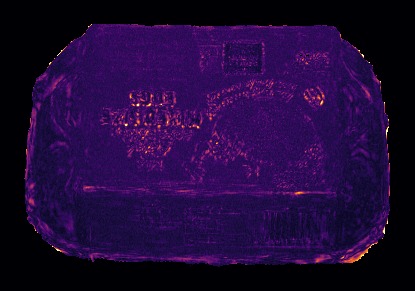} & \gd{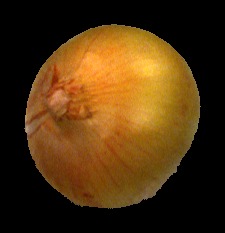} & \gd{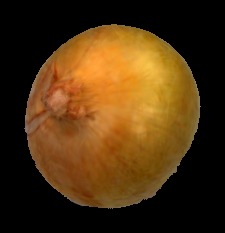} & \gd[galerr]{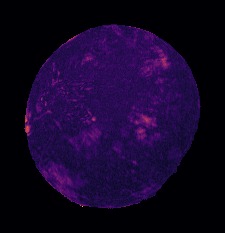} & \gd{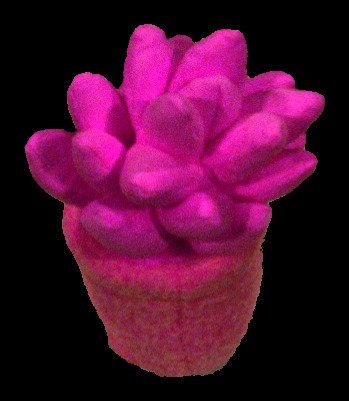} & \gd{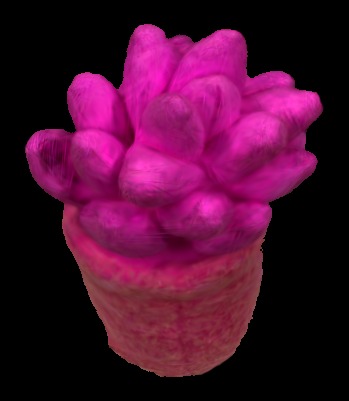} & \gd[galerr]{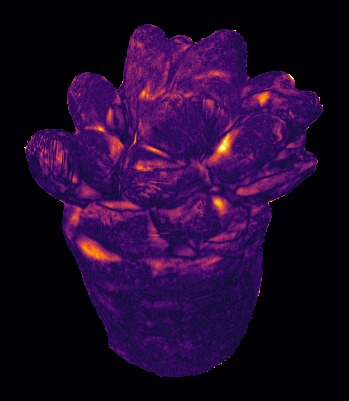}\\
\rotatebox{90}{\scriptsize 240\textdegree} & \gd{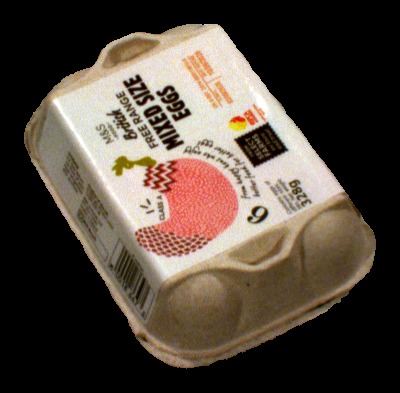} & \gd{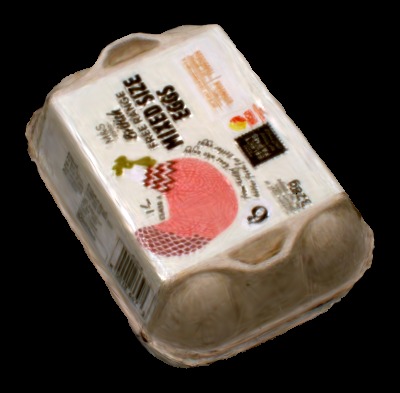} & \gd[galerr]{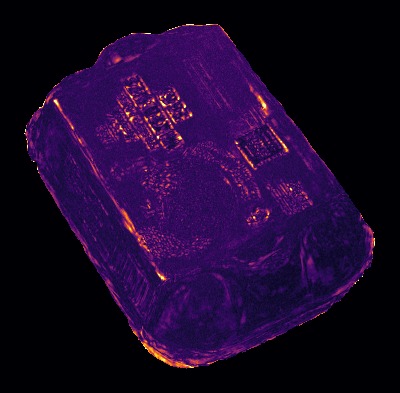} & \gd{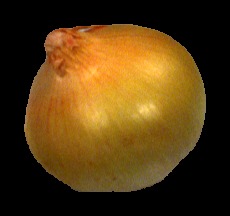} & \gd{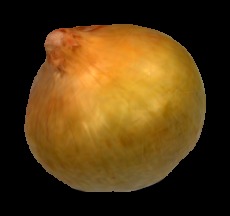} & \gd[galerr]{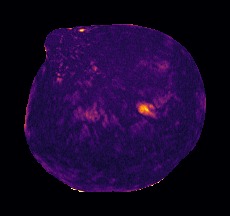} & \gd{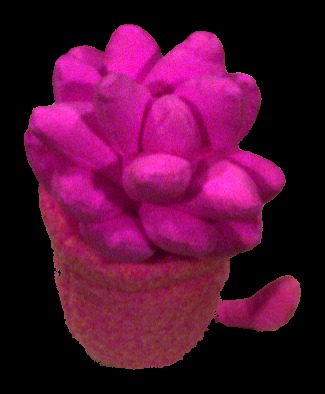} & \gd{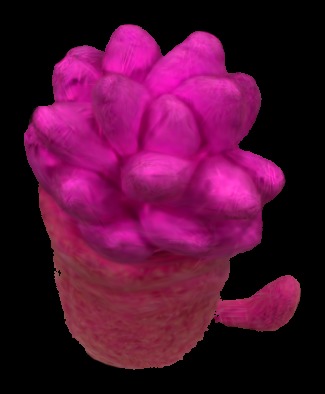} & \gd[galerr]{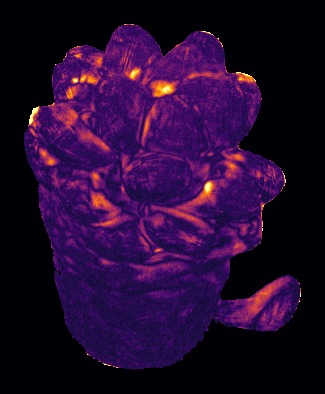}\\
\rotatebox{90}{\scriptsize 300\textdegree} & \gd{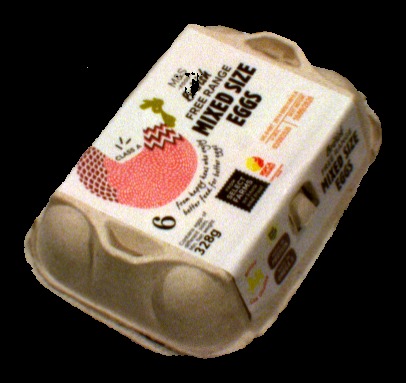} & \gd{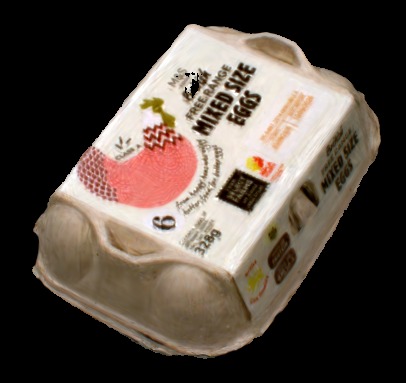} & \gd[galerr]{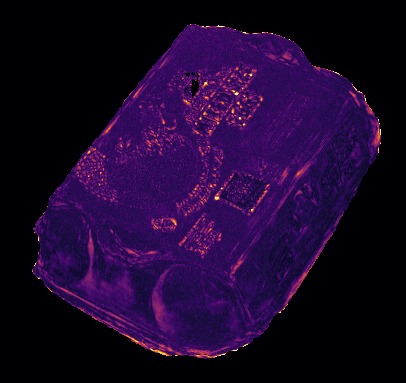} & \gd{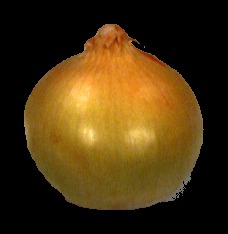} & \gd{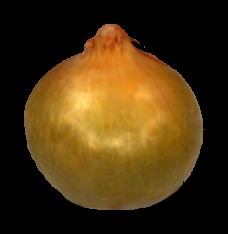} & \gd[galerr]{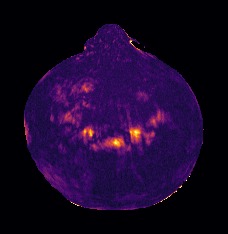} & \gd{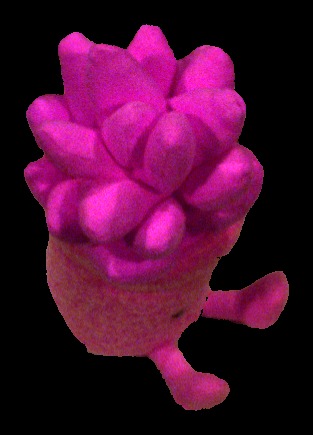} & \gd{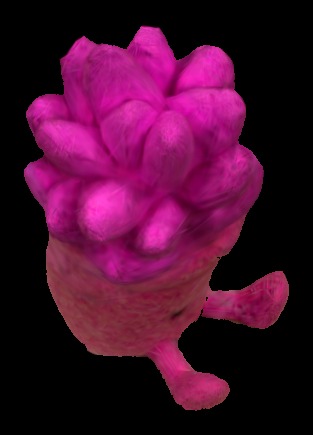} & \gd[galerr]{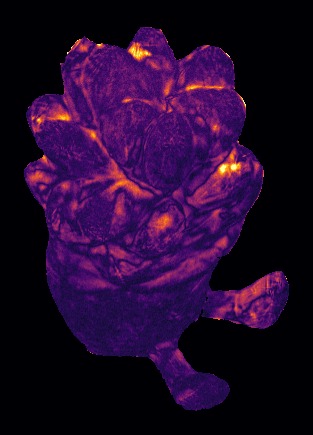}\\
\end{tabular}
\caption{\textbf{Joint RGB+HSI 3DGS on three further objects}, all six held-out views, with the mean PSNR in the headers (\cref{tab:supp_nvs54_hsi48}). Composites and error scale as in \cref{fig:supp_gallery_banana}.}
\label{fig:supp_gallery_objects}
\end{figure*}

\begin{table}[h]
\centering
\caption{\textbf{Training cost} of the hyperspectral novel-view models with 48 training views on the banana, from the runs in \cref{tab:nvs_hsi}. Wall-clock training time and peak GPU memory. Times are comparable only within a GPU type. $^*$Includes one restart from a checkpoint.}
\label{tab:supp_cost}
\footnotesize
\setlength{\tabcolsep}{4pt}
\begin{tabular}{@{}l l cc@{}}
\toprule
Method & GPU & Train (min) & Memory (GB)\\
\midrule
3DGS, 141 bands & RTX 5000 Ada & 7.5 & 2.6\\
Feature 3DGS & RTX A5000 & 3.3 & 2.5\\
Joint 3DGS (ours) & RTX 5000 Ada & 2.2 & 2.5\\
Mip-NeRF 360 & RTX 5000 Ada & 158 & 22.1\\
MultimodalStudio & RTX 5000 Ada & $\approx$276$^*$ & 33.0\\
HS-NeRF\dag & A100 & 9.8 & 11.3\\
UnMix-NeRF\dag & RTX 5000 Ada & 19.8 & 16.8\\
\bottomrule
\end{tabular}
\end{table}
The Gaussian models train in minutes and in under 3\,GB, against hours and 22--33\,GB for Mip-NeRF 360 and MultimodalStudio (\cref{tab:supp_cost}). On the same GPU type, the joint model trains in 2.2\,min on the banana, against 7.5\,min for 3DGS with 141 bands. The models use different representations, so this comparison does not isolate the cost of adding the RGB images.

\subsection{Spectral Compression}
\label{sec:supp_compression}
\Cref{tab:supp_ae} compares a per-pixel autoencoder (141--256--256--$k$, mirrored), trained on object pixels from the training views of four objects, against PCA with the same $k$. With $k=36$, close to the width of the joint model's 35-channel latent, PCA is about 1.5\,dB better than the autoencoder on each of the four objects. Either is 12\,dB or more above the novel-view scores, which suggests that compact spectral representations can preserve substantial spectral detail in these scenes.

\begin{table}[t]
\centering
\caption{\textbf{Per-pixel spectral compression} on held-out views, PSNR\,/\,SAM.}
\label{tab:supp_ae}
\footnotesize
\setlength{\tabcolsep}{2.5pt}
\resizebox{\columnwidth}{!}{%
\begin{tabular}{@{}l cccc@{}}
\toprule
Model & Banana & Egg box & Br.\ onion & Succulent\\
\midrule
PCA, 16 & 28.92\,/\,3.70 & 27.66\,/\,4.20 & 26.95\,/\,4.74 & 29.03\,/\,4.23\\
Autoencoder, 16 & 28.80\,/\,3.73 & 27.70\,/\,4.31 & 28.33\,/\,4.08 & 29.03\,/\,4.25\\
PCA, 36 & 36.73\,/\,1.51 & 35.62\,/\,1.70 & 36.39\,/\,1.60 & 36.91\,/\,1.73\\
Autoencoder, 36 & 35.20\,/\,1.79 & 34.01\,/\,2.07 & 34.90\,/\,1.90 & 35.59\,/\,1.99\\
\bottomrule
\end{tabular}}
\end{table}

The spectral autoencoder that HYDRA~\cite{HYDRA} uses as its teacher (1D convolutions over the spectrum, a 36-dimensional latent) does worse. Trained on the pixel spectra of 17 objects with its published recipe (Huber loss, Adam at $10^{-4}$, learning rate reduced on plateau) until the validation loss stopped improving, it reaches 25.7\,dB on held-back training views, against 31.7\,dB for PCA-36 fitted on the same spectra and 23.8\,dB for its released weights trained on BaySpec data. On an object it never saw (the savoy cabbage), it reaches 28.4\,dB against 31.6\,dB for PCA-36. Its latent is a pooled spectrum, so each latent value only sees neighbouring bands. Averaging every four bands and interpolating back gives 22.0\,dB, and PCA needs 24 components to reach 26.9\,dB on these spectra. HOD spectra therefore carry structure across the whole range that a local encoding discards. An encoding that sees the whole spectrum does better than PCA, but only slightly. On the same 17 objects, a wider MLP autoencoder (141--512--512--36, SiLU, Adam at $10^{-3}$ with cosine decay, 30 epochs) reaches 32.3\,dB, and one that starts at PCA-36 and learns a nonlinear residual reaches 32.4\,dB. These 17 objects are a harder set to compress than the four of \cref{tab:supp_ae}, so the scores here are lower than in that table. Its smaller autoencoder was trained on those four objects only.

\subsection{Render Galleries}
\Cref{fig:supp_gallery_banana} shows all six held-out views of the banana for the three Gaussian models, and \cref{fig:supp_gallery_objects} shows the joint model on three further objects. On the brown onion, the error is largest at the specular highlights, most clearly at $300^\circ$. Because the lamps stay fixed while the object turns (\cref{sec:supp_lamps}), a highlight falls on a different part of the surface in every view, which makes it hard to predict at a held-out one.

\subsection{Paired Comparisons over Objects}
\label{sec:supp_extra_paired}
\begin{figure*}[t]
\centering
\includegraphics[width=\textwidth]{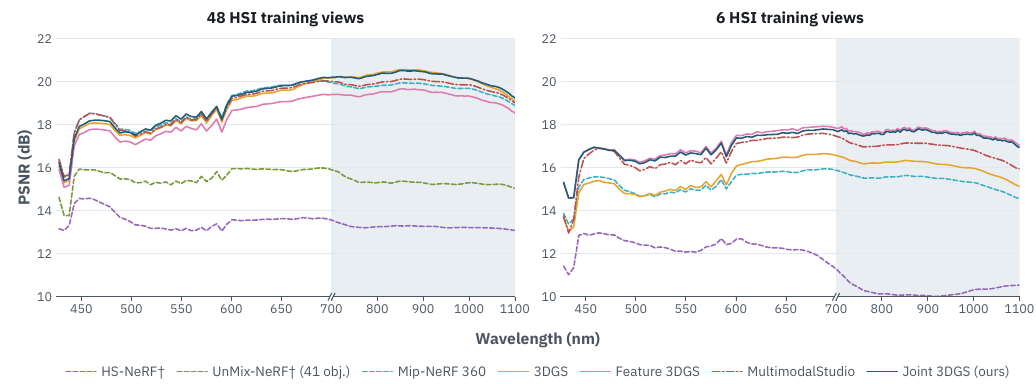}
\caption{\textbf{PSNR across the spectrum}, with 48 (left) and six (right) hyperspectral training views. Each curve is the mean over the objects of the PSNR at each wavelength on the held-out views. UnMix-NeRF\dag\ is averaged over the \suppExtraVsUnmixN{} objects where it converges. The near-infrared region is shaded. Dashed lines are neural fields and solid lines are Gaussian splatting.}
\label{fig:supp_extra_bands}
\end{figure*}
\Cref{tab:supp_extra_paired} compares the joint model with each other method object by object, with 95\% bootstrap confidence intervals over the objects. Where an interval includes zero, the comparison does not separate the two methods. With 48 hyperspectral views, the joint model is ahead of HS-NeRF\dag, UnMix-NeRF\dag\ and Feature 3DGS on every object they share, with a lead of \suppExtraVsLatentPsnr\,dB over Feature 3DGS. Against 3DGS, Mip-NeRF~360 and MultimodalStudio, the mean PSNR differences are small (\suppExtraVsPlainPsnr, \suppExtraVsMipPsnr{} and \suppExtraVsMmsPsnr\,dB) and none is separated. Repeat runs on one GPU type differ by up to 0.22\,dB (\cref{sec:supp_ablation}), and by more than that margin, the joint model is ahead of 3DGS on \suppExtraVsPlainWinsBig{} objects and behind on \suppExtraVsPlainLossBig. In spectral angle, the joint model is better than 3DGS on \suppExtraVsPlainSamWins{} of \suppExtraVsPlainN{} objects and is not separated from MultimodalStudio.

With six hyperspectral views, the joint model has the higher mean PSNR against HS-NeRF\dag, Mip-NeRF~360, 3DGS and MultimodalStudio, and every interval is above zero. It leads 3DGS by \suppExtraSixVsPlainPsnr\,dB, on all \suppExtraSixVsPlainN{} objects, and MultimodalStudio by \suppExtraSixVsMmsPsnr\,dB, on \suppExtraSixVsMmsWins{} of \suppExtraSixVsMmsN. Feature 3DGS is the exception. With its geometry from the RGB images alone, it is slightly ahead of the joint model ($\suppExtraSixVsLatentPsnr$\,dB for the joint model).

\begin{table}[t]
\centering
\caption{\textbf{Paired differences, Joint 3DGS minus each method.} $\Delta$PSNR (dB) and $\Delta$SAM (degrees) are the mean per-object differences of the scores in \cref{tab:supp_nvs54_hsi48,tab:supp_nvs54_hsi6}, with 95\% bootstrap confidence intervals over the objects in brackets. Positive $\Delta$PSNR and negative $\Delta$SAM favour the joint model. Wins: objects with higher PSNR / lower SAM for the joint model. $^\ddagger$UnMix-NeRF\dag{} at 48 views: the 41 objects where it converges.}
\label{tab:supp_extra_paired}
\footnotesize
\setlength{\tabcolsep}{1.5pt}
\begin{tabular}{@{}l r r@{\,}l r@{\,}l c@{}}
\toprule
Joint 3DGS $-$ & $n$ & \multicolumn{2}{c}{$\Delta$PSNR (dB)} & \multicolumn{2}{c}{$\Delta$SAM ($^\circ$)} & Wins\\
\midrule
\multicolumn{7}{@{}l}{\textit{48 HSI training views}}\\
HS-NeRF\dag & 54 & $+5.94$ & {\scriptsize$[5.15,6.76]$} & $-4.43$ & {\scriptsize$[-5.44,-3.51]$} & 54/54\\
UnMix-NeRF\dag$^\ddagger$ & 41 & $+3.84$ & {\scriptsize$[3.03,4.78]$} & $-2.46$ & {\scriptsize$[-3.44,-1.65]$} & 41/40\\
Mip-NeRF 360 & 54 & $+0.16$ & {\scriptsize$[-0.02,0.34]$} & $-0.20$ & {\scriptsize$[-0.51,0.03]$} & 31/27\\
3DGS & 54 & $+0.10$ & {\scriptsize$[-0.03,0.20]$} & $-0.36$ & {\scriptsize$[-0.49,-0.24]$} & 40/47\\
Feature 3DGS & 54 & $+0.66$ & {\scriptsize$[0.55,0.79]$} & $-0.34$ & {\scriptsize$[-0.46,-0.25]$} & 54/53\\
MultimodalStudio & 54 & $+0.18$ & {\scriptsize$[-0.01,0.37]$} & $+0.09$ & {\scriptsize$[-0.09,0.27]$} & 33/22\\
\midrule
\multicolumn{7}{@{}l}{\textit{6 HSI training views}}\\
HS-NeRF\dag & 54 & $+6.32$ & {\scriptsize$[5.40,7.24]$} & $-4.22$ & {\scriptsize$[-5.22,-3.16]$} & 54/47\\
Mip-NeRF 360 & 54 & $+1.87$ & {\scriptsize$[1.33,2.48]$} & $-2.97$ & {\scriptsize$[-4.67,-1.54]$} & 53/44\\
3DGS & 54 & $+1.46$ & {\scriptsize$[1.27,1.66]$} & $-0.32$ & {\scriptsize$[-1.01,0.45]$} & 54/39\\
Feature 3DGS & 54 & $-0.07$ & {\scriptsize$[-0.12,-0.02]$} & $+0.26$ & {\scriptsize$[0.09,0.45]$} & 19/17\\
MultimodalStudio & 54 & $+0.66$ & {\scriptsize$[0.39,0.95]$} & $-1.12$ & {\scriptsize$[-3.21,0.19]$} & 37/34\\
\bottomrule
\end{tabular}
\end{table}

\subsection{Accuracy across the Spectrum}
\label{sec:supp_extra_bands}
\Cref{fig:supp_extra_bands} gives each method's PSNR across the spectrum, and \cref{tab:supp_extra_visnir} averages it over the visible and the near-infrared. Every method except HS-NeRF\dag\ and UnMix-NeRF\dag\ scores lower in the visible than in the near-infrared. With 48 views, the joint model and 3DGS are equal in the near-infrared (\suppExtraJointNir\,dB), and the joint model's small lead lies in the visible (\suppExtraJointPlainVis\,dB). There, Mip-NeRF~360, the joint model and MultimodalStudio are within 0.1\,dB of each other. With six views, the joint model's lead over 3DGS is similar in both ranges (\suppExtraSixJointPlainVis\,dB visible, \suppExtraSixJointPlainNir\,dB near-infrared) and holds on all \suppExtraGrpAllN{} objects, so the six-view gain is not confined to the visible. Feature 3DGS is about 0.1\,dB above the joint model in both ranges. HS-NeRF\dag\ is the only method whose near-infrared PSNR at six views is well below its visible PSNR (\suppExtraSixHsnerfNir{} against \suppExtraSixHsnerfVis\,dB).

\begin{table}[t]
\centering
\caption{\textbf{Visible and near-infrared PSNR} (dB). The PSNR of \cref{fig:supp_extra_bands} averaged over the bands below 700\,nm (VIS) and from 700\,nm (NIR), then over the $n$ objects. PSNR averaged band by band is not the same quantity as the all-band PSNR of \cref{tab:supp_nvs54_means}, so the two tables are not directly comparable. Best in bold among methods with every object. $^\ddagger$UnMix-NeRF\dag{} at 48 views: the 41 objects where it converges.}
\label{tab:supp_extra_visnir}
\footnotesize
\setlength{\tabcolsep}{3pt}
\begin{tabular}{@{}l ccc ccc@{}}
\toprule
 & \multicolumn{3}{c}{48 HSI views} & \multicolumn{3}{c}{6 HSI views}\\
\cmidrule(lr){2-4}\cmidrule(l){5-7}
Method & $n$ & VIS & NIR & $n$ & VIS & NIR\\
\midrule
HS-NeRF\dag & 54 & 13.57 & 13.25 & 54 & 12.32 & 10.30\\
UnMix-NeRF\dag$^\ddagger$ & 41 & 15.59 & 15.31 & -- & -- & --\\
Mip-NeRF 360 & 54 & \textbf{18.64} & 19.66 & 54 & 15.27 & 15.37\\
3DGS & 54 & 18.44 & \textbf{20.14} & 54 & 15.49 & 16.03\\
Feature 3DGS & 54 & 18.03 & 19.32 & 54 & \textbf{16.97} & \textbf{17.61}\\
MultimodalStudio & 54 & 18.57 & 19.81 & 54 & 16.56 & 16.87\\
Joint 3DGS (ours) & 54 & 18.59 & \textbf{20.14} & 54 & 16.88 & 17.52\\
\bottomrule
\end{tabular}
\end{table}

\subsection{Results by Object Group}
\label{sec:supp_extra_groups}
\begin{table}[t]
\centering
\caption{\textbf{Results by object group.} Hyperspectral PSNR (dB) of Joint 3DGS and 3DGS with 48 HSI views, as the mean over the group's objects. $\Delta_6$ is Joint 3DGS minus 3DGS with six HSI views, as the mean and range over the group's objects. UnMix\dag\ counts the objects on which UnMix-NeRF\dag\ collapses. The groups follow the dataset's object metadata, with one category, one primary material and one most prominent surface per object. Groups with fewer than three objects are left out.}
\label{tab:supp_extra_groups}
\footnotesize
\setlength{\tabcolsep}{2.5pt}
\begin{tabular}{@{}l r cc r@{\,}l c@{}}
\toprule
 & & \multicolumn{2}{c}{48 views} & \multicolumn{2}{c}{} & \\
\cmidrule(lr){3-4}
Group & $n$ & Joint & 3DGS & \multicolumn{2}{c}{$\Delta_6$ (range)} & UnMix\dag\\
\midrule
All objects & 54 & 19.26 & 19.16 & $+1.46$ & {\scriptsize(0.31--4.19)} & 13\\
\midrule
\multicolumn{7}{@{}l}{\textit{Category}}\\
Food and plants & 14 & 19.97 & 19.87 & $+1.50$ & {\scriptsize(0.32--2.34)} & 0\\
Household and decor & 12 & 18.76 & 18.51 & $+1.21$ & {\scriptsize(0.41--2.11)} & 4\\
Electronics and robotics & 9 & 19.62 & 19.63 & $+1.50$ & {\scriptsize(0.46--3.09)} & 4\\
Clothing and accessories & 8 & 20.03 & 20.17 & $+1.70$ & {\scriptsize(0.93--2.77)} & 2\\
Tools and materials & 4 & 18.63 & 18.46 & $+1.34$ & {\scriptsize(1.07--1.68)} & 1\\
Toys and models & 4 & 17.22 & 16.92 & $+1.77$ & {\scriptsize(0.31--4.19)} & 0\\
Books and stationery & 3 & 18.41 & 18.32 & $+1.22$ & {\scriptsize(0.61--1.91)} & 2\\
\midrule
\multicolumn{7}{@{}l}{\textit{Primary material}}\\
Mixed / unclear & 14 & 19.18 & 19.04 & $+1.36$ & {\scriptsize(0.31--2.70)} & 7\\
Organic / food & 14 & 19.97 & 19.87 & $+1.50$ & {\scriptsize(0.32--2.34)} & 0\\
Plastic / resin & 8 & 18.99 & 18.92 & $+1.69$ & {\scriptsize(0.61--4.19)} & 1\\
Textile / leather & 8 & 19.90 & 20.01 & $+1.63$ & {\scriptsize(0.91--2.77)} & 1\\
Metal & 4 & 16.85 & 16.66 & $+0.84$ & {\scriptsize(0.41--1.24)} & 2\\
Paper / pulp & 4 & 19.53 & 19.37 & $+1.59$ & {\scriptsize(1.14--2.11)} & 1\\
\midrule
\multicolumn{7}{@{}l}{\textit{Most prominent surface}}\\
Textured / fibrous & 25 & 19.05 & 18.93 & $+1.43$ & {\scriptsize(0.32--2.77)} & 4\\
Reflective / glossy & 24 & 20.05 & 19.97 & $+1.51$ & {\scriptsize(0.31--4.19)} & 8\\
Transparent / translucent & 5 & 16.57 & 16.43 & $+1.37$ & {\scriptsize(0.65--1.72)} & 1\\
\bottomrule
\end{tabular}
\end{table}

\Cref{tab:supp_extra_groups} breaks the results down by object category, primary material and most prominent surface. The hardest groups for the joint model at 48 views are the transparent and translucent objects (\suppExtraGrpTransparentTranslucentJoint\,dB, \suppExtraGrpTransparentTranslucentN{} objects) and the metal ones (\suppExtraGrpMetalJoint\,dB, \suppExtraGrpMetalN{} objects), against \suppExtraGrpAllJoint\,dB over all objects. The six-view gain of the joint model over 3DGS is positive on every object of every group. Its group means range from \suppExtraGrpMetalDiffSix\,dB (metal) to \suppExtraGrpToysAndModelsDiffSix\,dB (toys and models), but those two groups have four objects each and their per-object ranges overlap, so the table does not show that the gain depends on the group. UnMix-NeRF\dag's collapses are uneven. It collapses on none of the \suppExtraGrpFoodAndPlantsN{} food and plant objects, on \suppExtraGrpMixedUnclearUnmix{} of the \suppExtraGrpMixedUnclearN{} objects of mixed or unclear material and on \suppExtraGrpReflectiveGlossyUnmix{} of the \suppExtraGrpReflectiveGlossyN{} glossy ones.

\section{Per-Object Novel-View Results}
\label{sec:supp_nvs_results}
\Cref{tab:supp_nvs54_hsi48,tab:supp_nvs54_hsi6,tab:supp_nvs54_rgb} list every object, scored as in the main paper: on the six held-out views at $48^\circ$, for bands from 425\,nm, inside the object mask. In these tables, ``collapsed'' marks an UnMix-NeRF\dag\ run whose rendered spectrum collapsed to zero (\cref{sec:supp_baselines}). It has no score and is not counted in that method's mean ($^\ddagger$). For the six objects marked $^\circ$ (telephone, fleece, jeans, pump bottle, tissues, place setting), the object masks are visibly too loose or too tight.

\begin{table*}[p]
\centering
\caption{\textbf{Per-object hyperspectral novel-view synthesis, 48 HSI training views.} PSNR (dB)\,/\,spectral angle (degrees), mean over the six held-out views, with the best PSNR per object in bold. $^\circ$Less accurate object mask. ``collapsed'': UnMix-NeRF\dag's rendered spectrum collapses to zero in training (\cref{sec:supp_baselines}). $^\ddagger$Mean over the objects where the method converges.}
\label{tab:supp_nvs54_hsi48}
\scriptsize
\setlength{\tabcolsep}{3pt}
\renewcommand{\arraystretch}{0.92}
\begin{tabular}{@{}l ccccccc@{}}
\toprule
Object & HS-NeRF\dag & UnMix-NeRF\dag & Mip-NeRF 360 & 3DGS & Feature 3DGS & MultimodalStudio & Joint 3DGS (ours)\\
\midrule
Aerosol can & 14.17\,/\,10.7 & collapsed & 18.85\,/\,9.8 & 18.43\,/\,10.3 & 18.03\,/\,10.0 & \textbf{19.32}\,/\,9.9 & 18.59\,/\,9.8\\
Aluminium angle & 11.14\,/\,9.9 & 10.49\,/\,9.4 & 15.37\,/\,8.9 & \textbf{15.81}\,/\,9.0 & 15.01\,/\,9.0 & 15.26\,/\,8.7 & 15.62\,/\,8.6\\
Banana, day 0 & 19.52\,/\,5.9 & 21.36\,/\,7.3 & 22.69\,/\,5.7 & 22.43\,/\,6.3 & 22.01\,/\,6.0 & \textbf{22.82}\,/\,5.7 & 22.68\,/\,5.8\\
Banana, day 2 & 17.42\,/\,6.7 & 20.08\,/\,7.8 & 21.79\,/\,6.1 & 21.94\,/\,6.6 & 21.53\,/\,6.3 & \textbf{22.30}\,/\,6.0 & 22.09\,/\,6.2\\
Banana, day 6 & 14.86\,/\,8.4 & 19.93\,/\,8.5 & \textbf{23.50}\,/\,6.9 & 22.29\,/\,7.7 & 22.02\,/\,7.0 & 22.78\,/\,6.8 & 22.62\,/\,6.9\\
Banana, day 8 & 11.22\,/\,14.4 & 19.17\,/\,11.3 & \textbf{24.94}\,/\,8.4 & 23.96\,/\,9.1 & 23.01\,/\,8.5 & 24.24\,/\,8.2 & 23.62\,/\,8.3\\
Beaded pear & 12.60\,/\,13.2 & 15.90\,/\,10.4 & 17.95\,/\,10.1 & \textbf{18.51}\,/\,10.3 & 18.08\,/\,9.6 & 18.28\,/\,9.3 & 18.32\,/\,9.5\\
Bench vice & 14.52\,/\,22.0 & 15.23\,/\,17.1 & \textbf{17.17}\,/\,14.6 & 16.60\,/\,14.7 & 16.50\,/\,14.7 & 16.64\,/\,14.7 & 17.16\,/\,14.5\\
Book & 15.44\,/\,16.0 & collapsed & \textbf{21.38}\,/\,12.1 & 20.64\,/\,12.7 & 20.28\,/\,12.8 & 20.33\,/\,12.4 & 20.59\,/\,12.5\\
Boot & 17.52\,/\,15.5 & collapsed & 20.14\,/\,13.0 & 19.89\,/\,13.2 & 19.51\,/\,13.6 & 19.18\,/\,13.3 & \textbf{20.34}\,/\,13.1\\
Brown onion & 8.68\,/\,11.3 & 18.96\,/\,7.2 & 21.62\,/\,6.3 & 21.56\,/\,6.6 & 20.79\,/\,6.4 & \textbf{21.77}\,/\,6.1 & 21.34\,/\,6.3\\
Cactus pot & 12.50\,/\,19.7 & 10.94\,/\,12.6 & 17.38\,/\,11.5 & 17.31\,/\,11.9 & 16.82\,/\,11.8 & \textbf{17.70}\,/\,11.2 & 17.40\,/\,11.4\\
Camera & 13.05\,/\,25.4 & 14.66\,/\,20.8 & \textbf{19.89}\,/\,15.4 & 19.25\,/\,16.3 & 17.51\,/\,16.9 & 19.39\,/\,14.8 & 19.05\,/\,16.1\\
Controller & 14.72\,/\,22.5 & 9.87\,/\,29.7 & 21.37\,/\,14.6 & 22.60\,/\,14.3 & 22.01\,/\,14.2 & \textbf{23.38}\,/\,13.8 & 22.74\,/\,14.3\\
Drill & 15.99\,/\,19.5 & collapsed & 21.85\,/\,14.9 & 21.75\,/\,15.9 & 20.81\,/\,15.5 & \textbf{22.28}\,/\,14.6 & 21.64\,/\,15.1\\
Egg box & 17.79\,/\,7.1 & 21.08\,/\,6.6 & \textbf{22.44}\,/\,6.4 & 21.65\,/\,7.1 & 21.73\,/\,6.5 & 22.17\,/\,6.4 & 22.04\,/\,6.5\\
Fake flowers & 14.87\,/\,9.7 & 13.66\,/\,10.2 & \textbf{18.80}\,/\,8.0 & 18.07\,/\,8.7 & 18.11\,/\,8.2 & 18.02\,/\,8.4 & 18.19\,/\,8.0\\
Fennel & 11.35\,/\,14.9 & 14.99\,/\,11.6 & 16.71\,/\,8.5 & 17.40\,/\,9.0 & 16.77\,/\,9.0 & 17.16\,/\,8.6 & \textbf{17.57}\,/\,8.5\\
Fleece$^\circ$ & 16.82\,/\,10.2 & 17.73\,/\,9.8 & 21.04\,/\,9.2 & \textbf{23.28}\,/\,9.9 & 20.10\,/\,9.5 & 23.22\,/\,8.8 & 21.05\,/\,9.5\\
Framed print & 14.03\,/\,30.0 & collapsed & 20.49\,/\,19.2 & 20.88\,/\,19.6 & 20.60\,/\,20.2 & 20.82\,/\,19.2 & \textbf{21.07}\,/\,20.1\\
Frog bag & 14.54\,/\,8.1 & 18.68\,/\,8.6 & 19.62\,/\,7.4 & 20.14\,/\,7.7 & 19.41\,/\,7.6 & 19.94\,/\,7.5 & \textbf{20.21}\,/\,7.4\\
Garden gloves & 11.40\,/\,11.4 & 14.89\,/\,10.8 & 15.08\,/\,10.3 & 14.95\,/\,10.8 & 14.94\,/\,10.6 & 15.02\,/\,10.5 & \textbf{15.50}\,/\,10.2\\
Glass cup & 8.98\,/\,18.9 & 10.14\,/\,11.9 & 13.47\,/\,13.8 & 14.55\,/\,11.1 & 14.32\,/\,11.0 & 13.98\,/\,10.8 & \textbf{14.61}\,/\,10.8\\
Glow controller & 13.12\,/\,22.0 & 15.26\,/\,22.0 & 22.45\,/\,14.4 & 21.76\,/\,15.6 & 20.70\,/\,14.8 & \textbf{22.53}\,/\,13.6 & 21.94\,/\,14.4\\
Green apple & 9.09\,/\,15.5 & 15.00\,/\,7.4 & 21.54\,/\,6.7 & 21.53\,/\,7.0 & 20.77\,/\,6.9 & \textbf{21.58}\,/\,6.5 & 21.26\,/\,6.8\\
Headphones & 10.20\,/\,30.6 & collapsed & 20.53\,/\,14.9 & 20.76\,/\,14.8 & 20.27\,/\,15.1 & 20.19\,/\,15.2 & \textbf{20.86}\,/\,14.7\\
Jeans$^\circ$ & 15.71\,/\,10.8 & 15.45\,/\,15.5 & \textbf{21.88}\,/\,8.8 & 20.85\,/\,9.5 & 20.44\,/\,9.9 & 21.12\,/\,9.0 & 20.90\,/\,9.5\\
Kintsugi bowl & 16.42\,/\,24.8 & collapsed & 20.31\,/\,19.5 & 19.94\,/\,18.9 & 20.42\,/\,19.5 & 20.37\,/\,19.0 & \textbf{20.91}\,/\,19.1\\
LEGO Hubble & 10.57\,/\,20.4 & 11.19\,/\,17.6 & 11.21\,/\,18.4 & 11.85\,/\,17.8 & 12.12\,/\,17.8 & \textbf{12.29}\,/\,17.8 & 12.28\,/\,17.5\\
Mortar & 18.93\,/\,26.0 & collapsed & 21.65\,/\,22.9 & 21.62\,/\,22.3 & 21.08\,/\,23.7 & 21.78\,/\,22.4 & \textbf{22.21}\,/\,22.8\\
Paper bag & 13.92\,/\,11.0 & 17.07\,/\,10.7 & 18.67\,/\,8.6 & 19.02\,/\,9.1 & 18.86\,/\,9.0 & 18.64\,/\,8.7 & \textbf{19.20}\,/\,8.8\\
Pen pot & 12.49\,/\,22.7 & collapsed & \textbf{15.71}\,/\,20.2 & 15.30\,/\,19.4 & 15.07\,/\,19.4 & 15.56\,/\,19.2 & 15.43\,/\,18.9\\
Pineapple & 14.49\,/\,11.9 & 14.67\,/\,13.8 & 17.60\,/\,9.9 & 17.33\,/\,10.2 & 17.33\,/\,10.4 & 17.17\,/\,10.6 & \textbf{17.66}\,/\,9.7\\
Place setting$^\circ$ & 19.19\,/\,11.1 & 17.18\,/\,11.2 & 20.13\,/\,10.0 & 21.12\,/\,10.0 & 20.97\,/\,9.8 & 20.62\,/\,10.1 & \textbf{21.22}\,/\,9.7\\
Plastic skull & 11.97\,/\,11.5 & 14.06\,/\,10.2 & 16.00\,/\,8.7 & 16.55\,/\,9.2 & 15.79\,/\,9.3 & 15.21\,/\,8.9 & \textbf{16.68}\,/\,8.9\\
Plush succulent & 11.31\,/\,10.5 & 15.24\,/\,9.6 & \textbf{18.28}\,/\,8.1 & 17.91\,/\,8.9 & 17.50\,/\,8.8 & 18.00\,/\,8.3 & 17.98\,/\,8.5\\
Pump bottle$^\circ$ & 8.42\,/\,17.9 & 11.36\,/\,12.2 & 13.38\,/\,11.9 & 13.86\,/\,12.0 & 13.85\,/\,12.6 & 13.18\,/\,12.4 & \textbf{14.32}\,/\,12.2\\
Red apple & 9.09\,/\,12.0 & 17.20\,/\,7.3 & 21.53\,/\,6.3 & 21.20\,/\,6.8 & 21.05\,/\,6.4 & \textbf{21.66}\,/\,6.2 & 21.26\,/\,6.4\\
Red onion & 10.36\,/\,13.0 & 12.14\,/\,15.4 & 20.05\,/\,7.1 & 20.97\,/\,7.2 & 20.12\,/\,7.1 & \textbf{21.57}\,/\,6.6 & 20.67\,/\,7.0\\
Robot car & 13.72\,/\,24.3 & collapsed & 18.61\,/\,15.7 & 18.67\,/\,16.0 & 18.24\,/\,16.0 & 17.77\,/\,16.6 & \textbf{18.94}\,/\,15.6\\
Robot hand & 13.85\,/\,26.8 & collapsed & \textbf{16.20}\,/\,20.9 & 15.80\,/\,20.8 & 15.44\,/\,21.4 & 15.94\,/\,21.3 & 16.02\,/\,21.1\\
Rosemary & 12.49\,/\,15.0 & 12.87\,/\,18.0 & \textbf{14.15}\,/\,13.3 & 13.09\,/\,14.8 & 12.99\,/\,14.4 & 12.80\,/\,16.1 & 13.62\,/\,13.4\\
Roses & 13.31\,/\,11.4 & 11.39\,/\,11.8 & 16.00\,/\,9.0 & 15.86\,/\,9.7 & 15.87\,/\,9.3 & 16.08\,/\,9.4 & \textbf{16.24}\,/\,8.9\\
Rubik's cube & 7.40\,/\,28.9 & 9.16\,/\,20.2 & 20.84\,/\,10.8 & 21.38\,/\,14.0 & 21.18\,/\,12.6 & 21.15\,/\,10.2 & \textbf{21.93}\,/\,12.0\\
Running shoe & 16.55\,/\,9.8 & 15.16\,/\,11.7 & 21.15\,/\,8.7 & 21.24\,/\,9.3 & 20.75\,/\,8.8 & 20.80\,/\,8.6 & \textbf{21.49}\,/\,8.6\\
Sandwich & 10.92\,/\,12.5 & 12.72\,/\,11.0 & 15.94\,/\,9.4 & 17.13\,/\,9.5 & 16.65\,/\,9.3 & 16.25\,/\,9.6 & \textbf{17.24}\,/\,9.1\\
Savoy cabbage & 15.14\,/\,8.7 & 20.46\,/\,6.7 & \textbf{21.72}\,/\,6.5 & 21.44\,/\,7.0 & 21.40\,/\,6.8 & 20.88\,/\,6.6 & 21.66\,/\,6.7\\
Shoe care & 15.91\,/\,10.2 & 18.84\,/\,9.1 & 18.12\,/\,10.5 & 19.70\,/\,9.2 & 19.58\,/\,9.1 & 19.12\,/\,8.8 & \textbf{20.10}\,/\,8.9\\
Ski goggles & 10.76\,/\,20.5 & collapsed & 18.13\,/\,15.0 & \textbf{19.18}\,/\,14.3 & 17.95\,/\,14.4 & 18.32\,/\,13.9 & 19.03\,/\,14.0\\
Socks & 10.06\,/\,12.3 & 13.47\,/\,8.6 & \textbf{22.67}\,/\,6.8 & 21.83\,/\,7.6 & 19.75\,/\,7.3 & 21.30\,/\,6.9 & 21.74\,/\,7.1\\
Speakers & 15.85\,/\,8.6 & 17.87\,/\,8.2 & 19.54\,/\,7.8 & 19.93\,/\,8.1 & 19.78\,/\,7.9 & 20.06\,/\,7.8 & \textbf{20.16}\,/\,7.8\\
Telephone$^\circ$ & 9.53\,/\,15.0 & 13.21\,/\,14.3 & 14.01\,/\,19.5 & \textbf{14.35}\,/\,11.9 & 11.10\,/\,15.8 & 11.85\,/\,10.8 & 13.90\,/\,13.0\\
Tissues$^\circ$ & 9.42\,/\,14.3 & 15.26\,/\,9.9 & 16.28\,/\,9.4 & 16.18\,/\,9.9 & 15.61\,/\,10.3 & 16.28\,/\,9.1 & \textbf{16.29}\,/\,9.8\\
Trackball & 16.15\,/\,22.5 & collapsed & 23.79\,/\,14.5 & 23.55\,/\,15.0 & 22.12\,/\,14.7 & \textbf{24.25}\,/\,13.6 & 23.01\,/\,14.4\\
\midrule
Mean (54 objects) & 13.32\,/\,15.6 & 15.22\,/\,12.1$^\ddagger$ & 19.10\,/\,11.4 & 19.16\,/\,11.6 & 18.61\,/\,11.5 & 19.08\,/\,11.1 & 19.26\,/\,11.2\\
\bottomrule
\end{tabular}
\end{table*}

\begin{table*}[p]
\centering
\caption{\textbf{Per-object hyperspectral novel-view synthesis, six HSI training views} (every eighth of the 48). Joint 3DGS, Feature 3DGS and MultimodalStudio also see the 42 RGB training images. PSNR (dB)\,/\,spectral angle (degrees), mean over the six held-out views, with the best PSNR per object in bold. $^\circ$Less accurate object mask.}
\label{tab:supp_nvs54_hsi6}
\scriptsize
\setlength{\tabcolsep}{3pt}
\renewcommand{\arraystretch}{0.92}
\begin{tabular}{@{}l cccccc@{}}
\toprule
Object & HS-NeRF\dag & Mip-NeRF 360 & 3DGS & Feature 3DGS & MultimodalStudio & Joint 3DGS (ours)\\
\midrule
Aerosol can & 11.92\,/\,14.4 & 17.09\,/\,12.6 & 16.75\,/\,13.0 & 17.12\,/\,10.9 & 16.98\,/\,13.9 & \textbf{17.16}\,/\,10.8\\
Aluminium angle & 6.59\,/\,15.1 & 13.02\,/\,12.4 & 12.30\,/\,11.8 & 13.46\,/\,10.2 & \textbf{13.91}\,/\,11.6 & 13.54\,/\,10.3\\
Banana, day 0 & 9.35\,/\,13.0 & 20.21\,/\,8.3 & 18.99\,/\,9.0 & \textbf{20.89}\,/\,6.5 & 20.02\,/\,7.6 & 20.88\,/\,6.6\\
Banana, day 2 & 8.63\,/\,12.9 & 19.53\,/\,8.8 & 18.42\,/\,9.6 & \textbf{20.66}\,/\,6.8 & 19.75\,/\,7.5 & 20.63\,/\,6.8\\
Banana, day 6 & 9.81\,/\,13.6 & 18.69\,/\,12.1 & 18.68\,/\,11.0 & 20.97\,/\,7.5 & 20.52\,/\,7.7 & \textbf{21.02}\,/\,7.6\\
Banana, day 8 & 11.03\,/\,15.4 & 19.40\,/\,15.8 & 20.30\,/\,12.8 & 22.06\,/\,9.3 & 21.68\,/\,9.9 & \textbf{22.14}\,/\,9.3\\
Beaded pear & 11.10\,/\,14.9 & 16.05\,/\,14.7 & 15.78\,/\,13.9 & \textbf{17.51}\,/\,10.8 & 17.50\,/\,12.0 & 17.44\,/\,10.8\\
Bench vice & 13.75\,/\,21.9 & 14.76\,/\,21.5 & 14.29\,/\,17.7 & 15.70\,/\,19.0 & \textbf{15.76}\,/\,18.3 & 15.36\,/\,19.5\\
Book & 6.97\,/\,24.5 & 11.39\,/\,18.2 & 16.59\,/\,16.8 & \textbf{18.53}\,/\,16.4 & 17.00\,/\,16.0 & 18.50\,/\,16.2\\
Boot & 14.67\,/\,33.4 & 16.98\,/\,18.5 & 17.19\,/\,16.9 & \textbf{18.40}\,/\,19.4 & 17.28\,/\,16.7 & 18.12\,/\,21.1\\
Brown onion & 6.14\,/\,15.7 & 10.62\,/\,31.4 & 17.89\,/\,9.5 & \textbf{19.40}\,/\,6.8 & 18.01\,/\,9.6 & 19.33\,/\,6.8\\
Cactus pot & 11.67\,/\,17.7 & 15.85\,/\,15.1 & 15.52\,/\,14.8 & 16.12\,/\,13.9 & \textbf{16.28}\,/\,13.4 & 16.13\,/\,13.9\\
Camera & 12.93\,/\,25.1 & 16.15\,/\,24.4 & 16.28\,/\,20.9 & 16.61\,/\,21.2 & \textbf{17.03}\,/\,20.7 & 16.73\,/\,20.3\\
Controller & 10.33\,/\,30.0 & 16.41\,/\,22.4 & 18.91\,/\,18.5 & \textbf{20.33}\,/\,18.0 & 19.74\,/\,20.2 & 20.18\,/\,18.5\\
Drill & 12.02\,/\,25.3 & 15.78\,/\,24.8 & 17.01\,/\,20.5 & \textbf{19.04}\,/\,20.3 & 17.54\,/\,21.9 & 18.69\,/\,20.4\\
Egg box & 13.24\,/\,9.1 & 19.98\,/\,7.9 & 18.08\,/\,9.5 & \textbf{20.20}\,/\,7.2 & 18.86\,/\,9.1 & 20.20\,/\,7.2\\
Fake flowers & 12.85\,/\,16.3 & 16.13\,/\,11.4 & 15.68\,/\,11.1 & \textbf{16.61}\,/\,9.6 & 15.90\,/\,11.4 & 16.39\,/\,9.8\\
Fennel & 9.82\,/\,15.8 & 15.70\,/\,11.8 & 15.26\,/\,12.0 & 15.73\,/\,10.2 & \textbf{15.80}\,/\,12.6 & 15.59\,/\,10.3\\
Fleece$^\circ$ & 14.17\,/\,13.6 & 17.62\,/\,11.5 & 16.96\,/\,12.7 & 18.93\,/\,10.4 & \textbf{19.30}\,/\,11.1 & 19.21\,/\,10.4\\
Framed print & 14.28\,/\,29.9 & 16.91\,/\,26.3 & 17.86\,/\,23.4 & 19.20\,/\,27.9 & 18.36\,/\,27.4 & \textbf{19.39}\,/\,30.1\\
Frog bag & 12.90\,/\,13.8 & 17.36\,/\,9.8 & 15.69\,/\,10.1 & 17.72\,/\,8.4 & 17.18\,/\,9.6 & \textbf{17.95}\,/\,8.4\\
Garden gloves & 10.91\,/\,13.7 & 12.96\,/\,13.6 & 12.97\,/\,13.6 & 14.25\,/\,12.4 & \textbf{14.47}\,/\,12.4 & 14.30\,/\,12.3\\
Glass cup & 7.85\,/\,19.8 & 10.77\,/\,16.9 & 11.98\,/\,15.5 & 12.82\,/\,13.5 & \textbf{13.13}\,/\,15.1 & 12.63\,/\,14.1\\
Glow controller & 10.06\,/\,21.1 & 13.57\,/\,28.2 & 15.33\,/\,20.8 & \textbf{18.60}\,/\,19.6 & 18.20\,/\,19.4 & 18.42\,/\,19.5\\
Green apple & 6.15\,/\,13.2 & 18.66\,/\,10.3 & 18.17\,/\,10.1 & 19.10\,/\,7.5 & 17.68\,/\,10.7 & \textbf{19.23}\,/\,7.6\\
Headphones & 10.19\,/\,29.3 & 10.77\,/\,31.0 & 16.38\,/\,19.0 & 18.37\,/\,19.2 & 16.94\,/\,19.3 & \textbf{18.42}\,/\,20.1\\
Jeans$^\circ$ & 12.74\,/\,23.5 & 17.89\,/\,12.4 & 17.50\,/\,12.7 & \textbf{19.14}\,/\,12.2 & 18.67\,/\,11.1 & 19.08\,/\,12.4\\
Kintsugi bowl & 16.56\,/\,25.3 & 17.20\,/\,26.7 & 17.25\,/\,23.2 & \textbf{19.16}\,/\,27.8 & 16.51\,/\,27.6 & 19.04\,/\,26.6\\
LEGO Hubble & 10.00\,/\,22.8 & 10.77\,/\,20.9 & 11.03\,/\,21.7 & 11.26\,/\,27.1 & \textbf{12.16}\,/\,20.0 & 11.34\,/\,26.5\\
Mortar & 18.82\,/\,27.0 & 19.29\,/\,29.9 & 18.91\,/\,25.5 & \textbf{20.28}\,/\,31.1 & 19.94\,/\,28.5 & 20.06\,/\,33.4\\
Paper bag & 9.21\,/\,13.4 & 16.84\,/\,11.5 & 15.80\,/\,11.9 & \textbf{17.22}\,/\,10.4 & 16.94\,/\,11.0 & 16.94\,/\,10.5\\
Pen pot & 12.08\,/\,23.7 & 14.02\,/\,23.7 & 13.80\,/\,24.1 & \textbf{14.55}\,/\,27.2 & 13.67\,/\,24.6 & 14.41\,/\,27.5\\
Pineapple & 13.70\,/\,16.1 & 15.86\,/\,13.6 & 14.97\,/\,13.6 & 16.53\,/\,13.0 & 15.58\,/\,15.3 & \textbf{16.59}\,/\,12.8\\
Place setting$^\circ$ & 12.59\,/\,16.5 & 18.37\,/\,13.3 & 17.11\,/\,13.7 & \textbf{19.20}\,/\,13.0 & 18.53\,/\,13.0 & 18.72\,/\,13.8\\
Plastic skull & 9.50\,/\,14.0 & 12.69\,/\,11.5 & 12.08\,/\,12.7 & \textbf{13.94}\,/\,10.9 & 13.28\,/\,12.8 & 13.75\,/\,11.1\\
Plush succulent & 8.75\,/\,15.4 & 15.46\,/\,11.7 & 14.97\,/\,11.6 & \textbf{15.95}\,/\,9.9 & 14.93\,/\,11.2 & 15.88\,/\,10.0\\
Pump bottle$^\circ$ & 9.53\,/\,19.1 & 12.00\,/\,14.3 & 11.13\,/\,15.2 & 12.41\,/\,14.5 & \textbf{12.94}\,/\,13.9 & 12.28\,/\,14.6\\
Red apple & 5.94\,/\,9.2 & 18.80\,/\,9.5 & 18.13\,/\,9.5 & \textbf{19.69}\,/\,6.9 & 17.29\,/\,10.5 & 19.61\,/\,7.0\\
Red onion & 7.23\,/\,19.2 & 12.82\,/\,24.0 & 17.24\,/\,10.1 & \textbf{18.54}\,/\,7.8 & 17.73\,/\,10.2 & 18.38\,/\,7.9\\
Robot car & 13.34\,/\,25.3 & 15.69\,/\,22.6 & 15.31\,/\,20.8 & \textbf{17.14}\,/\,21.0 & 16.13\,/\,20.7 & 17.02\,/\,21.1\\
Robot hand & 13.81\,/\,27.9 & 14.64\,/\,27.4 & 14.13\,/\,24.8 & 15.10\,/\,30.7 & \textbf{15.17}\,/\,26.3 & 14.77\,/\,32.2\\
Rosemary & 11.80\,/\,19.1 & 11.66\,/\,18.6 & 11.49\,/\,18.7 & 12.52\,/\,19.3 & \textbf{12.54}\,/\,18.3 & 12.34\,/\,20.0\\
Roses & 10.02\,/\,16.6 & 14.07\,/\,12.7 & 13.43\,/\,12.9 & \textbf{14.94}\,/\,11.2 & 13.90\,/\,13.1 & 14.90\,/\,11.3\\
Rubik's cube & 6.64\,/\,27.6 & 9.15\,/\,41.2 & 13.98\,/\,18.6 & \textbf{18.68}\,/\,16.4 & 15.33\,/\,18.4 & 18.18\,/\,17.2\\
Running shoe & 11.49\,/\,15.1 & 17.60\,/\,12.8 & 17.48\,/\,12.6 & 18.74\,/\,11.2 & \textbf{19.34}\,/\,10.4 & 18.52\,/\,10.9\\
Sandwich & 9.76\,/\,15.9 & 13.39\,/\,15.1 & 13.63\,/\,13.2 & 15.23\,/\,11.0 & 14.74\,/\,11.9 & \textbf{15.32}\,/\,10.8\\
Savoy cabbage & 13.57\,/\,12.0 & 19.26\,/\,8.9 & 18.32\,/\,8.8 & 20.01\,/\,7.6 & 18.54\,/\,9.4 & \textbf{20.02}\,/\,7.6\\
Shoe care & 10.41\,/\,16.9 & 15.44\,/\,14.3 & 15.76\,/\,12.1 & \textbf{17.65}\,/\,10.5 & 17.29\,/\,10.8 & 17.14\,/\,10.8\\
Ski goggles & 9.96\,/\,22.1 & 13.12\,/\,20.0 & 13.96\,/\,18.6 & 15.60\,/\,19.4 & \textbf{15.73}\,/\,17.7 & 15.41\,/\,20.0\\
Socks & 7.56\,/\,12.5 & 13.06\,/\,11.8 & 15.75\,/\,10.7 & 18.35\,/\,8.0 & 16.84\,/\,10.4 & \textbf{18.53}\,/\,8.0\\
Speakers & 10.75\,/\,10.8 & 18.10\,/\,9.6 & 16.10\,/\,10.5 & 18.67\,/\,8.9 & 17.62\,/\,10.4 & \textbf{18.80}\,/\,8.8\\
Telephone$^\circ$ & 8.55\,/\,23.2 & 8.57\,/\,40.9 & 9.82\,/\,16.8 & 10.27\,/\,19.9 & 5.06\,/\,69.7 & \textbf{10.70}\,/\,22.2\\
Tissues$^\circ$ & 9.96\,/\,16.1 & 12.94\,/\,15.1 & 13.18\,/\,12.9 & \textbf{14.46}\,/\,11.4 & 14.00\,/\,10.9 & 14.38\,/\,11.5\\
Trackball & 15.27\,/\,28.0 & 17.88\,/\,22.0 & 19.68\,/\,20.0 & \textbf{20.45}\,/\,19.8 & 19.40\,/\,22.6 & 20.38\,/\,20.0\\
\midrule
Mean (54 objects) & 10.91\,/\,18.9 & 15.35\,/\,17.7 & 15.76\,/\,15.0 & 17.30\,/\,14.5 & 16.57\,/\,15.8 & 17.22\,/\,14.7\\
\bottomrule
\end{tabular}
\end{table*}

\begin{table*}[p]
\centering
\caption{\textbf{Per-object RGB novel-view synthesis, 42 RGB training images.} MultimodalStudio and Joint 3DGS also see the 48 HSI training views. PSNR (dB)\,/\,SSIM, mean over the six held-out views, with the best PSNR per object in bold. $^\circ$Less accurate object mask.}
\label{tab:supp_nvs54_rgb}\label{tab:nvs_rgb}
\scriptsize
\setlength{\tabcolsep}{3pt}
\renewcommand{\arraystretch}{0.92}
\begin{tabular}{@{}l cccc@{}}
\toprule
Object & 3DGS & Mip-NeRF 360 & MultimodalStudio & Joint 3DGS (ours)\\
\midrule
Aerosol can & 19.84\,/\,0.764 & 20.84\,/\,0.779 & \textbf{21.39}\,/\,0.756 & 19.38\,/\,0.782\\
Aluminium angle & 18.10\,/\,0.761 & 16.51\,/\,0.709 & 16.66\,/\,0.746 & \textbf{18.21}\,/\,0.799\\
Banana, day 0 & 26.82\,/\,0.931 & \textbf{27.53}\,/\,0.941 & 25.70\,/\,0.916 & 26.77\,/\,0.934\\
Banana, day 2 & 25.28\,/\,0.912 & 25.62\,/\,0.915 & 24.42\,/\,0.885 & \textbf{25.69}\,/\,0.918\\
Banana, day 6 & 26.17\,/\,0.917 & \textbf{26.41}\,/\,0.929 & 24.62\,/\,0.858 & 26.30\,/\,0.921\\
Banana, day 8 & 26.00\,/\,0.912 & \textbf{26.16}\,/\,0.922 & 24.94\,/\,0.883 & 25.85\,/\,0.915\\
Beaded pear & 19.80\,/\,0.452 & 19.40\,/\,0.449 & 19.37\,/\,0.384 & \textbf{20.03}\,/\,0.444\\
Bench vice & 18.02\,/\,0.656 & 17.04\,/\,0.616 & 16.59\,/\,0.573 & \textbf{18.42}\,/\,0.685\\
Book & 24.67\,/\,0.893 & \textbf{24.85}\,/\,0.890 & 21.71\,/\,0.816 & 24.73\,/\,0.901\\
Boot & \textbf{19.67}\,/\,0.805 & 18.74\,/\,0.756 & 18.49\,/\,0.714 & 19.67\,/\,0.831\\
Brown onion & 26.47\,/\,0.891 & 26.72\,/\,0.910 & 25.44\,/\,0.861 & \textbf{27.02}\,/\,0.908\\
Cactus pot & 19.79\,/\,0.801 & \textbf{19.81}\,/\,0.777 & 19.11\,/\,0.772 & 19.68\,/\,0.823\\
Camera & \textbf{22.31}\,/\,0.756 & 21.26\,/\,0.750 & 20.97\,/\,0.691 & 22.19\,/\,0.769\\
Controller & 22.66\,/\,0.803 & 21.81\,/\,0.804 & 22.58\,/\,0.793 & \textbf{22.96}\,/\,0.820\\
Drill & 23.75\,/\,0.829 & 23.15\,/\,0.821 & 22.42\,/\,0.779 & \textbf{23.92}\,/\,0.844\\
Egg box & 26.57\,/\,0.901 & \textbf{26.72}\,/\,0.913 & 23.94\,/\,0.846 & 26.60\,/\,0.898\\
Fake flowers & 19.70\,/\,0.734 & 19.59\,/\,0.696 & 19.03\,/\,0.585 & \textbf{19.77}\,/\,0.765\\
Fennel & 17.99\,/\,0.657 & 17.54\,/\,0.620 & 17.39\,/\,0.571 & \textbf{18.23}\,/\,0.687\\
Fleece$^\circ$ & 24.76\,/\,0.691 & 23.82\,/\,0.679 & \textbf{24.89}\,/\,0.781 & 24.88\,/\,0.694\\
Framed print & 20.74\,/\,0.740 & 19.83\,/\,0.743 & 19.72\,/\,0.730 & \textbf{20.80}\,/\,0.768\\
Frog bag & 22.16\,/\,0.667 & 21.33\,/\,0.679 & 21.03\,/\,0.578 & \textbf{22.64}\,/\,0.702\\
Garden gloves & 16.72\,/\,0.699 & 16.37\,/\,0.651 & 16.45\,/\,0.595 & \textbf{16.89}\,/\,0.738\\
Glass cup & 15.30\,/\,0.376 & 15.53\,/\,0.414 & 15.30\,/\,0.424 & \textbf{15.92}\,/\,0.459\\
Glow controller & 22.97\,/\,0.835 & 21.05\,/\,0.831 & 21.57\,/\,0.785 & \textbf{23.26}\,/\,0.855\\
Green apple & 24.33\,/\,0.847 & \textbf{24.73}\,/\,0.858 & 23.79\,/\,0.770 & 24.32\,/\,0.858\\
Headphones & 22.43\,/\,0.766 & 21.58\,/\,0.767 & 20.33\,/\,0.700 & \textbf{23.19}\,/\,0.776\\
Jeans$^\circ$ & 20.90\,/\,0.804 & \textbf{21.06}\,/\,0.748 & 19.93\,/\,0.678 & 20.95\,/\,0.774\\
Kintsugi bowl & 20.19\,/\,0.750 & 20.30\,/\,0.744 & \textbf{21.37}\,/\,0.773 & 20.16\,/\,0.765\\
LEGO Hubble & \textbf{14.00}\,/\,0.597 & 12.68\,/\,0.486 & 13.18\,/\,0.420 & 13.95\,/\,0.648\\
Mortar & 20.86\,/\,0.737 & 20.40\,/\,0.730 & 20.42\,/\,0.718 & \textbf{21.22}\,/\,0.760\\
Paper bag & 20.60\,/\,0.827 & 19.97\,/\,0.807 & 19.69\,/\,0.781 & \textbf{20.92}\,/\,0.848\\
Pen pot & \textbf{16.23}\,/\,0.624 & 16.06\,/\,0.552 & 15.20\,/\,0.412 & 15.95\,/\,0.615\\
Pineapple & \textbf{17.69}\,/\,0.707 & 16.66\,/\,0.606 & 17.24\,/\,0.497 & 17.42\,/\,0.743\\
Place setting$^\circ$ & 22.69\,/\,0.830 & 22.02\,/\,0.844 & 21.21\,/\,0.807 & \textbf{23.06}\,/\,0.856\\
Plastic skull & 18.48\,/\,0.568 & 17.09\,/\,0.539 & 17.73\,/\,0.547 & \textbf{18.87}\,/\,0.613\\
Plush succulent & \textbf{20.22}\,/\,0.734 & 19.83\,/\,0.731 & 19.00\,/\,0.650 & 19.94\,/\,0.753\\
Pump bottle$^\circ$ & 13.61\,/\,0.610 & 11.19\,/\,0.421 & 12.98\,/\,0.527 & \textbf{13.96}\,/\,0.675\\
Red apple & 24.18\,/\,0.846 & \textbf{24.79}\,/\,0.876 & 23.16\,/\,0.711 & 24.20\,/\,0.842\\
Red onion & \textbf{22.65}\,/\,0.843 & 21.81\,/\,0.811 & 22.00\,/\,0.811 & 22.58\,/\,0.857\\
Robot car & 19.47\,/\,0.671 & 18.97\,/\,0.662 & 17.18\,/\,0.499 & \textbf{19.74}\,/\,0.695\\
Robot hand & \textbf{16.30}\,/\,0.639 & 15.78\,/\,0.558 & 15.33\,/\,0.522 & 16.06\,/\,0.673\\
Rosemary & \textbf{13.96}\,/\,0.507 & 12.88\,/\,0.368 & 12.88\,/\,0.362 & 13.86\,/\,0.570\\
Roses & \textbf{18.25}\,/\,0.701 & 17.21\,/\,0.642 & 16.78\,/\,0.568 & 18.18\,/\,0.732\\
Rubik's cube & 22.82\,/\,0.869 & 20.69\,/\,0.861 & 19.44\,/\,0.833 & \textbf{22.89}\,/\,0.886\\
Running shoe & 22.20\,/\,0.819 & 21.70\,/\,0.805 & 20.53\,/\,0.727 & \textbf{22.39}\,/\,0.820\\
Sandwich & 18.76\,/\,0.734 & 17.12\,/\,0.678 & 17.78\,/\,0.635 & \textbf{19.10}\,/\,0.763\\
Savoy cabbage & \textbf{22.84}\,/\,0.754 & 22.12\,/\,0.735 & 21.09\,/\,0.624 & 22.79\,/\,0.768\\
Shoe care & 21.87\,/\,0.831 & 21.00\,/\,0.824 & 20.32\,/\,0.778 & \textbf{22.03}\,/\,0.844\\
Ski goggles & 18.50\,/\,0.637 & 17.38\,/\,0.627 & 16.69\,/\,0.589 & \textbf{19.02}\,/\,0.684\\
Socks & \textbf{21.81}\,/\,0.676 & 21.46\,/\,0.680 & 19.75\,/\,0.497 & 21.53\,/\,0.620\\
Speakers & \textbf{22.13}\,/\,0.889 & 21.83\,/\,0.878 & 21.41\,/\,0.859 & 22.10\,/\,0.900\\
Telephone$^\circ$ & 13.87\,/\,0.538 & 11.20\,/\,0.503 & 10.72\,/\,0.494 & \textbf{14.45}\,/\,0.610\\
Tissues$^\circ$ & \textbf{18.83}\,/\,0.796 & 16.91\,/\,0.754 & 17.21\,/\,0.784 & 18.61\,/\,0.826\\
Trackball & 23.70\,/\,0.834 & 23.02\,/\,0.858 & \textbf{24.98}\,/\,0.870 & 23.90\,/\,0.856\\
\midrule
Mean (54 objects) & 20.75\,/\,0.748 & 20.13\,/\,0.725 & 19.69\,/\,0.681 & 20.87\,/\,0.768\\
\bottomrule
\end{tabular}
\end{table*}

\section{Joint Model Ablation}
\label{sec:supp_ablation}
\Cref{tab:ablation} ablates the joint model on the banana and the egg box. With six hyperspectral views, RGB supervision is important for geometry, since removing it costs 5.4\,dB (20.54 to 15.15\,dB). Letting only the hyperspectral loss shape the geometry costs 5.9\,dB, while geometry from the RGB images alone keeps the full score (20.52\,dB). On its own, the latent model is also weaker than 3DGS at six views (15.15 against 18.54\,dB on the same two objects), so the RGB images add more to it than the joint model's lead over 3DGS suggests.

With 48 hyperspectral views, each modality can shape the geometry on its own. Without the RGB images, the latent model is even 0.1\,dB higher. Letting the spectral loss move the Gaussians is worth 0.5\,dB over geometry from RGB alone (22.36 against 21.87\,dB), and 0.8\,dB of RGB PSNR from six images (22.81 against 21.99\,dB). The joint model gets both benefits without a per-setting choice. Over all objects, Feature 3DGS, whose geometry comes from the RGB images alone, shows the same pattern (\cref{sec:supp_nvs54}). The joint model is also robust to its design choices. A 64-channel latent, an MLP decoder or random initialisation change the scores by at most 0.2\,dB, and only a 16-channel latent loses noticeably in spectral angle.
\begin{table}[H]
\centering
\caption{\textbf{Joint model ablations}, mean over the banana and the egg box. The HSI columns are held-out hyperspectral PSNR (dB) and spectral angle (degrees) with all 42 RGB images. The RGB columns are held-out PSNR from six or all 42 images, with all 48 hyperspectral views. ``Geometry from RGB only'' and ``geometry from HSI only'' mean that the other modality's loss cannot move the Gaussians. Random initialisation uses as many starting points, drawn uniformly in twice the object's box. Dark to light blue marks first to third per column.}
\label{tab:ablation}
\footnotesize
\setlength{\tabcolsep}{2.5pt}
\resizebox{\columnwidth}{!}{%
\begin{tabular}{@{}l cc cc cc@{}}
\toprule
& \multicolumn{2}{c}{HSI, 6 views} & \multicolumn{2}{c}{HSI, 48 views} & \multicolumn{2}{c}{RGB PSNR $\uparrow$}\\
\cmidrule(lr){2-3}\cmidrule(lr){4-5}\cmidrule(l){6-7}
Variant & PSNR $\uparrow$ & SAM $\downarrow$ & PSNR $\uparrow$ & SAM $\downarrow$ & 6 img. & 42 img.\\
\midrule
Joint model (full) & \rankone{20.54} & \rankthree{6.89} & 22.36 & \ranktwo{6.14} & \rankthree{22.81} & 26.66\\
\quad no RGB supervision & 15.15 & 7.21 & \rankone{22.46} & \ranktwo{6.14} & -- & --\\
\quad no HSI supervision & -- & -- & -- & -- & 21.46 & \rankone{26.75}\\
\quad geometry from RGB only & \ranktwo{20.52} & \ranktwo{6.87} & 21.87 & 6.27 & 21.99 & \rankone{26.75}\\
\quad geometry from HSI only & 14.61 & 8.66 & 22.36 & 6.25 & 21.27 & 23.07\\
\quad 16-channel latent & 20.37 & 7.28 & 22.18 & 6.49 & 22.74 & 26.61\\
\quad 64-channel latent & \ranktwo{20.52} & \rankone{6.68} & \ranktwo{22.39} & \rankone{6.10} & 22.76 & 26.65\\
\quad MLP decoder & 20.40 & \rankthree{6.89} & 22.30 & \rankthree{6.17} & \ranktwo{22.85} & \ranktwo{26.73}\\
\quad random initialisation & \rankthree{20.51} & 6.92 & \rankthree{22.37} & \ranktwo{6.14} & \rankone{22.89} & \rankthree{26.68}\\
\bottomrule
\end{tabular}}
\end{table}

\para{Run-to-run variation.} The cross-modal comparisons are one run per cell. To measure run-to-run variation, the six-view runs of the banana (day~2) were repeated six times with the same seed on four GPU types (RTX~3090 to RTX~5090). 3DGS spans 17.79--18.06\,dB and the joint model 20.26--20.34\,dB, and two runs on the same GPU type differ by up to 0.22\,dB. These are PSNRs over all bands, so their level differs from the tables, which score bands from 425\,nm. With 48 hyperspectral views, four seeds each of the joint model and Feature 3DGS and three of 3DGS span 0.08--0.09\,dB. In both cases, the run-to-run variation is well below the six-view gains in \cref{tab:supp_grids54}.

\FloatBarrier
\newlength{\hodcolw}\setlength{\hodcolw}{\columnwidth}
\onecolumn
\noindent\begin{minipage}[t]{\hodcolw}
\subsection{Sparse-View Initialisation}
\label{sec:supp_sparse_initialisation}
With sparse views, the shared hull gives every method the same starting geometry (\cref{tab:nvs_sparse}). \Cref{tab:supp_sparse_init} compares this initialisation with a looser one, a visual hull carved from the object masks of only the six hyperspectral training views, with training, masks and scoring otherwise unchanged. Since those masks are themselves projected from the shared hull, this tests how much the result depends on the tightness of the starting geometry. The random initialisation of \cref{tab:ablation} removes the starting geometry altogether. The two initialisations give the same means to within 0.05\,dB for both models, and the joint model's six-view gain over 3DGS is similar with both (1.46\,dB from the shared hull and 1.50\,dB from the six-view hull).

\vspace{8pt}
\centering
\captionsetup{hypcap=false}
\captionof{table}{\textbf{Sparse-view initialisation}, six hyperspectral training views: held-out hyperspectral PSNR (dB) and spectral angle (degrees), mean over objects.}
\captionsetup{hypcap=true}
\label{tab:supp_sparse_init}
\footnotesize
\begin{tabular}{@{}l cc cc@{}}
\toprule
& \multicolumn{2}{c}{Shared visual hull} & \multicolumn{2}{c}{From the HSI views}\\
\cmidrule(lr){2-3}\cmidrule(l){4-5}
Method & PSNR$\uparrow$ & SAM$\downarrow$ & PSNR$\uparrow$ & SAM$\downarrow$\\
\midrule
3DGS & \suppNvsSixPlainPsnr & \suppNvsSixPlainSam & \suppSparseInitPlainPsnr & \suppSparseInitPlainSam\\
Joint 3DGS (ours) & \suppNvsSixJointPsnr & \suppNvsSixJointSam & \suppSparseInitJointPsnr & \suppSparseInitJointSam\\
\bottomrule
\end{tabular}
\end{minipage}\hfill%
\begin{minipage}[t]{\hodcolw}
\section{Example Captures}
\label{sec:supp_examples}
\Cref{fig:supp_examples} shows the measured data of six objects, with no model involved: the RGB image, the hyperspectral cube from the same turntable position, four of its bands and the spectrum on the object. Surfaces that look alike to an RGB camera separate across the spectrum. The savoy cabbage is dark at 600 and 680\,nm, where chlorophyll absorbs, and among the brightest surfaces in the scene at 850\,nm, beyond the red edge. The black camera body is several times brighter in the near-infrared than at 650\,nm, so its dials and lens barrel stand out at 850\,nm. The glass cup shows the plate through it in every band.
\end{minipage}

\vspace{6pt}
\noindent\begin{minipage}{\textwidth}
\centering
\includegraphics[width=0.78\textwidth]{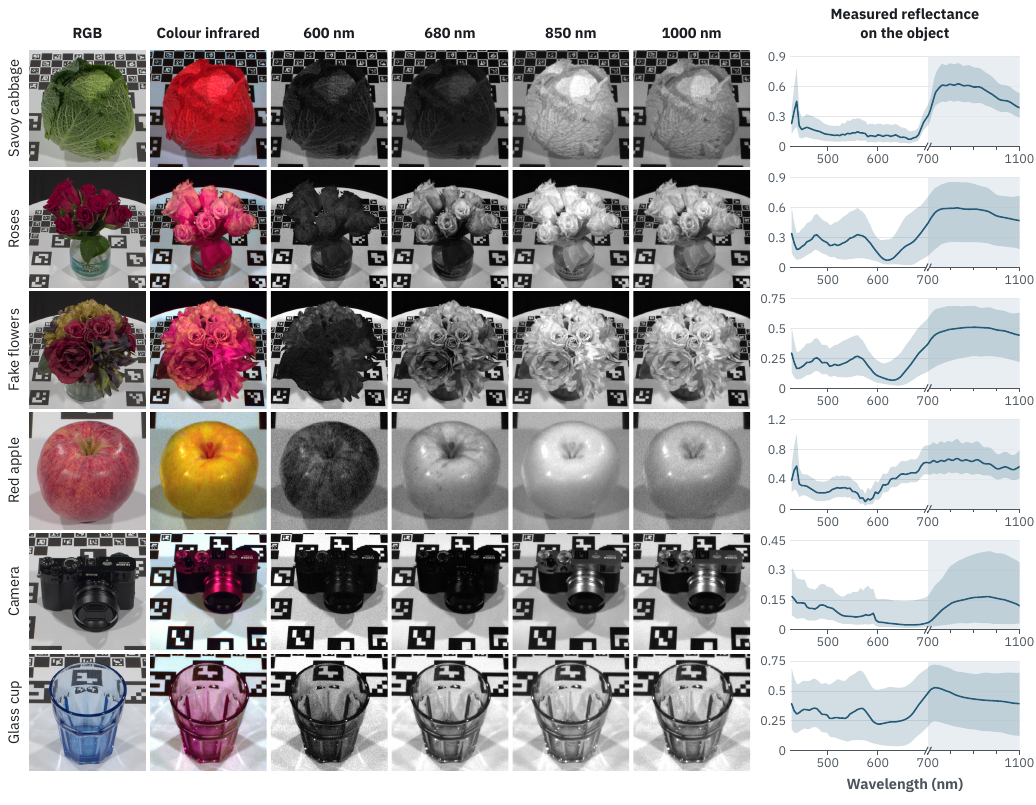}\par
\vspace{-4pt}
\captionsetup{hypcap=false}
\captionof{figure}{\textbf{Measured data of six objects}, at $48^\circ$ elevation and turntable angle $0^\circ$. From left to right, each row shows the RGB image at the same turntable position, the cube as a colour-infrared composite as in \cref{fig:supp_gallery_banana}, and four single bands in grey. The bands share one scale per object, so brightness differences between wavelengths are as measured. Nothing is masked. Right: the measured reflectance on the object, as the median (line) and the 10th to 90th percentile (band).}
\captionsetup{hypcap=true}
\label{fig:supp_examples}
\end{minipage}

\end{document}